\pdfoutput=1
\documentclass[journal,10pt]{IEEEtran}

\usepackage{amsmath,amssymb,amsthm,mathtools}
\usepackage{graphicx}
\usepackage{booktabs}
\usepackage{array}
\usepackage{xcolor}
\usepackage{algorithm}
\usepackage{algpseudocode}
\usepackage{cite}
\usepackage{url}
\usepackage[hidelinks,colorlinks=true,linkcolor=blue!60!black,citecolor=blue!60!black,urlcolor=blue!60!black]{hyperref}
\makeatletter
\g@addto@macro{\UrlBreaks}{\UrlOrds\do\/\do\-\do\_\do\.}
\makeatother
\newcommand{\aodcommitsha}{\texttt{6f3c\allowbreak 5b8c\allowbreak cbb6\allowbreak 2dd8\allowbreak 3dc5\allowbreak 0dec\allowbreak 6df2\allowbreak b96d\allowbreak da63\allowbreak 39f2}}
\newcommand{\aodreleaseurl}{\href{https://github.com/openkedge/pdds/tree/aod-kv-compression-v1.3/aod-kv-compression}{\nolinkurl{https://github.com/openkedge/pdds/tree/aod-kv-compression-v1.3/aod-kv-compression}}}

\theoremstyle{plain}
\newtheorem{theorem}{Theorem}
\newtheorem{proposition}{Proposition}
\newtheorem{lemma}{Lemma}
\theoremstyle{definition}

\theoremstyle{remark}
\newtheorem{remark}{Remark}

\newcommand{\parhead}[1]{\vspace{3pt}\noindent\textbf{#1}\ }
\newcommand{\runitem}[1]{\par\vspace{2pt}\noindent\emph{#1}\ }
\newcommand{\thmpart}[1]{\par\vspace{2pt}\noindent\textup{#1}\ }
\newcolumntype{L}[1]{>{\raggedright\arraybackslash}p{#1}}

\newcommand{\R}{\mathbb{R}}
\newcommand{\C}{\mathbb{C}}

\newcommand{\Q}{\mathcal{Q}}
\newcommand{\Kcal}{\mathcal{K}}
\newcommand{\A}{\mathcal{A}}
\newcommand{\Mcal}{\mathcal{M}}
\newcommand{\norm}[1]{\left\lVert #1\right\rVert}
\newcommand{\ip}[2]{\langle #1,#2\rangle}
\newcommand{\tr}{\operatorname{tr}}
\newcommand{\rank}{\operatorname{rank}}
\newcommand{\diag}{\operatorname{diag}}

\title{Beyond Static Fidelity: Append-Observational Distortion for KV Cache Compression}

\author{Jun~He and Deying~Yu%
\thanks{OpenKedge Research (\{junhe,deying\}@openkedge.io). This work builds on theoretical foundations for append-observational attention geometry~\cite{cast1,cast2}. Code, provenance ledgers, and archived experimental artifacts are detailed in Appendix~\ref{app:repro}.}}

\begin{document}
\emergencystretch=1.5em
\maketitle

\begin{abstract}
Key--value (KV) cache compression is essential for long-context language model inference, yet preserving current attention outputs does not necessarily preserve future attention behavior. In softmax attention, discrepancies in historical partition mass can remain invisible to static compression objectives and become consequential when new tokens are appended. We develop a continuation-aware compression framework based on \emph{append-observational distortion} (AOD), establishing representation limits for separable attention kernels, deriving compositional fidelity guarantees for quantized attention states, and showing that independently compressed historical blocks can be maintained without accumulating cross-block compression error. This analysis motivates mixed-precision allocation based on future observable distortion rather than current attention-output error alone. Controlled experiments on Qwen2.5-7B and Llama-3.1-8B under matched physical storage caps show that AOD-guided allocation reduces mean held-out next-token KL divergence by approximately $10\%$--$12\%$ relative to current-output-error allocation. The packed compression framework achieves a fourfold reduction in pre-decode KV storage, while offline profiling substantially reduces compression overhead. Together, these results demonstrate the practical value of continuation fidelity as an optimization principle for LLM memory management.
\end{abstract}


% =============================================================================
\section{Introduction}
\label{sec:intro}
% =============================================================================

\IEEEPARstart{S}{tatic} fidelity does not imply continuation fidelity. In autoregressive softmax attention, attending over a historical key--value (KV) cache produces a normalized output $F_S(q)=N_S(q)/D_S(q)$ that cancels any common scalar factor between the unnormalized value sum $N_S(q)$ and the softmax partition denominator $D_S(q)$. Two compressed caches can therefore yield identical outputs on every current query while concealing sharply different partition masses $D_S(q)$. Once generation appends a common suffix $X=(N_X,D_X)$, softmax normalization forms the convex mixture $(D_S F_S + D_X F_X)/(D_S + D_X)$, converting the hidden mass discrepancy into live output error; even in one dimension with unit value radius, two states matching exactly on current outputs can diverge by more than $1.0$ after appending a single token (Section~\ref{sec:aod}).

This distinction matters directly for long-context LLM inference, where linear KV-cache growth dominates device memory across 8K--128K contexts. Prior compression methods target different surrogates: linear and kernelized attention approximates attention maps globally~\cite{performer,scatterbrain,plash}; token-eviction heuristics retain recency or heavy-hitter tokens~\cite{streamingllm,h2o,snapkv,quest}; and low-bit or mixed-precision quantizers minimize tensor reconstruction error, layer sensitivity, or rate--distortion objectives~\cite{kivi,kvquant,mikv,kvtuner,ratequant,readkv,aatc}. More recently, weighted coreset and compaction methods---including Attention Matching~\cite{attentionmatching}, BalanceKV~\cite{balancekv}, Haverbeck et al.~\cite{haverbeck}, and ResKV~\cite{reskv}---explicitly account for attention mass or omitted contributions via reweighted summaries. Despite these advances, mixed-precision KV allocation in live LLM serving is rarely formulated directly around worst-case post-append distortion. Whether optimizing future continuation fidelity actually outperforms minimizing current attention-output error under identical representation menus and physical byte budgets therefore remains an open empirical question.

Building on prior mathematical foundations for positive-cone attention geometry~\cite{cast1} and finite-horizon suffix observability~\cite{cast2}, this paper translates \emph{append-observational distortion} (AOD) into a constructive KV-cache compression framework and evaluates it on pretrained 7B--8B LLMs. Our contributions span four parts:
\par\vspace{2pt}\noindent\textbf{(1) Future-sensitive distortion (Sec.~\ref{sec:aod}):}\ We present a self-contained formulation of finite-horizon AOD, explain via an elementary scalar witness how zero static error yields macroscopic continuation divergence, and show on pretrained 7B--8B traces that finite-horizon AOD predicts realized post-append error more accurately than static output error.
\par\vspace{2pt}\noindent\textbf{(2) Mathematical representation and composition guarantees (Secs.~\ref{sec:selectivity}, \ref{sec:cert_quant}, \ref{sec:streaming}):}\ Extending~\cite{cast1,cast2}, we prove selective-addressability feature-rank lower bounds with bounded-domain sharpness for separable kernels, derive common-radius composition, finite-precision admissibility, scalar calibration, and pointwise-minimum contribution-weighted fidelity certificates for quantized states, prove single-seal streaming stability, and formalize a conditional multi-layer propagation model.
\par\vspace{2pt}\noindent\textbf{(3) Continuation-aware compression algorithms (Sec.~\ref{sec:allocation}):}\ We pair physically packed low-bit quantization and sparse BF16 residual protection with exact discrete multiple-choice knapsack allocation over exact integer byte costs, separating exact discrete optimization of a supplied risk table from approximate risk profiling.
\par\vspace{2pt}\noindent\textbf{(4) Controlled pretrained-model inference evidence (Secs.~\ref{sec:experiments}--\ref{sec:systems}):}\ On \texttt{Qwen2.5-\allowbreak 7B-\allowbreak Instruct} and \texttt{Llama-3.1-\allowbreak 8B-\allowbreak Instruct} across 4K--32K contexts under strict $25\%$ physical byte caps, a primary $2\times 2$ \texttt{Online}/\texttt{Offline} $\times$ \texttt{AOD}/\texttt{Current-Output} factorial isolates the allocation objective and profiling regime using untruncated official \texttt{LongBench} task-specific metrics and \texttt{RULER} exact match, complemented by secondary multi-baseline, external \texttt{Attention Matching}~\cite{attentionmatching}, matched-byte streaming, and GPU memory and unpacking systems evaluations.

\vspace{3pt}\noindent The novelty of this paper is neither mixed-precision KV quantization, sparse outlier retention, layer sensitivity weighting, discrete knapsack optimization, nor the recognition of partition mass itself. Rather, our contribution is the formalization, certification, and controlled empirical evaluation of append-observational distortion as a continuation-aware allocation objective. Consistent with this focus, we position this work as a certified theoretical and exact-byte methodological study rather than an end-to-end low-latency serving engine; integrated dequantization--attention kernels are a promising systems direction for closing the remaining single-request throughput gap to uncompressed BF16.

% =============================================================================
\section{Append-Observational Distortion}
\label{sec:aod}
% =============================================================================

Absorbing $1/\sqrt{d_k}$ into queries $q\in\Q\subseteq\R^{d_k}$, a historical KV sequence $S=\{(k_j,v_j)\}_{j=1}^L$ ($k_j\in\R^{d_k}$, $v_j\in\R^{d_v}$) with arbitrary positive weights $a_j>0$ defines the additive state pair $S=(N_S,D_S)$:
\begin{equation}\label{eq:state_pair}
  N_S(q) = \sum_{j=1}^L a_j e^{\ip{q}{k_j}} v_j, \qquad
  D_S(q) = \sum_{j=1}^L a_j e^{\ip{q}{k_j}},
\end{equation}
with normalized output $F_S(q):=N_S(q)/D_S(q)$ and attention probabilities $p_j(q):=a_j e^{\ip{q}{k_j}}/D_S(q)$. Appending a common future suffix $X=(N_X,D_X)$ acts by state addition $S+X=(N_S+N_X,D_S+D_X)$, yielding the convex mixture
\begin{equation}\label{eq:merge}
  F_{S+X}(q) = \frac{D_S(q)\,F_S(q) + D_X(q)\,F_X(q)}{D_S(q) + D_X(q)}.
\end{equation}
For a value radius $M>0$, we call $S$ \emph{$M$-admissible} on $\Q$ if $D_S(q)>0$ and $\norm{v_j}_2\le M$ for all atoms, implying $\norm{F_S(q)}_2\le M$.

\parhead{Scalar Example: Zero Static Error, Large Continuation Error.}
Let $d_v{=}1$ and $M{=}1$. Suppose historical states $S$ and $\hat S$ agree exactly on a query $q$ in normalized output, $F_S(q)=F_{\hat S}(q)=+1$, so static current-output error vanishes ($e(q)=|F_S(q)-F_{\hat S}(q)|=0$), while their hidden partition denominators differ: $D_S(q)=1$ and $D_{\hat S}(q)=10$. Appending a single-token suffix $X$ with value $v_X=-1$ and weight $D_X(q)=3$ gives, by~\eqref{eq:merge},
\begin{equation}\label{eq:scalar_ex}
\begin{aligned}
  F_{S+X}(q) &= \frac{1\cdot 1 + 3\cdot(-1)}{1+3} = -\frac{1}{2}, \\
  F_{\hat S+X}(q) &= \frac{10\cdot 1 + 3\cdot(-1)}{10+3} = +\frac{7}{13},
\end{aligned}
\end{equation}
a post-append divergence of $|F_{S+X}(q)-F_{\hat S+X}(q)| = 27/26 \approx 1.0385$ despite zero static error.

\parhead{Positive-Cone Lift and Thompson Metric.}
To bound post-append mixing error analytically, we need a metric that tracks normalized outputs and partition mass jointly while composing cleanly under state addition. Following~\cite{cast1}, each $M$-admissible state $S$ embeds into the positive cone over $\Q\times B_2(0,1)$ ($B_2(0,1)=\{u\in\R^{d_v}:\norm{u}_2\le 1\}$) via the radius-$M$ linear positive-cone lift
\begin{equation}\label{eq:pos_lift}
\begin{aligned}
  P_S^{(M)}(q,u) &:= D_S(q) + \frac{\ip{u}{N_S(q)}}{2M} \\
                 &\phantom{:}= \sum_{j=1}^L a_j e^{\ip{q}{k_j}}\!\left(1 + \frac{\ip{u}{v_j}}{2M}\right),
\end{aligned}
\end{equation}
which obeys $\frac{1}{2}D_S(q)\le P_S^{(M)}(q,u)\le \frac{3}{2}D_S(q)$ and is strictly additive at common $M$: $P_{S_1+S_2}^{(M)}=P_{S_1}^{(M)}+P_{S_2}^{(M)}$. The Thompson part metric~\cite{thompson1963} between $M$-admissible states $S,\hat S$ on $\Q$ is
\begin{equation}\label{eq:thompson}
  \tau^{(M)}(S,\hat S) := \sup_{q\in\Q,\;\norm{u}_2\le 1}\left|\log\frac{P_S^{(M)}(q,u)}{P_{\hat S}^{(M)}(q,u)}\right|,
\end{equation}
written $P_S$ and $\tau(S,\hat S)$ when $M$ is fixed by context. As shown in~\cite{cast1}, $\tau^{(M)}$ satisfies max-merge stability $\tau^{(M)}(S_1+S_2,\hat S_1+\hat S_2)\le\max\{\tau^{(M)}(S_1,\hat S_1),\tau^{(M)}(S_2,\hat S_2)\}$ and controls unrestricted continuation error over every $M$-admissible suffix $X$: $\sup_{q\in\Q,X}\norm{F_{S+X}(q)-F_{\hat S+X}(q)}_2\le 4M\tanh(\tau^{(M)}(S,\hat S)/2)$.

\parhead{Finite-Horizon Append-Observational Distortion $d_H$.}
For bounded continuations of at most $H\ge 0$ tokens with keys in an admissible domain $\Kcal_{\mathrm{adm}}$ and values in $B_2(0,M)$, worst-case continuation error reduces~\cite{cast2} to a scalar optimization over attainable suffix partition masses $\A_H(q)\subseteq[0,\infty)$:
\begin{equation}\label{eq:dH}
  d_H(S,\hat S) = \sup_{q\in\Q}\sup_{s\in\A_H(q)} \phi_{q,s}(1),
\end{equation}
where for any scalar mass rescaling $c>0$ of $\hat S$ (written $\phi_{q,s}^{(M)}(c)$ when emphasizing the value radius $M$),
\begin{equation}\label{eq:phi_qs}
  \phi_{q,s}(c) := \norm{a_{q,s} F_S(q) - b_{q,s}(c) F_{\hat S}(q)}_2 + M\bigl|a_{q,s} - b_{q,s}(c)\bigr|,
\end{equation}
with $a_{q,s}:=D_S(q)/(D_S(q)+s)$ and $b_{q,s}(c):=c D_{\hat S}(q)/(c D_{\hat S}(q)+s)$ (by convention $a_{q,0}=b_{q,0}(c)=1$, so $\phi_{q,0}(c)=e(q)$ and $H{=}0$ gives $d_0(S,\hat S)=\sup_\Q e(q)$ without evaluating $\log H$). Letting $w_{\min}(q)=\inf_{k\in\Kcal_{\mathrm{adm}}}e^{\ip{q}{k}}$ and $w_{\max}(q)=\sup_{k\in\Kcal_{\mathrm{adm}}}e^{\ip{q}{k}}$, the physical and continuous relaxations satisfy
\begin{equation}\label{eq:four_way_dH}
\begin{aligned}
  e(q) &\le d_H^{\mathrm{phys\text{-}conn}}(q) \le d_H^{\mathrm{cont\text{-}relax}}(q) \\
       &\le 4M\tanh\!\bigl(\tau^{(M)}(S,\hat S)/2\bigr),
\end{aligned}
\end{equation}
where $d_H^{\mathrm{phys\text{-}conn}}$ maximizes over $\A_H^{\mathrm{conn}}(q)=\{0\}\cup\bigcup_{h=1}^H [h w_{\min}(q), h w_{\max}(q)]$ and $d_H^{\mathrm{cont\text{-}relax}}$ relaxes $\A_H(q)$ to the continuous interval $[0, H w_{\max}(q)]$. When $\Kcal_{\mathrm{adm}}\subseteq\R^{d_k}$ is \emph{compact and connected}, the continuous map $k\mapsto e^{\ip{q}{k}}$ attains its finite extrema $w_{\min}(q),w_{\max}(q)$ and maps $\Kcal_{\mathrm{adm}}$ onto the closed interval $[w_{\min}(q),w_{\max}(q)]$, so $h$-fold sums span $[h w_{\min}(q),h w_{\max}(q)]$ and the attainable suffix mass set satisfies $\A_H(q)=\A_H^{\mathrm{conn}}(q)$ exactly. More generally, when $\Kcal_{\mathrm{adm}}$ is connected and bounded ($0<w_{\min}(q)\le w_{\max}(q)<\infty$), the closure satisfies $\overline{\A_H(q)}=\A_H^{\mathrm{conn}}(q)$, and continuity of $s\mapsto\phi_{q,s}(1)$ on $[0,\infty)$ guarantees $\sup_{s\in\A_H(q)}\phi_{q,s}(1)=\max_{s\in\A_H^{\mathrm{conn}}(q)}\phi_{q,s}(1)$.

\begin{remark}[Domain Certificates vs.\ Sampled Surrogates]
\label{rem:scope}
Exactness of $d_H^{\mathrm{phys\text{-}conn}}$ holds for the specified connected domain $\Kcal_{\mathrm{adm}}$, not for the discrete vocabulary-and-RoPE key manifold of a pretrained LLM. Throughout, we strictly distinguish \emph{uniform domain certificates} over a compact domain $\Q$ from \emph{sampled empirical objectives} over a finite causal query bank $\Q_{\mathrm{cal}}$.
\end{remark}

\begin{figure*}[t]
\centering
\includegraphics[width=\textwidth]{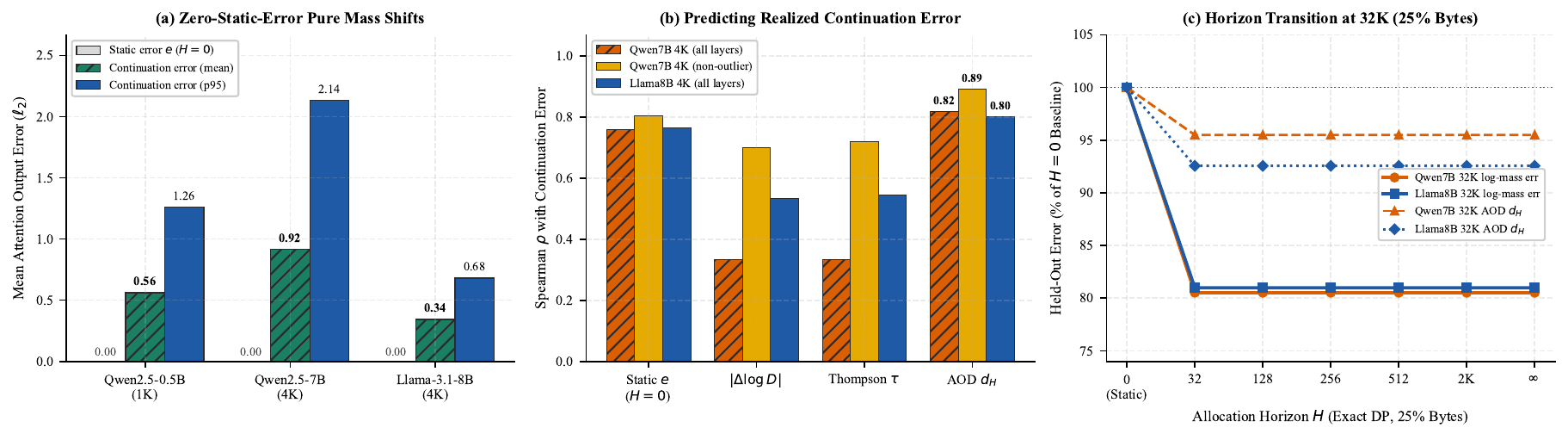}
\caption{\textbf{Hidden Historical Partition Mass and Continuation Error on Pretrained Traces.} \textbf{(a)}~Pure partition-mass rescaling with zero static output error ($e{=}0$) induces macroscopic post-append output error across \texttt{Qwen2.5-0.5B}, \texttt{Qwen2.5-7B}, and \texttt{Llama-3.1-8B}. \textbf{(b)}~Spearman rank correlation $\rho$ with realized continuation error across compressed head states: finite-horizon AOD $d_H$ consistently outperforms static output error $e$. \textbf{(c)}~Horizon sweep at 32K ($25\%$ physical bytes): moving from $H{=}0$ (static output error) to $H{\ge}32$ immediately reduces held-out log-mass error and $d_H$, stabilizing empirically across all tested positive horizons.}
\label{fig:hidden_mass}
\end{figure*}

\parhead{Empirical Confirmation on Pretrained Traces.}
Fig.~\ref{fig:hidden_mass} tests these mechanisms directly on continuation traces from \texttt{Qwen2.5-0.5B}, \texttt{Qwen2.5-7B}, and \texttt{Llama-3.1-8B}. Pure partition-mass shifts with zero static output error ($e{=}0$) induce substantial realized continuation errors ($0.34$--$0.92$ mean; $0.68$--$2.14$ p95; Fig.~\ref{fig:hidden_mass}(a)). Across compressed head states, finite-horizon $d_H$ achieves the highest Spearman rank correlation with realized continuation error: $\rho{=}0.925$ on 0.5B, $0.801$ on \texttt{Llama-3.1-8B}, and $0.818$ all / $0.891$ non-outlier layers on \texttt{Qwen2.5-7B} (Fig.~\ref{fig:hidden_mass}(b)). Controlling linearly for static error $e$, the partial correlation remains strongly positive on 0.5B ($r{=}+0.743$), on \texttt{Llama-3.1-8B} ($+0.683$ all / $+0.529$ non-outlier), and on non-outlier \texttt{Qwen2.5-7B} layers ($+0.681$, whereas raw all-layer linear partial correlation is $-0.379$ due to Layers~0 and~27 outliers).

Sweeping the allocation horizon $H$ across offline 7B/8B $(L,B)$ cells reveals an immediate transition from static error ($H{=}0$) to any positive horizon $H{\ge}32$ (Fig.~\ref{fig:hidden_mass}(c)). Moving from $H{=}0$ to $H{\ge}32$ cuts held-out log-mass error by $16.4\%$--$24.1\%$ at $B{=}25\%$ and by $16.4\%$--$47.0\%$ across $B\in\{25\%,31\%\}$ (with slight $+0.3\%$--$+1.5\%$ increases at the $20\%$ storage floor on \texttt{Qwen} 4K/8K), and empirically stabilizes to identical discrete allocations across all tested positive horizons $H\in\{32,128,256,512,2048,\infty\}$. Although $H e^{m_{\mathrm{hist}}(q)}$ (with $m_{\mathrm{hist}}(q):=\max_{j\in[L]}\ip{q}{k_j}$) frequently exceeds $D_S(q)$ and $\sqrt{D_S(q)D_{\hat S}(q)}$ on these traces, we treat this stabilization strictly as an empirical observation rather than a general sufficient condition for saturating full finite-horizon distortion or discrete allocation: $\sqrt{D_S(q)D_{\hat S}(q)}$ maximizes only the mixing-weight discrepancy rather than necessarily the complete observation error $\phi_{q,s}(1)$ (Section~\ref{sec:allocation}). Having established that continuation fidelity depends on both outputs and partition mass, we next ask which compressed cache representations can preserve this information.

% =============================================================================
\section{Selective Addressability}
\label{sec:selectivity}
% =============================================================================

Before choosing a compressed cache representation, we characterize when global separable kernel approximations---which summarize $L$ tokens into a fixed $O(m_{\mathrm{feat}} d_v)$ recurrent state~\cite{performer,scatterbrain,plash}---cannot maintain uniform relative accuracy on $K(q,k)=e^{\ip{q}{k}}$. For $\alpha\in(0,1]$, define the \emph{selectively addressable index set} and \emph{selective addressability count}
\begin{equation}\label{eq:R_alpha}
\begin{aligned}
  J_\alpha(S,\Q) &:= \bigl\{j\in[L] : \textstyle\sup_{q\in\Q} p_j(q) \ge \alpha\bigr\}, \\
  R_\alpha(S,\Q) &:= |J_\alpha(S,\Q)|,
\end{aligned}
\end{equation}
and for relative kernel error tolerance $\gamma\in[0,1)$, set
\begin{equation}\label{eq:beta}
  \beta(\alpha,\gamma) := \frac{(1-\gamma)\alpha}{(1-\gamma)\alpha + (1+\gamma)(1-\alpha)} \in (0,1].
\end{equation}
Intuitively, $R_\alpha(S,\Q)$ counts how many distinct historical tokens can each command at least an $\alpha$ fraction of attention mass for some query in $\Q$. Theorem~\ref{thm:selectivity} shows that any separable kernel approximation maintaining uniform relative accuracy must have feature rank scaling with this count.

\begin{theorem}[Selective-Addressability Feature-Rank Obstruction; Proofs in Appendix~\ref{app:thm1}]
\label{thm:selectivity}
Let $S=\{(k_j,v_j)\}_{j=1}^L$ have arbitrary positive historical weights $a_j>0$, let $\Q\subseteq\R^{d_k}$ be any nonempty query domain, and suppose a separable approximation $\hat K(q,k)=\sum_{t=1}^{m_{\mathrm{feat}}} f_t(q)g_t(k)$---whose factor maps $f_t,g_t$ may be real- or complex-valued with no continuity or nonnegativity assumptions, provided $\hat K(q,k_j)$ is \emph{real-valued} on $\Q\times\{k_j\}_{j=1}^L$---satisfies
\begin{equation}\label{eq:rel_kernel}
\begin{aligned}
  (1-\gamma)K(q,k_j) \le \hat K(q,k_j) &\le (1+\gamma)K(q,k_j) \\
  &\forall q\in\Q,\; j\in[L],
\end{aligned}
\end{equation}
for some $\gamma\in[0,1)$ (which forces $\hat K(q,k_j)>0$). Then for every $\alpha\in(0,1]$:
\thmpart{(1) Linear-in-$\beta$ rank barrier:}
\begin{equation}\label{eq:linear_beta}
  m_{\mathrm{feat}} \;\ge\; \bigl\lceil R_\alpha(S,\Q)\,\beta(\alpha,\gamma)\bigr\rceil.
\end{equation}
The \emph{unrounded} lower bound $R_\alpha\beta(\alpha,\gamma)$ strictly exceeds the trace--Frobenius bound $R_\alpha\beta(\alpha,\gamma)^2$ whenever $R_\alpha\ge 1$ and $\beta(\alpha,\gamma)\in(0,1)$, whereas their integer ceilings satisfy $\lceil R_\alpha\beta\rceil\ge\lceil R_\alpha\beta^2\rceil$ and can coincide (e.g., $R_\alpha{=}2,\beta{=}0.4\implies\lceil 0.80\rceil{=}\lceil 0.32\rceil{=}1$). Bound~\eqref{eq:linear_beta} holds for both signed (real or complex) and nonnegative separable factorizations, although signed and nonnegative ranks need not coincide on general kernels.
\thmpart{(2) Diagonal-dominance strengthening:} Whenever $\alpha>(1+\gamma)/2$ (equivalently $\beta(\alpha,\gamma)>1/2$),
\begin{equation}\label{eq:full_rank_dd}
  m_{\mathrm{feat}} \;\ge\; R_\alpha(S,\Q).
\end{equation}
\thmpart{(3) Normalized-attention $\ell_1$ extension:} Without~\eqref{eq:rel_kernel}, any rank-$m_{\mathrm{feat}}$ matrix $\hat P$ approximating witness attention rows to $\norm{\hat P_{i,:}-p(q_i)}_1\le\varepsilon<\alpha$ satisfies $m_{\mathrm{feat}}\ge\lceil R_\alpha(S,\Q)\frac{\alpha-\varepsilon}{1+\varepsilon}\rceil$.
\thmpart{(4) Bounded-domain sharpness:} (a)~At $\alpha=(1+\gamma)/2$ (any $\gamma\in[0,1)$), $k_{1,2}=\pm\theta e_1$ with $\theta=\frac{1}{2}\ln\frac{1+\gamma}{1-\gamma}$ on compact $\Q=\{\pm e_1\}\subset B_2(0,1)$ yields $R_{(1+\gamma)/2}=2$ with exact rank-1 real positive approximant $\hat K\equiv\sqrt{1-\gamma^2}$, proving strictness of $\alpha>(1+\gamma)/2$ on bounded domains. (b)~For $r\ge 2$ orthogonal blocks of $k\ge 2$ identical unit keys $e_1,\dots,e_r$ ($L=rk$), exact $\alpha=1/k$ is unattained on any bounded ball because $e^{\ip{q}{k}}>0$. Yet for every $\alpha\in(\frac{r-1}{rk},\frac{1}{k})$, choosing $\rho=\ln\frac{k(r-1)\alpha}{1-k\alpha}$ yields a compact ball $\Q=B_2(0,\rho)$ on which $q_b^*=\rho e_b\in B_2(0,\rho)$ \emph{witnesses} $p_j(q_b^*)=\alpha$ (not necessarily attaining the supremum over $B_2(0,\rho)$, which remains strictly below $1/k$), certifying $R_\alpha(S,B_2(0,\rho))=rk$ and exact integer rank tightness $r_\pm=r_+=r=\lceil R_\alpha\alpha\rceil$.
\end{theorem}

\begin{proposition}[Non-Attainment Robustness]
\label{prop:attainment}
The suprema $\sup_{q\in\Q}p_j(q)$ are attained whenever $\Q$ is compact or finite, but Theorem~\ref{thm:selectivity} holds on open or unbounded $\Q$ without attainment via $\eta$-witnesses $p_{j_i}(q_i^{(\eta)})\ge\alpha-\eta$ as $\eta\downarrow 0$. Evaluating $\hat R_\alpha(S,\Q_{\mathrm{obs}})\le R_\alpha(S,\Q)$ on a finite query bank certifies a valid lower bound on $m_{\mathrm{feat}}$, never an upper bound on unseen queries.
\end{proposition}

\parhead{Representation-Class Scope and Architectural Implication.}
Theorem~\ref{thm:selectivity} restricts \emph{only} separable kernel feature rank $m_{\mathrm{feat}}$. It does \emph{not} rule out nonlinear recurrent memories, weighted atomic coresets, sparse retrieval, or hybrid attention architectures, nor does it establish mixed-precision quantization as the unique feasible design. Rather, it motivates preserving \emph{individually addressable} historical tokens on selective attention heads. On 32K pretrained traces (Appendix~\ref{app:neg_results}), empirical head selectivity spans more than two orders of magnitude within a single layer---reaching $\hat R_{0.10}^{\mathrm{fut}}=1{,}000$ on \texttt{Qwen2.5-7B} Layer~15 and $634.3$ on \texttt{Llama-3.1-8B} Layer~8---and tested low-rank key projections and centered polynomial sketches incur large exponential-kernel errors. We therefore turn next to quantized, individually addressable KV caches and derive composable fidelity guarantees for them.

% =============================================================================
\section{Certified Quantization}
\label{sec:cert_quant}
% =============================================================================

Quantizing individual historical key--value atoms preserves token identities and rotary positions without globally factorizing $e^{\ip{q}{k}}$. Theorem~\ref{thm:cert_quant} establishes four observational fidelity guarantees that map directly onto our compression pipeline (proofs in Appendix~\ref{app:thm2}): common-radius block composition for multi-block maintenance, scalar calibration for safe mass restoration, global quantization bounds, and contribution-weighted atom bounds that motivate sparse residual protection.

\begin{theorem}[Observational Fidelity Certificates for Quantized States]
\label{thm:cert_quant}
Let $S=\{(k_j,v_j)\}_{j=1}^L$ and $\hat S=\{(\hat k_j,\hat v_j)\}_{j=1}^L$ be $M$-admissible states on $\Q$ sharing the \emph{same positive historical weights} $a_j=\hat a_j>0$ for every atom $j\in[L]$ (with value admissibility enforced in exact real arithmetic by Euclidean ball projection $\hat v_j\leftarrow\hat v_j\min(1,M/\norm{\hat v_j}_2)$, or at an effective radius $M^{\mathrm{eff}}$ in finite precision; Section~\ref{sec:allocation}). Define the per-atom positive-lift distortion
\begin{equation}\label{eq:t_j}
  t_j(q) := \bigl|\ip{q}{k_j-\hat k_j}\bigr| + \log\!\left(1 + \frac{\norm{v_j-\hat v_j}_2}{M}\right),
\end{equation}
and the exact and decoded positive-lift weights $\pi_j(q,u):=P_j(q,u)/\sum_i P_i(q,u)$ and $\hat\pi_j(q,u):=\hat P_j(q,u)/\sum_i \hat P_i(q,u)$, where $P_j(q,u)=a_j e^{\ip{q}{k_j}}(1+\ip{u}{v_j}/(2M))$ and $\hat P_j(q,u)=a_j e^{\ip{q}{\hat k_j}}(1+\ip{u}{\hat v_j}/(2M))$ use the same weights $a_j$. (For representations with altered positive weights $\hat a_j>0$, adding the local log-weight discrepancy $|\log(a_j/\hat a_j)|$ to $t_j(q)$ in~\eqref{eq:t_j}---and $\max_{j\in[L]}|\log(a_j/\hat a_j)|$ to~\eqref{eq:thm_d1}---preserves Parts~(3)--(4) verbatim.)
\thmpart{(1) Common lift scaling and positive-cone composition:} For any disjoint partition $[L]=\bigsqcup_{b=1}^B I_b$ whose blocks $S_b,\hat S_b$ are $M_b$-admissible with block-local certificates $\tau^{(M_b)}(S_b,\hat S_b)\le\tau_b$, let $M\ge\max_b M_b$ be any common lift parameter. Then
\begin{equation}\label{eq:common_lift}
  P_{S_b}^{(M)}(q,u) = P_{S_b}^{(M_b)}\!\left(q,\tfrac{M_b}{M}u\right)
  \quad \forall\,q{\in}\Q,\;u{\in}B_2(0,1),
\end{equation}
so $\tau^{(M)}(S_b,\hat S_b)\le\tau^{(M_b)}(S_b,\hat S_b)\le\tau_b$. With common-$M$ weights $\hat\pi_b(q,u)=P_{\hat S_b}^{(M)}/\sum_a P_{\hat S_a}^{(M)}$ and denominator shares $\hat w_b(q)=D_{\hat S_b}/\sum_a D_{\hat S_a}$,
\begin{equation}\label{eq:cw_merge}
\begin{aligned}
  \tau^{(M)}(S,\hat S) &\le \sup_{q\in\Q,\;\norm{u}_2\le 1}\log\!\left(\sum_{b=1}^B \hat\pi_b(q,u) e^{\tau_b}\right) \\
  &\le \min\biggl\{\max_b \tau_b, \\
  &\qquad \sup_{q\in\Q}\log\!\left(1+3\sum_{b=1}^B \hat w_b(q)(e^{\tau_b}-1)\right)\biggr\}.
\end{aligned}
\end{equation}
For finite-horizon or unrestricted continuation bounds over $M_{\mathrm{suffix}}$-admissible suffixes, $M$ must additionally satisfy $M\ge\max\{\max_b M_b,\,M_{\mathrm{suffix}}\}$.

\thmpart{(2) Finite-horizon calibration and safe monotonicity:} Let $h(q):=\log(D_S(q)/D_{\hat S}(q))$ and assume finite log-mass extrema $-\infty < h_{\inf} := \inf_\Q h \le h_{\sup} := \sup_\Q h < +\infty$.
\thmpart{(2a) Exact Thompson optimum:} With $a(q)=F_S(q)/(2M)$, $b(q)=F_{\hat S}(q)/(2M)$, and
\begin{multline*}
  r_{\max}(a,b) := \frac{1}{1-\norm{b}_2^2}\Bigl[(1-\ip{a}{b}) \\
  + \sqrt{(1-\ip{a}{b})^2-(1-\norm{a}_2^2)(1-\norm{b}_2^2)}\Bigr],
\end{multline*}
the unique minimizer of $\tau(S,c\hat S)$ over $c>0$ is $\log c_\tau^*=\frac{1}{2}(\sup_\Q[h+\log r_{\max}(a,b)]+\inf_\Q[h-\log r_{\max}(b,a)])$, evaluated over the specified domain $\Q$ given access to these extrema.
\thmpart{(2b) Finite-horizon quasiconvexity and edge cases:} The map $\log c \mapsto d_H(S, e^{\log c}\hat S)$ is quasiconvex on $\R$. For $H{=}0$ ($\A_0(q)=\{0\}$), $d_0(S,c\hat S)\equiv\sup_\Q e(q)$ is constant in $c$; for $H\ge 1$, the infimum is attained (possibly on a flat optimal interval) at some $\log c_H^*\in[h_{\inf},h_{\sup}]$. For $s>0$ and $t\ge a_{q,s}e(q)$, enforcing the sign constraint $t-M\delta\ge 0$ before squaring---and handling the singleton case $t{=}0,e{=}0,B_\pm{=}C{=}0,A{>}0$ prior to the quadratic formula---yields exact Citardauq sublevel endpoints covering all degeneracies ($H{=}0$, $s{=}0$, zero value vectors, $A{=}0$ rays, $A{=}B_\pm{=}0$ plateaus, and infinite log-scale endpoints; Appendix~\ref{app:thm2}). Over the specified constraint domain $(\Q,\{\A_H(q)\})$, epigraph bisection certifies the optimal objective value to tolerance $\varepsilon$ in $O(\log(M/\varepsilon))$ feasibility queries (directly enumerable on finite grids and requiring an exact domain feasibility oracle over continuous sets; on flat optima, bisection certifies objective value rather than unique parameter recovery).
\thmpart{(2c) Safe monotone calibration:} If $h_{\inf}>0$ (uniform mass deficit), then for all $q\in\Q$, $s\ge 0$, and $0\le\log c_1\le\log c_2\le h_{\inf}$,
\begin{equation}\label{eq:safe_cal}
  \phi_{q,s}(c_2) \le \phi_{q,s}(c_1) \le \phi_{q,s}(1),
\end{equation}
strictly whenever $s>0$, $\log c_2>\log c_1$, and $\norm{F_{\hat S}(q)}_2<M$. Symmetrically, if $h_{\sup}<0$ (uniform mass surplus),~\eqref{eq:safe_cal} holds for all $h_{\sup}\le\log c_2\le\log c_1\le 0$.

\thmpart{(3) Sharp global quantization certificate:} With $\delta_K(\Q):=\sup_{q\in\Q,\,j\in[L]}|\ip{q}{k_j-\hat k_j}|$ and $\nu:=\max_j\norm{v_j-\hat v_j}_2$,
\begin{equation}\label{eq:thm_d1}
  \tau(S,\hat S) \;\le\; \delta_K(\Q) + \log\!\left(1+\frac{\nu}{M}\right),
\end{equation}
where $\log(1+\nu/M)$ is sharp for every $\nu\in[0,2M]$.

\thmpart{(4) Pointwise-minimum contribution-weighted certificate:} Either exact weights $\pi_j$ or decoded weights $\hat\pi_j$ suffice independently:
\begin{equation}\label{eq:pmin_cert}
\begin{aligned}
  \tau(S,\hat S) &\le \sup_{q\in\Q,\,\norm{u}_2\le 1}\min\biggl\{\log\sum_{j=1}^L \pi_j(q,u) e^{t_j(q)}, \\
                 &\qquad\qquad\qquad\qquad \log\sum_{j=1}^L \hat\pi_j(q,u) e^{t_j(q)}\biggr\} \\
                 &\le \min\biggl\{\sup_{q,u}\log\sum_{j=1}^L \pi_j(q,u)e^{t_j(q)}, \\
                 &\qquad\quad \sup_{q,u}\log\sum_{j=1}^L \hat\pi_j(q,u)e^{t_j(q)}\biggr\}.
\end{aligned}
\end{equation}
Both bounds in~\eqref{eq:pmin_cert} are never weaker than the max-weight surrogate $\sup_{q,u}\log(1+\sum_j\max\{\pi_j,\hat\pi_j\}(e^{t_j}-1))$ and are strictly tighter at any fixed $(q,u)$ where $\pi_j(q,u)\ne\hat\pi_j(q,u)$ on an atom with $t_j(q)>0$; on realizable states with uniform $t_j\equiv t>0$, max-weight exceeds~\eqref{eq:thm_d1}. Pointwise strictness does not by itself imply strictness after taking $\sup_{q,u}$ (Appendix~\ref{app:thm2}).
\end{theorem}

\parhead{Dual-Sphere Cost and Exact-Weight Modularity.}
Two structural properties connect Theorem~\ref{thm:cert_quant}(4) to practical protection scoring. First, for any fixed query $q$, evaluating $\sup_{\norm{u}_2\le 1}\sum_j\pi_j(q,u)(e^{t_j(q)}-1)$ reduces to a single affine-fractional problem whose quadratic extremum $\lambda^*(q)$ (Appendix~\ref{app:thm2}) requires $O(L(d_k+d_v))$ assembly and $O(d_v)$ root evaluation; the same formula applies separately to $\hat\pi$, but not to piecewise max-weight or the inner pointwise minimum. For fast $O(L)$ per-query upper bounding, we use
\begin{equation}\label{eq:u_free_pi}
  \pi_j(q,u) \le \pi_j^{\mathrm{ub}}(q) := p_j(q)\,\frac{1+\norm{v_j}_2/(2M)}{1-\norm{F_S(q)}_2/(2M)} \le 3\,p_j(q).
\end{equation}

Second, restoring a protected subset $U\subseteq[L]$ to exact BF16 sets $t_j(q)=0$ for every $j\in U$. Under pre-compression exact weights $\pi_j(q,u)$, the reference weights remain invariant to $U$, making the sampled \emph{additive empirical-mean} excess strictly modular in $U$ and exactly solved by top-$k$ sorting. By contrast, decoded-weight restoration shifts $\hat\pi_j$ within a bounded sandwich, and the \emph{uniform minimax} objective $\max_{q\in\Q_{\mathrm{cal}}}\sum_{j\notin U}\pi_j^{\mathrm{ub}}(q)(e^{t_j(q)}-1)$ is not solved by mean sorting (Appendix~\ref{app:thm2}). Finally, before moving to algorithm design, Proposition~\ref{prop:fixed_suffix} cautions that even worst-case-monotone scalar calibration can hurt individual non-adversarial suffixes.

\begin{proposition}[Fixed-Suffix Counterexample to Unconditional Calibration]
\label{prop:fixed_suffix}
Even when $h(q)>0$ and $c>1$ strictly lowers worst-case error $\phi_{q,s}(c)$ (Theorem~\ref{thm:cert_quant}(2)), it can raise error on a specific non-adversarial suffix $X$ whose $F_X(q)$ partially cancels $F_S(q)-F_{\hat S}(q)$. In 1D with $M{=}1$, $D_S{=}2$, $D_{\hat S}{=}1$, $F_S{=}+1/2$, $F_{\hat S}{=}-1/2$, $s{=}1$, and $F_X{=}+1$: scaling $c{=}1\to 2$ lowers worst-case error $3/4\to 2/3$ yet raises realized error $5/12\to 2/3$ ($+60\%$).
\end{proposition}

% =============================================================================
\section{Continuation-Aware Precision Allocation}
\label{sec:allocation}
% =============================================================================

We now translate the certificates of Sections~\ref{sec:aod}--\ref{sec:cert_quant} into an end-to-end compression pipeline. At each compression boundary, the cache executes three steps: (1)~per-head bit-packing with optional sparse BF16 residual protection (Algorithm~\ref{alg:quant}), (2)~causal continuation-risk profiling over an 8-tier precision menu, and (3)~exact discrete multiple-choice knapsack allocation under a global physical byte cap (Algorithm~\ref{alg:alloc}).

\parhead{Exact Byte Accounting and Problem Formulation.}
At a compression boundary after prefilling a prefix of length $L_{\mathrm{pre}}$, only the historical prefix $[0, T_{\mathrm{hist}}{-}1]$ ($T_{\mathrm{hist}}=L_{\mathrm{pre}}-W_{\mathrm{tail}}$) and the final $W_{\mathrm{tail}}{=}64$ unsealed tail queries $\Q_{\mathrm{cal}}^{(\ell,h)}$ (across the GQA query group) are observable. Every KV head chooses from the uniform-token-count 8-tier menu
\begin{multline*}
  \Mcal = \{\texttt{2b},\,\texttt{2b+prot},\,\texttt{K4V2},\,\texttt{K4V2+prot}, \\
  \texttt{4b},\,\texttt{4b+prot},\,\texttt{8b},\,\texttt{BF16}\},
\end{multline*}
using group-$32$ asymmetric \texttt{uint8} bit-packing (per-channel keys, per-token values~\cite{kivi}). For a packed head block of length $L$ with bit-widths $(b_k,b_v)$, group size $g{=}32$, padded dimensions $L'=g\lceil L/g\rceil$ and $d'_v=g\lceil d_v/g\rceil$, and $n_{\mathrm{prot}}$ protected tokens, the exact physical byte count is
\begin{equation}\label{eq:exact_bytes}
\begin{aligned}
  \mathrm{bytes}(\mathcal{B}) &= 32 + 4\mathbb{I}[\log c{\ne}0] + \mathbb{I}[b_k{=}b_v{=}16]\,2L(d_k+d_v) \\
  &\quad + \mathbb{I}[\min(b_k,b_v){<}16]\Bigl(\bigl\lceil L' d_k b_k/8\bigr\rceil + \bigl\lceil L d'_v b_v/8\bigr\rceil \\
  &\quad\quad + 4\bigl(d_k\lceil L/g\rceil + L\lceil d_v/g\rceil\bigr) \\
  &\quad\quad + \mathbb{I}[n_{\mathrm{prot}}{>}0]\bigl(n_{\mathrm{prot}}(2(d_k{+}d_v){+}4){+}16\bigr)\Bigr),
\end{aligned}
\end{equation}
accounting for the $32$~B block header (present for both quantized and \texttt{BF16} blocks), optional $4$~B scalar $\log c$, group-padded packed codes (exact for every tier in $\Mcal$, where either $b_k{=}b_v{=}16$ or $b_k,b_v\in\{2,4,8\}$ with $4\mid g$), FP16 scales/minima, sparse BF16 keys/values, \texttt{int32} indices, and $16$~B overlay header (skipped whenever $b_k{=}b_v{=}16$ or $n_{\mathrm{prot}}{=}0$).

Reserving exact BF16 bytes $B_{\mathrm{tail}}=4L_{\mathrm{lay}}H_{\mathrm{kv}}d W_{\mathrm{tail}}$ for the unsealed tail and any auxiliary retained metadata $B_{\mathrm{other}}$ ($0$ here) yields the usable historical budget
\begin{equation}\label{eq:avail_budget}
  B_{\mathrm{available}} := B_{\mathrm{total}} - B_{\mathrm{tail}} - B_{\mathrm{other}}.
\end{equation}
Given per-head candidate byte costs $b_{\ell,h,r}=\mathrm{bytes}(\mathcal{B}_{\ell,h,r})$ and supplied risk scores $\mathcal{R}_{\ell,h,r}$, precision allocation solves the discrete Multiple-Choice Knapsack Problem (MCKP):
\begin{equation}\label{eq:mckp_prob}
\begin{aligned}
  \min_{\{r_{\ell,h}\in\Mcal\}} &\sum_{\ell=0}^{L_{\mathrm{lay}}-1}\sum_{h=0}^{H_{\mathrm{kv}}-1} \mathcal{R}_{\ell,h,r_{\ell,h}} \\
  \text{s.t.}\quad &\sum_{\ell,h} b_{\ell,h,r_{\ell,h}} \le B_{\mathrm{available}}.
\end{aligned}
\end{equation}

\begin{algorithm}[t]
\caption{Continuation-Aware Quantization (Per-Head Packing)}
\label{alg:quant}
\footnotesize
\begin{algorithmic}[1]
\Require Head history $(K,V)\in\R^{L\times d_k}\times\R^{L\times d_v}$, causal queries $\Q_{\mathrm{cal}}\in\R^{m\times d_k}$, tier $(b_k,b_v,\rho_{\mathrm{prot}})\in\Mcal$, group size $g{=}32$.
\Ensure Packed block $\mathcal{B}$ and exact physical bytes $\mathrm{bytes}(\mathcal{B})$.
\State $M_b \gets \max_{j\in[L]}\norm{v_j}_2 + 10^{-12}$. \Comment{Block-local value radius}
\If{$b_k{=}16$ and $b_v{=}16$}
  \State Store exact BF16 $(K,V)$; \Return $\mathcal{B}$, $2L(d_k+d_v)+32$.
\EndIf
\State Pack $\hat K_{\mathrm{pk}} \gets \mathrm{PackUInt8}(K, b_k, \text{axis=channel}, g)$; unpack $\hat K$.
\State Pack $\hat V_{\mathrm{pk}} \gets \mathrm{PackUInt8}(V, b_v, \text{axis=token}, g)$; unpack $\hat V$.
\State Project $\hat v_j \gets \hat v_j \min(1, M_b/\max(\norm{\hat v_j}_2,10^{-12}))$ for $j\in[L]$.
\State $U \gets \emptyset$
\If{$\rho_{\mathrm{prot}} > 0$}
  \State $n_{\mathrm{prot}} \gets \max\!\bigl(1,\,\min\!\bigl(L,\,\lfloor(\mathrm{round}(2\rho_{\mathrm{prot}}L(d_k+d_v))-16)/(2(d_k+d_v)+4)\rfloor\bigr)\bigr)$.
  \State Compute exact $(F_S, \log D_S)$ on $\Q_{\mathrm{cal}}$ via chunked softmax.
  \For{$j = 1,\dots,L$ (chunked on GPU)}
    \State $\tilde t_j(q) \gets \min\!\bigl(20,\;|\ip{q}{k_j-\hat k_j}| + \log(1+\norm{v_j-\hat v_j}_2/M_b)\bigr)$.
    \State $\pi_j^{\mathrm{ub}}(q) \gets p_j(q)\,\frac{1+\norm{v_j}_2/(2M_b)}{\max(0.5,\,1-\norm{F_S(q)}_2/(2M_b))}$.
    \State $\bar c_j \gets \frac{1}{m}\sum_{q\in\Q_{\mathrm{cal}}} \pi_j^{\mathrm{ub}}(q)(e^{\tilde t_j(q)}-1)$. \Comment{Empirical priority}
  \EndFor
  \State $U \gets \mathrm{TopK}(\{\bar c_j\}_{j=1}^L,\, n_{\mathrm{prot}})$; store $(U, K_U, V_U)$ in sparse BF16.
\EndIf
\State $\mathcal{B} \gets (\hat K_{\mathrm{pk}}, \hat V_{\mathrm{pk}}, U, K_U, V_U, M_b)$; \Return $\mathcal{B}$, $\mathrm{bytes}(\mathcal{B})$ (Eq.~\eqref{eq:exact_bytes}).
\end{algorithmic}
\end{algorithm}

\begin{algorithm}[t]
\caption{AOD-Guided Precision Allocation}
\label{alg:alloc}
\footnotesize
\begin{algorithmic}[1]
\Require Prefill histories $\{(K_{\ell,h},V_{\ell,h})\}$ on $[0,T_{\mathrm{hist}}{-}1]$, causal tail queries $\Q_{\mathrm{cal}}^{(\ell,h)}$ on $[T_{\mathrm{hist}},L_{\mathrm{pre}}{-}1]$ ($W_{\mathrm{tail}}{=}64$), empirical layer weights $\{\hat w_\ell\}$, menu $\Mcal$, horizon $H\ge 0$ (default $H{=}256$), usable budget $B_{\mathrm{available}}$ (Eq.~\eqref{eq:avail_budget}), mode $\in\{\texttt{online}, \texttt{offline-guided}\}$.
\Ensure Per-head packed blocks $\{\mathcal{B}_{\ell,h}\}$ and feasibility/exactness flags.
\If{mode $= \texttt{offline-guided}$ and cached risk table $\{\bar{\mathcal{R}}_{\ell,h,r}\}$ exists}
  \State Solve~\eqref{eq:mckp_prob} via lines~19--28 for actual $(L, W_{\mathrm{tail}})$; pack via Alg.~\ref{alg:quant}; \Return.
\EndIf
\ForAll{KV heads $(\ell,h)$}
  \State Set head radius $M_{\ell,h}\gets\max_{j\in[L]}\norm{v_j}_2{+}10^{-12}$; compute exact $(F_S, \log D_S)$ and empirical max score $m_{\mathrm{hist}}(q)=\max_{j\in[L]}\ip{q}{k_j}$ on $\Q_{\mathrm{cal}}^{(\ell,h)}$.
  \ForAll{candidates $r\in\Mcal$}
    \State Evaluate $(\hat K_r, \hat V_r)$ (projected at $M_{\ell,h}$), integer cost $b_{\ell,h,r}=\mathrm{bytes}(\mathcal{B}_{\ell,h,r})$, and $(\hat F_r, \log \hat D_r)$.
    \If{$H = 0$}
      \State $\hat d_0(q) \gets \norm{F_S(q)-\hat F_r(q)}_2$.
    \Else
      \State $\log s_{\max}^{\mathrm{est}}(q) \gets \log H + m_{\mathrm{hist}}(q)$;\; $\log s^*(q) \gets \min(\log s_{\max}^{\mathrm{est}}, \frac{1}{2}(\log D_S+\log\hat D_r))$.
      \State $\mathcal{G}(q)\gets\{\log s_{\max}^{\mathrm{est}},\,\log s^*,\,\log s^*{-}0.5,\,\log s_{\max}^{\mathrm{est}}{-}1.0\}$.
      \State $\hat d_H(q) \gets \max\bigl(\norm{F_S{-}\hat F_r}_2,\max_{\log s\in\mathcal{G}(q)}\phi_{q,s}^{(M_{\ell,h})}(1)\bigr)$.
    \EndIf
    \State $\mathcal{R}_{\ell,h,r} \gets \hat w_\ell \cdot \frac{1}{|\Q_{\mathrm{cal}}|}\sum_{q\in\Q_{\mathrm{cal}}} \hat d_H(q)$. \Comment{Sampled surrogate}
  \EndFor
  \State Prune strictly dominated pairs $(b_{\ell,h,r}, \mathcal{R}_{\ell,h,r})$ (retaining LP-interior items).
\EndFor
\State \textbf{Exact Discrete Knapsack DP:} Let $b_{\min}=\sum_{\ell,h}\min_r b_{\ell,h,r}$.
\If{$b_{\min} > B_{\mathrm{available}}$}
  \State \Return diagnostic minimum-byte assignment (\texttt{feasible=\allowbreak False}; not authorization to exceed a strict cap).
\EndIf
\State Initialize frontier $\mathcal{F}\gets\{(0,0)\}$ over integer delta-bytes $\Delta b\le B_{\mathrm{available}}-b_{\min}$; \texttt{exact=True}.
\ForAll{KV heads $i = 1,\dots,L_{\mathrm{lay}}H_{\mathrm{kv}}$}
  \State Expand $\mathcal{F}'\gets\{(\Delta b + \Delta b_{i,r},\, R + \mathcal{R}_{i,r}) : (\Delta b,R)\in\mathcal{F},\; \Delta b+\Delta b_{i,r}\le B_{\mathrm{available}}-b_{\min}\}$.
  \State Sort by byte cost; Pareto prune ($10^{-12}$ tol.). If $|\mathcal{F}'|>250{,}000$, set \texttt{exact=False} and stride-thin keeping the max-byte endpoint.
\EndFor
\State Backtrack optimal $\{r_{\ell,h}^*\}$; pack $\{\mathcal{B}_{\ell,h}\}$ via Alg.~\ref{alg:quant}; \Return.
\end{algorithmic}
\end{algorithm}

\parhead{Finite-Precision Admissibility After Projection.}
Algorithm~\ref{alg:quant} projects decoded values onto $B_2(0,M_b)$ in \texttt{fp32} (\texttt{project\_admissible\_values\_gpu}) before casting to output format \texttt{prec} (unit roundoff $u_{\mathrm{prec}}$: $u_{\mathrm{bf16}}=2^{-8}$, $u_{\mathrm{fp16}}=2^{-11}$, $u_{\mathrm{fp32}}=2^{-24}$). Assume standard IEEE-754 round-to-nearest normal-range arithmetic: finite inputs, exact \texttt{fp32} scalar $M_b$ (or one extra factor $1+u_{\mathrm{fp32}}$ when converting a \texttt{fp64} scalar $M_b$ into \texttt{fp32} division), $d_v u_{\mathrm{fp32}}<1/2$ so that $\gamma_{d_v}:=d_v u_{\mathrm{fp32}}/(1-d_v u_{\mathrm{fp32}})<1$ yields a positive real denominator, and sequential or nonnegative tree sum-of-squares reduction (at most $d_v$ roundings along any dependency path for $v_i^2\ge 0$) without intermediate overflow or gradual underflow on vectors with $\norm{\hat v}_2>M_b$. Under these assumptions:
(i)~zero and tiny vectors ($\norm{\hat v}_2\le 10^{-12}\le M_b$) clamp the denominator at $10^{-12}$, giving $\mathrm{scale}=1$ and preserving exact zeros;
(ii)~the \texttt{fp32} Euclidean norm $\hat n=\mathrm{fl}(\norm{\hat v}_2)$ obeys $\norm{\hat v}_2\sqrt{1-\gamma_{d_v}}(1-u_{\mathrm{fp32}})\le\hat n\le\norm{\hat v}_2\sqrt{1+\gamma_{d_v}}(1+u_{\mathrm{fp32}})$, so both unprojected near-boundary vectors ($\hat n\le M_b<\norm{\hat v}_2$) and projected vectors ($\mathrm{fl}(M_b/\hat n)\cdot\hat v$) satisfy $\norm{\tilde v}_2\le\rho_{\mathrm{proj}}(d_v)M_b$, where
\begin{equation}\label{eq:higham_proj}
  \rho_{\mathrm{proj}}(d_v) := \frac{(1+u_{\mathrm{fp32}})^2}{(1-u_{\mathrm{fp32}})\sqrt{1-\gamma_{d_v}}}
\end{equation}
($\rho_{\mathrm{proj}}(128)\approx 1 + 4.00\times 10^{-6}$, or $1+4.05\times 10^{-6}$ with a \texttt{fp64}-to-\texttt{fp32} cast); and
(iii)~casting to \texttt{prec} scales norms by at most $1+u_{\mathrm{prec}}$, certifying universal normal-range admissibility at
\begin{equation}\label{eq:m_eff}
  M_b^{\mathrm{eff}} := (1 + u_{\mathrm{prec}})\,\rho_{\mathrm{proj}}(d_v)\, M_b.
\end{equation}
This effective radius bounds \emph{both} original and reconstructed values even when $M_b$ itself is computed via \texttt{fp32} \texttt{vector\_norm}, since original norms obey $\norm{v_j}_2\le M_b/((1-u_{\mathrm{fp32}})\sqrt{1-\gamma_{d_v}}) < M_b^{\mathrm{eff}}$.

Two alternative certifications exist. Projecting onto the guarded pre-cast radius $M_b/((1+u_{\mathrm{prec}})\rho_{\mathrm{proj}}(d_v))$ enforces $\norm{\mathrm{fl}(\hat v_j)}_2\le M_b$ for reconstructed vectors, provided original admissibility $\max_j\norm{v_j}_2\le M_b$ is verified separately (e.g., via $\max_j\mathrm{fl}_\uparrow(\norm{v_j}_2)\le M_b$). Alternatively, an independently computed upward-rounded joint envelope $\tilde M_b:=\max_{j\in[L]}\max\{\mathrm{fl}_\uparrow(\norm{v_j}_2),\,\mathrm{fl}_\uparrow(\norm{\hat v_j^{\mathrm{rec}}}_2)\}$ certifies both original and reconstructed values for any realized block without invoking a relative-error model. Empirical audits (Appendix~\ref{app:repro}) verify zero violations on synthetic (\texttt{bf16}/\texttt{fp16}/\texttt{fp32}) and real \texttt{Qwen2.5-0.5B} (\texttt{bf16}/\texttt{fp32}) tokens, though finite numerical tests serve strictly as sanity checks rather than universal arithmetic proofs.

\begin{proposition}[Suboptimality of Convex-Hull Greedy for Discrete Knapsack]
\label{prop:mckp}
Lower-convex-hull marginal-slope greedy~\cite{sinha1979} solves only the continuous LP relaxation of MCKP, not discrete MCKP: it incurs a $+34.75\%$ risk gap when pruning an LP-dominated interior item (Head~0 $\{(0,10.0),(3,5.1),(6,0.0)\}$, Head~1 $\{(0,10.0),(2,9.0)\}$ at $B{=}5$) and a $+20.88\%$ gap from hull boundary packing slack (Head~0 $\{(0,10.0),(4,2.0)\}$, Heads~1--2 $\{(0,10.0),(3,4.1)\}$ at $B{=}6$).
\end{proposition}

\parhead{Optimality Scope and Surrogate Qualifications.}
We strictly separate three layers inside Algorithms~\ref{alg:quant}--\ref{alg:alloc}:
\runitem{(1) Exact discrete optimization over a supplied risk table:} Within each head $(\ell,h)$, every candidate tier $r\in\Mcal$ is evaluated at the same head-local radius $M_{\ell,h}$ (computed once from uncompressed $V_{\ell,h}$) and empirical suffix domain $[0, H e^{m_{\mathrm{hist}}(q)}]$, ensuring direct intra-head comparability, while cross-head sums weight each head's Euclidean output-scale risk by its empirical layer sensitivity $\hat w_\ell$. Whenever $b_{\min}\le B_{\mathrm{available}}$ and Algorithm~\ref{alg:alloc}'s $250{,}000$-state frontier cap does not trigger (satisfied on $100\%$ of our 4K--32K runs, $<5$~ms for 112--256 heads), the DP returns the global optimum of~\eqref{eq:mckp_prob} for the supplied table up to its $10^{-12}$ dominance tolerance. When $B_{\mathrm{available}}<b_{\min}$, the returned minimum-byte configuration (\texttt{feasible=False}) is strictly diagnostic rather than authorization to exceed a strict deployment memory cap (a strict caller must reject or reconfigure the request). Throughout, discrete DP optimality over a supplied table does \emph{not} imply exact optimization of true future inference error or uniform physical $d_H$.
\runitem{(2) Continuous-relaxation surrogate and score envelope:} For $H>0$, lines~11--13 of Algorithm~\ref{alg:alloc} sample five masses $\{0\}\cup\mathcal{G}(q)$ inside the \emph{continuous suffix-mass relaxation} $[0,\,H e^{m_{\mathrm{hist}}(q)}]$, where $m_{\mathrm{hist}}(q):=\max_{j\in[L]}\ip{q}{k_j}$ is an empirical historical score envelope rather than a certified future-query/key envelope. Because sampled masses need not belong to the physically attainable set $\A_H(q)$, the valid inequality is
\[
  \hat d_H(q) \;\le\; d_H^{\mathrm{cont\text{-}relax}}(q)
\]
(evaluated at envelope $e^{m_{\mathrm{hist}}(q)}$), not a universal lower bound on exact physical $d_H(q)$ (e.g., at $H{=}1$ with $\A_1=\{0,1\}$, $D_S{=}0.05, D_{\hat S}{=}0.005$, the unattainable geometric mean $s^*\approx 0.0158$ gives error $0.5195$ vs.\ physical $0.0426$). Moreover, $s^*(q)=\sqrt{D_S(q)D_{\hat S}(q)}$ maximizes only the mixing-weight discrepancy $|a_{q,s}-b_{q,s}(1)|$, not necessarily $\phi_{q,s}(1)$ (e.g., $s{=}0$ achieves $1.80$ vs.\ $\phi(s^*){=}1.42$ on a 1D witness).
\runitem{(3) Empirical protection priorities:} Clipped scores $\bar c_j$ ($\tilde t_j\le 20$, averaged over $\Q_{\mathrm{cal}}$) are empirical protection priorities, never unconditional Thompson certificates.

\parhead{Offline-Guided Allocation Variant.}
Online profiling across 8 tiers takes $1.9$--$12.7$~s per request on RTX~3090 (Section~\ref{sec:systems}). \emph{Offline-guided allocation} (Algorithm~\ref{alg:alloc}, lines~1--3) averages per-head risk tables across disjoint calibration documents and runs exact-integer per-prompt DP re-budgeting plus online residual protection ($0.21$--$1.73$~s); Section~\ref{sec:exp_2x2} isolates it against byte-matched \texttt{Offline-Guided Current-Output-Error}.

% =============================================================================
\section{Streaming Maintenance}
\label{sec:streaming}
% =============================================================================

Section~\ref{sec:allocation} addresses compression at a single prefix boundary. Long-running inference sessions must instead compress incoming tokens incrementally across multiple boundaries without repeatedly decoding and re-quantizing older blocks.

\begin{theorem}[Single-Seal Streaming Maintenance]
\label{thm:single_seal}
Suppose an online cache partitions historical tokens into disjoint chronological blocks $B_1,\dots,B_K$ sealed \emph{exactly once} into immutable compressed states $\hat S_{B_b}$. Let $M_b^{\mathrm{eff}}\ge\max_j\norm{v_j}_2$ denote an effective block value radius bounding \emph{both} original values $v_j$ and finite-precision reconstructed values $\hat v_j^{\mathrm{rec}}$ (e.g., via~\eqref{eq:m_eff} under $d_v u_{\mathrm{fp32}}<1/2$ or the joint upward-rounded envelope $\tilde M_b$), and suppose each block satisfies $\tau^{(M_b^{\mathrm{eff}})}(S_{B_b},\hat S_{B_b})\le\tau_b$ on a certified domain $\Q$, while the unsealed tail $B_{\mathrm{tail}}$ remains exact ($\tau_{\mathrm{tail}}{=}0$, $M_{\mathrm{tail}}$-admissible). Then for any common lift parameter $M\ge\max\{\max_b M_b^{\mathrm{eff}},\,M_{\mathrm{tail}}\}$ (and additionally $M\ge M_{\mathrm{suffix}}$ for continuation bounds over $M_{\mathrm{suffix}}$-admissible suffixes), the composite historical state satisfies
\begin{equation}\label{eq:single_seal}
  \tau^{(M)}\!\left(\sum_{b=1}^K S_{B_b}+S_{\mathrm{tail}},\;\sum_{b=1}^K \hat S_{B_b}+S_{\mathrm{tail}}\right)
  \;\le\; \max_{1\le b\le K} \tau_b.
\end{equation}
\end{theorem}

Theorem~\ref{thm:single_seal} transports block-local certificates at $M_b^{\mathrm{eff}}$ to common $M$ via~\eqref{eq:common_lift} and applies strictly to \emph{corresponding historical states} on $\Q$. It must be distinguished from four separate effects: (i)~non-accumulation across independently sealed blocks ($\max_b\tau_b$ vs.\ $\sum_b\tau_b$), (ii)~repeated recompression of the same block, (iii)~floating-point arithmetic rounding across $K$ summands, and (iv)~closed-loop perturbation of future queries, keys, and values during multi-step decoding. Because packed blocks are retained for all $K$ segments, memory scales \emph{linearly} with stream length ($\approx 0.25\times$ BF16 bytes), not in constant memory.

\parhead{Conditional Multi-Layer Propagation Model.}
The certificates above operate at the level of individual attention heads. To connect per-head perturbations to next-token logits and motivate empirical layer depth weights $\{\hat w_\ell\}$ without overclaiming full-model guarantees, we formalize a conditional propagation bound over an intervened downstream map.

\begin{proposition}[Conditional Multi-Layer Propagation and Closed-Loop Distinction]
\label{prop:multilayer}
Fix an input prefix $x_{1:t-1}$ and let $E=(E_0,\dots,E_{L_{\mathrm{lay}}-1})$ be additive attention perturbations injected at each layer $\ell$ prior to residual addition, post-attention normalization, MLP sub-block, and downstream layers. Let $\Phi(E)\in\R^{|\mathcal{V}|}$ be the resulting next-token logit vector (recomputing all downstream states and LM head), $z_t=\Phi(0)$, $\hat z_t=\Phi(E)$, and $H^{(m)}:=(E_0,\dots,E_{m-1},0,\dots,0)$ for $m=0,\dots,L_{\mathrm{lay}}$.
\thmpart{(1) Hybrid-state telescoping bound:} If for each $\ell$ the single-coordinate map $e_\ell\mapsto\Phi(E_0,\dots,E_{\ell-1},e_\ell,0,\dots,0)$ is uniformly $L_\ell^{\mathrm{down}}$-Lipschitz from Frobenius norm to logit $\ell_\infty$ norm along the segment joining $H^{(\ell)}$ to $H^{(\ell+1)}$ (not merely at $0$), then
\begin{equation}\label{eq:multilayer_tele}
  \norm{\hat z_t-z_t}_\infty \;\le\; \sum_{\ell=0}^{L_{\mathrm{lay}}-1} L_\ell^{\mathrm{down}}\norm{E_\ell}_F.
\end{equation}
\thmpart{(2) Smoothness-qualified Taylor remainder:} If $\Phi$ is continuously differentiable on a convex neighborhood of $\{tE:t\in[0,1]\}$ (away from zero-norm normalization singularities) with Jacobian $J$ satisfying $\norm{J(tE)-J(0)}_{2\to\infty}\le Kt\norm{E}_F$ for $t\in[0,1]$ ($\norm{E}_F^2:=\sum_\ell\norm{E_\ell}_F^2$), then
\begin{equation}\label{eq:multilayer_taylor}
  \norm{\hat z_t - z_t - \sum_{\ell=0}^{L_{\mathrm{lay}}-1} J_\ell(0)E_\ell}_\infty \;\le\; \frac{K}{2}\sum_{\ell=0}^{L_{\mathrm{lay}}-1}\norm{E_\ell}_F^2,
\end{equation}
where $J_\ell(0)=\partial\Phi/\partial E_\ell|_{E=0}$. Practical allocation weights $\{\hat w_\ell\}$ are empirically measured directional sensitivities at $\epsilon{=}0.5$ on disjoint calibration text (Appendix~\ref{app:sensitivity}); they are \emph{not} certified uniform Lipschitz constants $L_\ell^{\mathrm{down}}$.
\thmpart{(3) Single-step margin vs.\ closed-loop trajectory:} On identical prefix $x_{1:t-1}$, $\norm{\hat z_t-z_t}_\infty<\frac{1}{2}\mathrm{margin}(z_t)$ certifies single-step greedy token identity, where $\mathrm{margin}(z_t):=z_{t,y_t^*}-\max_{y\ne y_t^*}z_{t,y}>0$, but neither single-head bounds nor single-step margins establish multi-step trajectory equivalence.
\end{proposition}

\begin{figure*}[t]
\centering
\includegraphics[width=\textwidth]{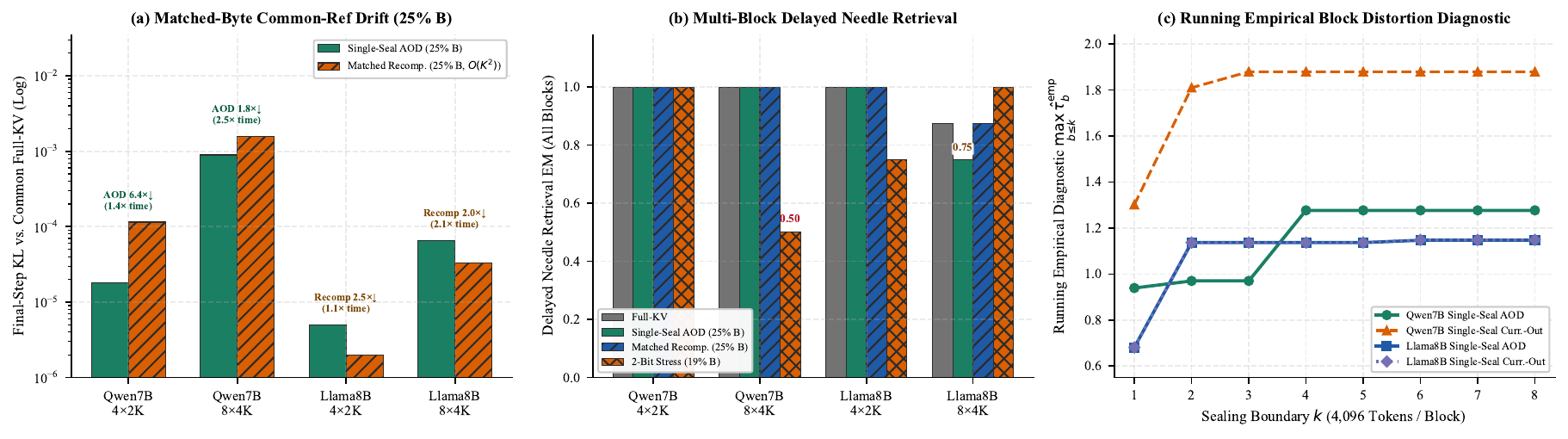}
\caption{\textbf{Multi-Boundary Streaming Maintenance on Pretrained 7B/8B Models (RTX~3090 CUDA).} \textbf{(a)}~Common-reference matched-byte ($25.1\%$--$25.4\%$~B) final-step KL vs.\ Full-KV (log scale) comparing single-seal AOD against $O(K^2)$ global recompression (exact values in Table~\ref{tab:streaming}). \textbf{(b)}~Delayed needle retrieval EM across all planted blocks, alongside the separate $19\%$~B 2-bit stress test. \textbf{(c)}~Running empirical block-level distortion diagnostic $\max_{b\le k}\hat\tau_b^{\mathrm{emp}}$ (an empirical streaming diagnostic, not a uniform domain $\tau$ certificate) across the eight 4K sealing boundaries.}
\label{fig:streaming}
\end{figure*}

\begin{table*}[t]
\centering
\scriptsize
\setlength{\tabcolsep}{2.9pt}
\caption{Multi-Boundary Streaming Lifecycle (RTX~3090 CUDA), Separating Common Full-KV Reference Sessions. Columns~2--4 compare \texttt{Single-Seal AOD} and \texttt{Matched Recomp.}\ ($O(K^2)$ global re-allocation) at matched $25.1\%$--$25.4\%$~B against their common matched-control \texttt{Full-KV} reference (zero reference mixing). Columns~5--7 report the separate stress-test session (\texttt{Single-Seal AOD}, \texttt{Single-Seal OutErr}, and $19\%$~B \texttt{2-Bit Stress}) against that session's common \texttt{Full-KV} reference, preserving all archived values intact. $\hat\tau_{\max}^{\mathrm{emp}}$ is the running empirical block diagnostic.}
\label{tab:streaming}
\resizebox{\textwidth}{!}{%
\begin{tabular}{@{}lrrr|rrr@{}}
\toprule
 & \multicolumn{3}{c|}{\textbf{Matched-Byte Common-Ref.\ Control ($25.1\%$--$25.4\%$~B)}} & \multicolumn{3}{c}{\textbf{Separate Stress-Test Ref.\ Session}} \\
Stream & Full-KV & Single-Seal AOD & Matched Recomp.\ ($O(K^2)$) & Single-Seal AOD$^\ddagger$ & Single-Seal OutErr & 2-Bit Stress ($19\%$~B) \\
($\text{Blks}\times\text{Len}$) & (EM) & (EM / KL / $\hat\tau_{\max}^{\mathrm{emp}}$ / maint) & (EM / KL / maint) & (KL) & (EM / KL / $\hat\tau_{\max}^{\mathrm{emp}}$) & (EM / KL) \\
\midrule
\texttt{Qwen7B} $4{\times}2\text{K}$ & $1.000$ & $1.000/\mathbf{.000018}/1.39/5.8\text{s}$ & $1.000/.000115/8.1\text{s}$ & $.000018$ & $1.000/.000062/1.83$ & $1.000/.000368$ \\
\texttt{Qwen7B} $8{\times}4\text{K}$ & $1.000$ & $1.000/\mathbf{.000892}/1.28/15.4\text{s}$ & $1.000/.001582/38.5\text{s}$ & $.000895$ & $1.000/.001821/1.88$ & $.500/.008883$ \\
\texttt{Llama8B} $4{\times}2\text{K}$ & $1.000$ & $1.000/.000005/1.18/15.2\text{s}$ & $1.000/\mathbf{.000002}/17.1\text{s}$ & $.000146$ & $1.000/.000006/1.18$ & $.750/.009787$ \\
\texttt{Llama8B} $8{\times}4\text{K}$ & $.875$ & $.750/.000066/1.15/32.0\text{s}$ & $.875/\mathbf{.000033}/68.1\text{s}$ & $.000065$ & $.875/.000051/1.15$ & $1.000/.007294$ \\
\bottomrule
\multicolumn{7}{@{}L{16.4cm}@{}}{\scriptsize $^\ddagger$Across all four streams, the archived streaming logs verify identical \emph{scalar} final logit $\ell_2$ norms (\texttt{final\_last\_logits\_norm}: $1064.6193$, $1289.1787$, $775.9899$, $725.0240$) and identical cumulative $\hat\tau_{\max}^{\mathrm{emp}}$ for \texttt{Single-Seal AOD} between both sessions (complete logit vectors were not archived, so scalar norm equality does not by itself prove full-vector identity). Between the two sessions, the single-pass \texttt{Full-KV} reference norm shifted slightly under FlashAttention-2 split-KV reduction (e.g., \texttt{Llama} $4\times 2\text{K}$ $773.3141\to 778.0872$), yielding $0.000005$ vs.\ $0.000002$ against the common matched-control reference vs.\ $0.000146$ against the separate stress-test reference.}
\end{tabular}}
\end{table*}

\parhead{Streaming Stress Test and Matched-Byte Control.}
Table~\ref{tab:streaming} and Fig.~\ref{fig:streaming} evaluate multi-boundary streams ($4\times 2048$ and $8\times 4096$ tokens) planting a delayed retrieval needle in every block, comparing single-seal maintenance ($25.1\%$--$25.4\%$~B) against an exact \emph{matched-byte recompression control} ($25.1\%$--$25.4\%$~B, $O(K^2)$ global re-allocation of all prior blocks at every boundary) against a common \texttt{Full-KV} reference, alongside a separate $19\%$~B 2-bit stress-test session. Single-seal AOD keeps the empirical block diagnostic $\hat\tau_{\max}^{\mathrm{emp}}\le 1.39$, avoids $O(K^2)$ repacking ($1.1\times$--$2.5\times$ faster maintenance: $15.4$~s vs.\ $38.5$~s on \texttt{Qwen} $8\times 4\text{K}$; $32.0$~s vs.\ $68.1$~s on \texttt{Llama} $8\times 4\text{K}$), and cuts final-step KL $6.4\times$ ($4\times 2\text{K}$) and $1.77\times$ ($8\times 4\text{K}$) below matched-byte recompression on \texttt{Qwen2.5-7B} while retaining $8/8$ needles where the separate 2-bit stress test drops to $4/8$. On \texttt{Llama-3.1-8B}, both matched-byte policies remain at near-zero KL ($\le 6.6\times 10^{-5}$~nats), and global recompression with newer chunk queries achieves lower realized KL ($0.000002$ vs.\ $0.000005$ at $4\times 2\text{K}$; $0.000033$ vs.\ $0.000066$ and $7/8$ vs.\ $6/8$ EM at $8\times 4\text{K}$) at $1.1\times$--$2.1\times$ maintenance cost. Single sealing therefore does \emph{not} universally minimize realized model-level KL: Theorem~\ref{thm:single_seal} guarantees compositional historical-state stability without cross-block accumulation, not universal superiority over adaptive global recompression at higher compute cost.

% =============================================================================
\section{Experimental Evaluation}
\label{sec:experiments}
% =============================================================================

We now evaluate our framework on pretrained LLMs to answer three empirical questions: (i)~whether replacing current-output-error with AOD reduces held-out post-compression KL at matched physical byte caps in both online and low-overhead offline-guided modes, (ii)~how it compares against external and local competing baselines and component ablations, and (iii)~how compression affects downstream task metrics and tight storage floors.

\subsection{Protocol, 47-Token Continuation Metric, and Clustering Structure}

We evaluate \path{Qwen/Qwen2.5-7B-Instruct}~\cite{qwen25} ($28$ layers, $28$Q/$4$KV, $7{:}1$ GQA, $112$ KV heads total) and \path{meta-llama/Llama-3.1-8B-Instruct}~\cite{llama3} ($32$ layers, $32$Q/$8$KV, $4{:}1$ GQA, $256$ KV heads total) on an NVIDIA RTX~3090 (24~GiB, \texttt{bfloat16}) using our physically packed KV cache ($100\%$ \path{torch.profiler}-verified \path{flash_attention}; verification details in Appendix~\ref{app:repro}). Our evaluation spans two matched-budget ($25\%$ physical byte cap) suites sharing zero documents, entities, or answers between calibration, development/validation, and final evaluation splits:
\runitem{Primary strict-cap $2\times 2$ factorial ($600$ model-context-prompt evaluations, $220$ unique prompt IDs):} Across all six \texttt{(model, context)} cells---4K, 8K, and 32K for both models---each cell evaluates $n{=}100$ prompts ($50$ \texttt{LongBench}~\cite{longbench} with official per-task token limits and zero character truncation + $50$ disjoint \texttt{RULER}~\cite{ruler} tasks), isolating \texttt{Online}/\texttt{Offline} $\times$ \texttt{AOD}/\texttt{Current-Output} under exact integer byte budgeting ($\le 25.00\%$ on $600/600$ evaluations).
\runitem{Secondary multi-baseline and ablation suite ($460$ model-context-prompt evaluations, $180$ prompt IDs, plus two 4K $20\%$ storage-floor runs, $n{=}50$ each):} Evaluates $11$ compression policies and 4K component ablations across 4K ($n{=}100$), 8K ($n{=}100$), and 32K ($n{=}30$ \texttt{RULER}) per model. All $460/460$ \texttt{(model, context, doc\_id)} triples overlap directly with the primary $600$-evaluation suite (which adds $100$ 32K \texttt{LongBench} and $40$ 32K \texttt{RULER} evaluations); the two suites are therefore \emph{not} independent replications.

\begin{figure*}[t]
\centering
\includegraphics[width=\textwidth]{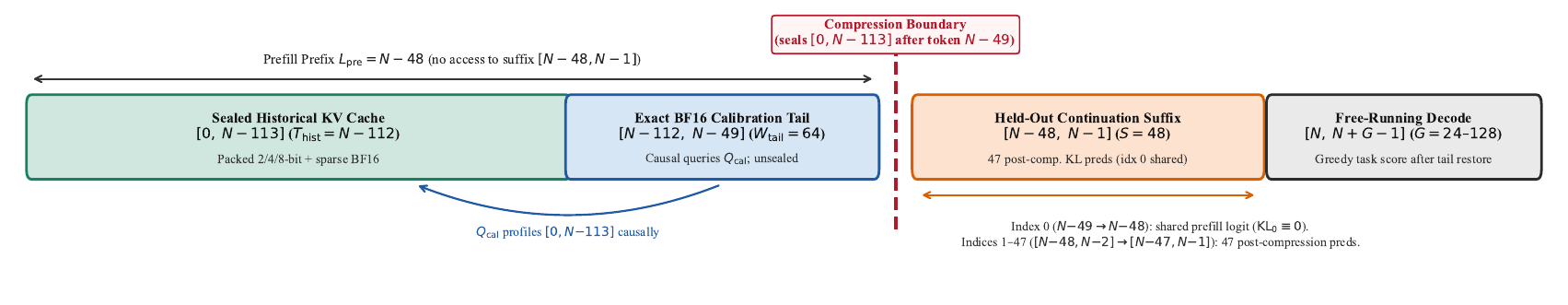}
\caption{\textbf{Exact 0-Based Token-Index Timeline for Every Evaluated Prompt ($N\in[1{,}551, 32{,}765]$).} Historical sealing uses only causal queries from the exact BF16 tail strictly before the disjoint $48$-token suffix enters; excluding the shared prefill index-0 prediction ($\mathrm{KL}_0\equiv 0$) yields the principal $47$-token post-compression metric $\mathrm{KL}_{47}$ (Section~\ref{sec:experiments}).}
\label{fig:timeline}
\end{figure*}

\parhead{Causal Timeline and Principal 47-Token KL Metric.}
Fig.~\ref{fig:timeline} shows the exact 0-based token-index partition verified in both code and all archived records ($N\in[1{,}551,32{,}765]$; Appendix~\ref{app:repro}). Each prompt is split \emph{before} prefill into \texttt{prefix\_ids} ($[0, N{-}49]$, $L_{\mathrm{pre}}=N{-}48$) and held-out \texttt{suffix\_ids} ($[N{-}48, N{-}1]$, $S=48$). Historical tokens $[0, N{-}113]$ ($T_{\mathrm{hist}}=N{-}112\ge 1{,}439$) are sealed using post-RoPE calibration queries from the exact BF16 tail $[N{-}112, N{-}49]$ ($W_{\mathrm{tail}}=64$), strictly disjoint from the held-out suffix. During teacher-forced evaluation, \texttt{suffix\_ids} enters at \texttt{position\_ids} $[N{-}48, N{-}1]$ under an explicit bottom-right causal mask; free-running greedy generation restores the exact tail to $[N{-}112, N{-}49]$, re-feeds $[N{-}48, N{-}1]$, and decodes from position $N$ (using official per-task token limits of $32$--$128$ on \texttt{LongBench} in the primary factorial, and $24$ tokens in the secondary multi-baseline suite).

Our principal inference fidelity metric is the per-prompt arithmetic mean of the \textbf{47 genuinely post-compression forward KL divergences} between exact Full-KV and compressed next-token distributions:
\[
  \mathrm{KL}_{47} := \frac{1}{47}\sum_{i=1}^{47}\sum_{v\in\mathcal{V}} P_{\mathrm{full}}^{(i)}(v)\log\frac{P_{\mathrm{full}}^{(i)}(v)}{P_{\mathrm{comp}}^{(i)}(v)},
\]
computed in \texttt{float32} at temperature $T{=}1.0$ over the full vocabulary $\mathcal{V}$ ($152{,}064$ for \texttt{Qwen}; $128{,}256$ for \texttt{Llama}) for queries $[N{-}48, N{-}2]$ predicting targets $[N{-}47, N{-}1]$, then averaged equally across prompts (or within document clusters). In the archived JSON logs, \texttt{next\_token\_kl} averages $48$ predictions including index~0 ($N{-}49\to N{-}48$), which reuses the shared uncompressed prefill logit ($\mathrm{KL}_0\equiv 0$ identically for every policy); since $S{=}48$ on $100\%$ of prompts, $\mathrm{KL}_{47}=\frac{48}{47}\mathrm{KL}_{48}$ exactly on every record (and is logged directly as \texttt{next\_token\_kl\_47} in the primary factorial), scaling absolute KL means and confidence intervals uniformly by $48/47$ while leaving relative reductions, win/loss counts, and all $p$-values invariant.

\parhead{Document Provenance, Clustering Reconciliation, and Hyperparameter Scope.}
The $600$ primary model-context-prompt evaluations are \emph{not} $600$ independent prompts; they derive from \textbf{$220$ unique prompt IDs}:
(i)~$50$ \texttt{LongBench} IDs at 4K and 8K ($13$ \texttt{hotpotqa}, $13$ \texttt{qasper}, $13$ \texttt{multifieldqa\_en}, $11$ \texttt{lcc}) plus $50$ \texttt{LongBench} IDs at 32K ($10$ each of \texttt{narrativeqa}, \texttt{multifieldqa\_en}, \texttt{hotpotqa}, \texttt{lcc}, \texttt{repobench-p}), where \emph{30 of the 32K IDs} (\texttt{000}--\texttt{009} of \texttt{hotpotqa}, \texttt{multifieldqa\_en}, and \texttt{lcc}) overlap with 4K/8K, leaving $20$ new 32K-only IDs ($10$ \texttt{narrativeqa} + $10$ \texttt{repobench-p}) and $50+20=70$ unique \texttt{LongBench} IDs; and
(ii)~$150$ \texttt{RULER} IDs ($50$ per context length across $50$ base task IDs), giving $70+150=220$ unique prompt IDs ($460$-evaluation secondary suite: $180$ prompt IDs, $179$ passages, $100$ base clusters). Content-hashing all $70$ \texttt{LongBench} contexts from the pinned archive identifies three shared-passage pairs (\texttt{multifieldqa\_en} \texttt{009}/\texttt{012}, \texttt{narrativeqa} \texttt{000}/\texttt{008}, and \texttt{narrativeqa} \texttt{002}/\texttt{009}), yielding \textbf{$217$ exact source passages} and \textbf{$117$ base clusters} when also collapsing \texttt{RULER} context lengths (alongside $219$ passages / $119$ base clusters if collapsing \texttt{multifieldqa\_en} only). A machine-readable provenance table enumerating every calibration ($15$ disjoint \texttt{RULER} prompts, $5$ per length), development, and evaluation document accompanies the release (Appendix~\ref{app:repro}), confirming zero document/answer overlap between calibration and evaluation and identical candidate menus and causal prefix/tail inputs across all four strict-cap policies. Prompts are mutually distinct within any single \texttt{(model, context)} cell. All pooled analyses preserve paired dependence via 10,000-resample cluster-bootstrap 95\% CIs across primary ($220$-ID), passage ($219$- and $217$-passage), and base-cluster ($119$- and $117$-base) granularities, paired with explicit Holm--Bonferroni~\cite{holm1979} multiplicity families.

Regarding hyperparameter provenance, $H{=}256$ was set prior to live evaluation, and offline sweeps across all tested configurations yield identical discrete head allocations for all positive horizons $H\in\{32,128,256,512,2048,\infty\}$ (Fig.~\ref{fig:hidden_mass}(c)). Because broader pipeline choices (the 8-tier menu, $+1\%$ protection fraction, $W_{\mathrm{tail}}{=}64$, $\epsilon{=}0.5$ depth-weight probe, and 5-point relaxation grid) were refined on earlier development traces without external preregistration, we present our factorial tests as controlled empirical evidence rather than an externally preregistered confirmatory trial.

\subsection{Primary Controlled Evaluation: Strict-Cap 600-Evaluation \texorpdfstring{$2\times 2$}{2x2} Factorial}
\label{sec:exp_2x2}

\begin{figure*}[t]
\centering
\includegraphics[width=\textwidth]{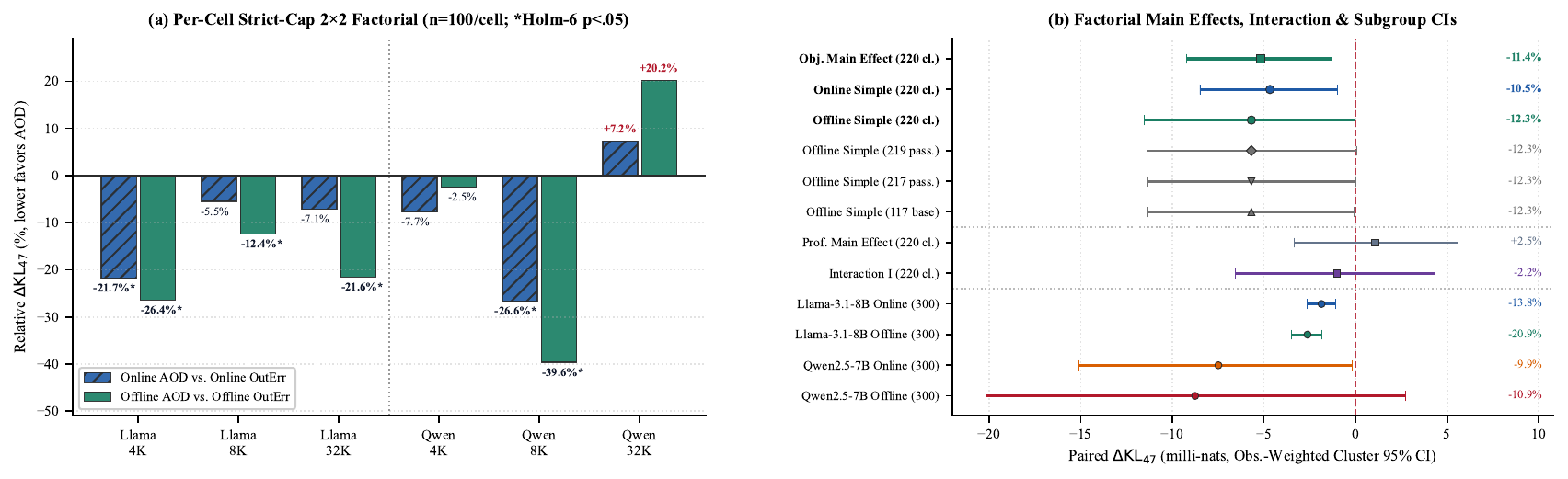}
\caption{\textbf{Primary Controlled Evaluation: Strict-Cap 600-Evaluation ($220$-Prompt-ID) $2\times 2$ Factorial (RTX~3090 CUDA, $0/600$ Cap Violations).} \textbf{(a)}~Per-cell relative $\Delta\mathrm{KL}_{47}$ ($n{=}100$/cell; $*$: Holm-6 Wilcoxon $p<0.05$). \textbf{(b)}~Paired observation-weighted cluster-bootstrap 95\% CIs in milli-nats across all five factorial effects (showing primary $220$-ID alongside $219$-/$217$-passage and $117$-base clustering for the simple contrasts) and model subgroups (exact values in Table~\ref{tab:factorial_2x2_600}).}
\label{fig:factorial_quality}
\end{figure*}

\begin{table*}[t]
\centering
\scriptsize
\setlength{\tabcolsep}{2.5pt}
\caption{Primary Controlled Evaluation: Strict-Cap $600$-Evaluation ($220$-ID / $217$-Exact-Passage / $117$-Base-Cluster) $2\times 2$ Factorial (\texttt{Online}/\texttt{Offline} $\times$ \texttt{AOD}/\texttt{Current-Output}), Separated Task Metrics, and Five-Effect Factorial Decomposition (RTX~3090 CUDA, $0/600$ Cap Violations). Cell rows evaluate $n{=}100$ prompts ($50$ untruncated \texttt{LongBench} + $50$ \texttt{RULER}) with Holm-6 Wilcoxon $p$-values; pooled/model rows report 220-ID cluster 95\% bootstrap CIs in nats. \texttt{LongBench} uses verbatim official task-specific metrics.}
\label{tab:factorial_2x2_600}
\resizebox{\textwidth}{!}{%
\begin{tabular}{@{}lrrrrrrrr@{}}
\toprule
Slice ($n$ / cl.) & On.\ OutErr & On.\ AOD & Online $\Delta\mathrm{KL}_{47}$ & Off.\ OutErr & Off.\ AOD & Offline $\Delta\mathrm{KL}_{47}$ & LongBench Score (Official Metrics) & RULER EM \\
 & $\mathrm{KL}_{47}$ & $\mathrm{KL}_{47}$ & (Holm-6 $p_W$ / 220-cl.\ CI) & $\mathrm{KL}_{47}$ & $\mathrm{KL}_{47}$ & (Holm-6 $p_W$ / 220-cl.\ CI) & Full / OnAOD / OffAOD & Full / OnAOD / OffAOD \\
\midrule
\textbf{Pooled All ($600$ / 220)} & $.04465$ & $\mathbf{.03998}$ & $\mathbf{-10.47\%}$ $[-.00850,-.00098]$ & $.04624$ & $\mathbf{.04055}$ & $\mathbf{-12.30\%}$ $[-.01155,-.00003]^\star$ & $.4151 / .4113 / .4094$ & $.970 / .967 / .967$ \\
\quad \texttt{Llama-3.1-8B} ($300$ / 220) & $.01346$ & $\mathbf{.01160}$ & $\mathbf{-13.81\%}$ $[-.00265,-.00110]$ & $.01252$ & $\mathbf{.00990}$ & $\mathbf{-20.95\%}$ $[-.00348,-.00184]$ & $.4272 / .4301 / .4330$ & $.987 / .987 / .987$ \\
\quad \texttt{Qwen2.5-7B} ($300$ / 220) & $.07585$ & $\mathbf{.06836}$ & $\mathbf{-9.87\%}$ $[-.01511,-.00020]$ & $.07996$ & $.07121$ & $-10.95\%$ $[-.02015,+.00275]$ & $.4031 / .3926 / .3858$ & $.953 / .947 / .947$ \\
\midrule
\texttt{Llama8B} 4K ($100$) & $.01984$ & $\mathbf{.01554}$ & $\mathbf{-21.71\%}$ ($3.57{\times}10^{-10}$) & $.01708$ & $\mathbf{.01257}$ & $\mathbf{-26.41\%}$ ($2.28{\times}10^{-13}$) & $.4637 / .4511 / .4422$ & $1.00 / 1.00 / 1.00$ \\
\texttt{Llama8B} 8K ($100$) & $.01155$ & $.01092$ & $-5.46\%$ ($1.000$) & $.01155$ & $\mathbf{.01012}$ & $\mathbf{-12.40\%}$ ($3.59{\times}10^{-2}$) & $.4575 / .4671 / .4868$ & $1.00 / 1.00 / 1.00$ \\
\texttt{Llama8B} 32K ($100$) & $.00899$ & $.00835$ & $-7.10\%$ ($1.000$) & $.00892$ & $\mathbf{.00700}$ & $\mathbf{-21.57\%}$ ($3.42{\times}10^{-4}$) & $.3604 / .3722 / .3700$ & $.960 / .960 / .960$ \\
\texttt{Qwen7B} 4K ($100$) & $.07397$ & $.06826$ & $-7.72\%$ ($1.000$) & $.06561$ & $.06399$ & $-2.46\%$ ($0.724$) & $.4127 / .4111 / .3896$ & $.940 / .940 / .940$ \\
\texttt{Qwen7B} 8K ($100$) & $.08235$ & $\mathbf{.06045}$ & $\mathbf{-26.59\%}$ ($1.36{\times}10^{-2}$) & $.10006$ & $\mathbf{.06042}$ & $\mathbf{-39.61\%}$ ($3.88{\times}10^{-2}$) & $.4579 / .4348 / .4285$ & $.920 / .900 / .900$ \\
\texttt{Qwen7B} 32K ($100$)$^\dagger$ & $.07122$ & $.07637$ & $+7.23\%$ ($0.535$) & $.07422$ & $.08921$ & $+20.19\%$ ($0.724$) & $.3387 / .3318 / .3393$ & $1.00 / 1.00 / 1.00$ \\
\midrule
\multicolumn{9}{@{}l}{\textbf{Pooled 600-Evaluation Paired Factorial Effects (Absolute Nats, Relative \%, and Cluster-Bootstrap 95\% CIs Across Granularities)}} \\
\midrule
Factorial Contrast & Abs.\ $\Delta$ (nats) & Rel.\ $\Delta$ & 220-ID Cl.\ CI & 219-Pass.\ CI & 217-Exact-Pass.\ CI & 117-Base Cl.\ CI & \multicolumn{2}{r}{220-cl.\ $p_W$ / $p_t$} \\
\midrule
1.\ Online AOD vs.\ OutErr & $-.004673$ & $-10.47\%$ & $[-.00850,-.00098]$ & $[-.00853,-.00100]$ & $[-.00850,-.00107]$ & $[-.00845,-.00102]$ & \multicolumn{2}{r}{$9.48{\times}10^{-2}$ / $9.12{\times}10^{-2}$} \\
2.\ Offline AOD vs.\ OutErr$^\star$ & $-.005688$ & $-12.30\%$ & $[-.01155,-.00003]$ & $[-.01139,+.00008]$ & $[-.01132,+.00004]$ & $[-.01132,-.00008]$ & \multicolumn{2}{r}{$6.38{\times}10^{-2}$ / $2.35{\times}10^{-1}$} \\
3.\ \textbf{Objective Main Effect} & $\mathbf{-.005181}$ & $\mathbf{-11.40\%}$ & $\mathbf{[-.00924,-.00128]}$ & $\mathbf{[-.00917,-.00125]}$ & $\mathbf{[-.00920,-.00128]}$ & $\mathbf{[-.00909,-.00125]}$ & \multicolumn{2}{r}{$2.84{\times}10^{-2}$ / $1.07{\times}10^{-1}$} \\
4.\ Profiling Main Effect & $+.001080$ & $+2.55\%$ & $[-.00333,+.00557]$ & $[-.00333,+.00545]$ & $[-.00342,+.00560]$ & $[-.00348,+.00557]$ & \multicolumn{2}{r}{$2.88{\times}10^{-2}$ / $4.84{\times}10^{-1}$} \\
5.\ Interaction $I$ (Off $-$ On) & $-.001015$ & $-2.23\%$ & $[-.00655,+.00431]$ & $[-.00664,+.00444]$ & $[-.00662,+.00438]$ & $[-.00647,+.00440]$ & \multicolumn{2}{r}{$7.78{\times}10^{-1}$ / $9.05{\times}10^{-1}$} \\
\bottomrule
\multicolumn{9}{@{}L{23.2cm}@{}}{\scriptsize $^\star$The pooled offline simple contrast excludes zero narrowly under primary 220-ID and base clustering ($119$-base $[-.01134,-.00014]$), but \emph{crosses zero} under both passage-level analyses and equal-cluster weighting ($[-.01066,+.00240]$); it is therefore not robust to every clustering assumption. Relative \% for effects 3 and 5 uses mean OutErr ($0.045447$); effect 4 uses mean Online ($0.042316$). $^\dagger$\texttt{Qwen} 32K exhibits a \texttt{LongBench}-vs-\texttt{RULER} split analyzed in text. Pooled \texttt{LongBench} scores for \texttt{On.\ OutErr}/\texttt{Off.\ OutErr} are $.4145/.4140$; pooled \texttt{RULER} EM is $.970/.970$.}
\end{tabular}}
\end{table*}

\parhead{Complete $2\times 2$ Factorial, Interaction, and Multiplicity Analysis.}
Table~\ref{tab:factorial_2x2_600} and Fig.~\ref{fig:factorial_quality}(a)--(b) present our primary controlled experiment isolating the allocation objective (\texttt{AOD} vs.\ \texttt{Current-Output-Error}) and profiling regime (\texttt{Online} vs.\ 5-document disjoint \texttt{Offline-Guided} with exact-integer per-prompt DP re-budgeting). All four compressed policies share the identical 8-tier menu, quantizer, $+1\%$ sparse residual protection, empirical depth weights, and exact DP solver, satisfying $\le 25.00\%$ physical bytes on $600/600$ evaluations ($0/600$ violations; realized means $24.984\%$--$24.999\%$). Computing all five paired prompt-level factorial effects from the raw logs yields four findings:
\runitem{(1) Objective main effect and simple contrasts:} Averaged equally across profiling regimes, the \textbf{objective main effect} $\frac{1}{2}[(L_{\mathrm{on,AOD}}+L_{\mathrm{off,AOD}})-(L_{\mathrm{on,OutErr}}+L_{\mathrm{off,OutErr}})]$ reduces $\mathrm{KL}_{47}$ by $\mathbf{-0.005181}$~nats ($\mathbf{-11.40\%}$ relative to mean OutErr), with observation-weighted 95\% CIs excluding zero across all five clustering granularities (Table~\ref{tab:factorial_2x2_600}; $119$-base $[-0.00916,-0.00138]$; equal-cluster CIs cross zero at $220$/$219$/$217$ and exclude zero at $119$/$117$). For the simple contrasts, \texttt{Online AOD} lowers pooled $\mathrm{KL}_{47}$ by $-0.004673$~nats ($-10.47\%$, obs.\ $335/265$, $p_W{=}1.65\times 10^{-3}$; observation-weighted 95\% CIs exclude zero across all five granularities), while \texttt{Offline-Guided AOD} lowers pooled $\mathrm{KL}_{47}$ by $-0.005688$~nats ($-12.30\%$, obs.\ $376/224$, $p_W{=}9.52\times 10^{-8}$). Crucially, the offline pooled CI excludes zero only \emph{narrowly} under primary $220$-ID ($[-0.01155,-0.00003]$) and base clustering, and \emph{crosses zero} under both passage-level analyses ($219$-passage $[-0.01139,+0.00008]$; $217$-exact-passage $[-0.01132,+0.00004]$) as well as equal-cluster weighting; we therefore explicitly qualify the offline pooled contrast as sensitive to clustering assumptions.
\runitem{(2) Profiling main effect and objective-by-profiling interaction:} The equally weighted \textbf{profiling main effect} $\frac{1}{2}[(L_{\mathrm{off,OutErr}}+L_{\mathrm{off,AOD}})-(L_{\mathrm{on,OutErr}}+L_{\mathrm{on,AOD}})]$ is $+0.001080$~nats ($+2.55\%$, CI spanning zero across all granularities), showing no statistically detectable pooled degradation when cutting profiling overhead $7\times$--$9\times$ (\texttt{Offline OutErr} shifts $+3.56\%$ vs.\ \texttt{Online OutErr}, $+21.51\%$ at \texttt{Qwen} 8K, while \texttt{Llama} offline profiling improves $-10.55\%$). The paired \textbf{interaction} $I=(L_{\mathrm{off,AOD}}-L_{\mathrm{off,OutErr}})-(L_{\mathrm{on,AOD}}-L_{\mathrm{on,OutErr}})$ equals $\mathbf{-0.001015}$~nats ($-2.23\%$ of mean OutErr; $-1.83$ percentage points difference in relative reductions) with wide 95\% CIs spanning zero across every clustering granularity (Table~\ref{tab:factorial_2x2_600}), indicating no statistically detectable pooled interaction between objective and profiling mode (locally, \texttt{Llama} 32K exhibits a negative interaction $I{=}-0.00129$~nats, $p_W{=}9.25\times 10^{-3}$, where offline averaging widens AOD's advantage from $-7.10\%$ to $-21.57\%$).
\runitem{(3) Explicit multiplicity families (complete audit in Appendix Table~\ref{tab:app_multiplicity}):} Under Holm--Bonferroni correction across four defined families: (A)~\emph{main effects} ($m{=}2$, 220-ID cluster tests): objective main effect adjusts to borderline Holm-2 $p_W{=}0.0567$ (surviving under $117$-base clusters at Holm-2 $p_W{=}0.0078$); (B)~\emph{simple contrasts} ($m{=}2$, 220-ID cluster): neither survives Holm-2; (C)~\emph{model subgroups} ($m{=}4$, 220-ID cluster): \texttt{Llama-3.1-8B} survives strongly in both online and offline modes, whereas \texttt{Qwen2.5-7B} is non-significant after Holm-4; and (D)~\emph{cell-specific comparisons} ($n{=}100$/cell): $2/6$ online cells (\texttt{Llama} 4K, \texttt{Qwen} 8K) and $4/6$ offline cells (\texttt{Llama} 4K/8K/32K, \texttt{Qwen} 8K) survive Holm-6 Wilcoxon ($p<0.05$), while under a joint $m{=}12$ cell family, $4/12$ survive Holm-12 Wilcoxon and $6/12$ survive Holm-12 paired-$t$.
\runitem{(4) Qualified diagnosis of the \texttt{Qwen} 32K \texttt{RULER} regression:} Across $n{=}100$ 32K evaluations, \texttt{Qwen2.5-7B} shows a pronounced task split: AOD improves \texttt{LongBench} ($-0.70\%$ online, $-7.55\%$ offline) while regressing on \texttt{RULER} ($+15.53\%$ online, $+93.49\%$ offline; \texttt{RULER} EM remains $50/50{=}1.000$ across all four policies). Per-head allocation logs suggest a plausible mechanism---though not yet causally established---associated with shifting budget from 4-bit-value tiers into key-prioritizing \texttt{K4V2+prot}. Normalizing head counts by each model's total KV heads ($112$ on \texttt{Qwen2.5-7B} vs.\ $256$ on \texttt{Llama-3.1-8B}): on \texttt{Qwen} 32K \texttt{RULER}, AOD reduces \texttt{4b+prot} from $31.2\%$ ($35.0/112$) offline and $32.4\%$ ($36.3/112$) online under \texttt{OutErr} to $18.8\%$ ($21.0/112$) offline and $18.2\%$ ($20.3/112$) online (a $12.5$--$14.2$~pp drop; because no unprotected \texttt{4b}, \texttt{8b}, or \texttt{BF16} heads are assigned on \texttt{Qwen} 32K \texttt{RULER}, all $\ge 4$-bit-value representations coincide with \texttt{4b+prot} there) while raising \texttt{K4V2+prot} from $18.8\%$/$16.5\%$ to $43.8\%$/$44.9\%$. On \texttt{Qwen} 32K \texttt{RULER}, \texttt{Offline AOD} ($0.07887$) actually edges \texttt{Online AOD} ($0.08038$), whereas \texttt{Offline OutErr} drops $-41.4\%$ ($0.06958\to 0.04076$) while retaining $31.2\%$ 4-bit-value heads; this allocation shift is associated with extreme KL spikes ($+0.28$--$+0.48$~nats) on $5/50$ synthetic tracking/QA prompts that account for $95.6\%$ of the offline mean gap (remaining $45$ prompts mean $+0.00188$, median $+0.00267$). On \texttt{Llama} 32K \texttt{RULER} ($256$ KV heads), AOD retains a modestly higher normalized share of \texttt{4b+prot} ($23.8\%$ offline [$61.0/256$], $24.3\%$ online [$62.3/256$]; all $\ge 4$-bit-value tiers including unprotected \texttt{4b}: $24.2\%$ offline [$62.0/256$], $24.7\%$ online [$63.3/256$], down $9.0$--$9.8$~pp from \texttt{OutErr}'s $33.2\%$--$34.5\%$) and improves both \texttt{LongBench} ($-27.1\%$ offline) and \texttt{RULER} ($-1.3\%$ offline). Because \texttt{Qwen} and \texttt{Llama} differ in architecture, pretraining, and layer norms beyond their $7{:}1$ vs.\ $4{:}1$ GQA ratios, we do \emph{not} infer that GQA ratio alone causes the regression; testing causality via a controlled value-precision intervention is left to future work.

\parhead{Task-Quality Reporting: Separated Official \texttt{LongBench} and \texttt{RULER} Metrics.}
Table~\ref{tab:factorial_2x2_600} reports \texttt{LongBench} scores and \texttt{RULER} exact match strictly separately. Across all $300$ \texttt{LongBench} evaluations, complete untruncated responses were retained under official \texttt{dataset2maxlen} limits ($32$--$128$ tokens; $338/1{,}500$ generations, $22.5\%$, exceeded $100$ characters up to $586$ chars) and verified directly against verbatim \texttt{THUDM/LongBench} scoring scripts (multi-reference SQuAD F1 on QA tasks \texttt{hotpotqa}, \texttt{qasper}, \texttt{multifieldqa\_en}, \texttt{narrativeqa}; \texttt{fuzz.ratio} code similarity strictly on code tasks \texttt{lcc} and \texttt{repobench-p}; $1{,}494/1{,}500$ stored scores match verbatim, and we report the verbatim official recomputation across all $1{,}500$ responses, shifting pooled means by $\le 0.0010$ from a single \texttt{lcc\_010} URL line containing `\texttt{//}`). Observed pooled \texttt{LongBench} scores retain $98.6\%$--$99.9\%$ of \texttt{Full-KV} ($0.4151$ Full-KV vs.\ $0.4145$ Online OutErr, $0.4113$ Online AOD, $0.4140$ Offline OutErr, $0.4094$ Offline AOD; on \texttt{Llama}, Offline AOD scores $0.4330$ vs.\ $0.4272$ Full-KV). On separated \texttt{RULER} ($n{=}300$), \texttt{Full-KV} answers $291/300$ ($97.0\%$) correctly; \texttt{Online}/\texttt{Offline OutErr} preserve $291/291$ ($100.0\%$) and \texttt{Online}/\texttt{Offline AOD} preserve $290/291$ ($99.7\%$, single $C{\to}I$ flip on \texttt{Qwen} 8K, exact McNemar $p{=}1.000$). Across all $600$ evaluations ($373/600$ answered correctly by \texttt{Full-KV}, which serves as the preservation denominator), \texttt{Online AOD} preserves $370/373$ ($99.2\%$; $C{\to}I / I{\to}C = 3/2$, McNemar $p{=}1.000$ vs.\ Full-KV) and \texttt{Online OutErr} preserves $367/373$ ($98.4\%$; $6/1$, $p{=}0.125$), with direct AOD-vs-OutErr McNemar tests showing no statistically detectable separation between allocation objectives ($6/2$, $p{=}0.289$ online; $6/6$, $p{=}1.000$ offline; absence of detected separation does not establish statistical equivalence or noninferiority).

\parhead{Secondary External and Compaction Comparisons.}
Secondary to the controlled factorial above, we benchmark official external \texttt{Attention Matching}~\cite{attentionmatching} (\path{adamzweiger/compaction}) against Online AOD on $80$ matched-byte 4K/8K evaluations ($n{=}20$/cell, realized $24.98\%$--$24.99\%$~B; complete configuration, regularization, and byte accounting in Appendix Table~\ref{tab:app_official_am}(A), pinned commit in Appendix~\ref{app:repro}). Importantly, this live comparison evaluates a \emph{restricted single-pass causal reference-query budget} ($0.15\times$--$0.50\times$ queries per compacted slot), under which Attention Matching is severely underdetermined. In this restricted single-pass regime, Online AOD achieves \textbf{$96.9\%$--$99.5\%$ lower KL} than the evaluated Attention Matching implementation ($80/80$ wins, pooled $-98.44\%$, $40/40$ vs.\ $0/40$ \texttt{RULER} EM) at comparable latency ($1.53$--$3.89$~s vs.\ $1.08$--$4.44$~s). This result does \emph{not} generalize to Attention Matching's preferred overdetermined multi-pass or synthetic reference-query construction ($n_{\mathrm{ref}}\ge 2m_{\mathrm{keep}}$). We therefore retain a separate overdetermined multi-pass local trace comparison on archived 6-layer 4K--32K traces at matched $25\%$~B (Appendix Table~\ref{tab:app_compaction_frontier}, with local-implementation fidelity qualification): mass-preserving compaction and weighted coresets (local faithful \texttt{Attention Matching} and \texttt{Haverbeck et al.}~\cite{haverbeck}) consistently outperform unweighted \texttt{SnapKV} across every cell, while AOD quantization still reduces $d_H$ by $3.47\times$--$4.54\times$ and realized suffix error by $2.25\times$--$3.19\times$ relative to local overdetermined \texttt{Attention Matching} without its $81$--$2{,}414$~ms/head fitting cost.

\subsection{Secondary Multi-Baseline Suite, Component Attribution, and Storage Floor}

\begin{table*}[t]
\centering
\scriptsize
\setlength{\tabcolsep}{5.2pt}
\caption{Secondary Multi-Baseline Comparison Across Competing Methods and Method Variants ($460$ Evaluations, $180$ Document Clusters, 47-Token Held-Out KL, RTX~3090 CUDA). Local baseline implementations are labeled \texttt{KVTuner-style} and \texttt{RateQuant-style}; full per-configuration metrics, paired prompt distributions, and cluster-aware tests appear in Appendix~\ref{app:full_tables} (Fig.~\ref{fig:aod_efficacy} and Tables~\ref{tab:app_full_runs}--\ref{tab:app_task_level}).}
\label{tab:secondary_baselines}
\begin{tabular}{@{}lrrrrrrr@{}}
\toprule
Compression Policy & Realized B & Mean $\mathrm{KL}_{47}$ & Med.\ $\mathrm{KL}_{47}$ & $\Delta\mathrm{KL}$ vs.\ Curr.-Out & PPL & EM & Full-KV Pres. \\
\midrule
Full-KV (Reference) & $100.00\%$ & $0.00000$ & $0.00000$ & --- & $19.11$ & $.665$ & $1.000$ \\
Uniform 2-bit & $19.84\%$ & $.33294$ & $.23744$ & $+627.6\%$ & $21.09$ & $.648$ & $.944$ \\
KVTuner-style (local approx.) & $24.91\%$ & $.13583$ & $.09283$ & $+196.8\%$ & $19.41$ & $.652$ & $.967$ \\
RateQuant-style (local approx.) & $24.98\%$ & $.09513$ & $.06172$ & $+107.9\%$ & $19.60$ & $.657$ & $.974$ \\
Uniform K4V2 (KIVI-axis) & $26.04\%$ & $.05929$ & $.03990$ & $+29.6\%$ & $17.88$ & $.652$ & $.971$ \\
\midrule
Current-Output (Online Control) & $25.00\%$ & $.04576$ & $.01965$ & $0.00\%$ & $18.57$ & $.661$ & $.990$ \\
\textbf{AOD-Guided (Online)} & $25.00\%$ & $\mathbf{.04137}$ & $\mathbf{.01838}$ & $\mathbf{-9.59\%}$ & $17.93$ & $.661$ & $.987$ \\
Offline-Guided (1-Doc Fixed Plan)$^*$ & $25.22\%$ & $.03606$ & $.01768$ & $-21.20\%$ & $18.06$ & $.665$ & $.993$ \\
\midrule
Contrib.-Weighted (Online)$^\dagger$ & $25.00\%$ & $.05259$ & $.02369$ & $+14.92\%$ & $18.00$ & $.652$ & $.974$ \\
Static Offline (No Online Prot.)$^\dagger$ & $25.22\%$ & $.05447$ & $.02589$ & $+19.04\%$ & $18.17$ & $.657$ & $.987$ \\
Uniform 4-bit + Prot.\ (Reference) & $33.18\%$ & $.00736$ & $.00360$ & $-83.91\%$ & $18.83$ & $.661$ & $.993$ \\
\bottomrule
\multicolumn{8}{@{}L{14.2cm}@{}}{\scriptsize $^*$Single-document fixed plan in the secondary multi-baseline suite: cannot be attributed solely to AOD because that suite lacked an offline current-output control and $427/460$ prompts exceeded $25\%$~B (up to $27.62\%$ on short \texttt{LongBench} prompts); clean byte-matched $2\times 2$ attribution appears in Table~\ref{tab:factorial_2x2_600}. $^\dagger$Unfavorable variants retained in full.}
\end{tabular}
\end{table*}

\parhead{Local Competing Baselines and Cross-Suite Parity.}
Table~\ref{tab:secondary_baselines} places online AOD alongside $10$ competing baselines and method variants across the $460$-evaluation secondary suite (per-cell metrics and $180$-ID cluster CIs in Appendix Fig.~\ref{fig:aod_efficacy} and Tables~\ref{tab:app_full_runs}--\ref{tab:app_stats_6cell}). Because this suite overlaps completely with the primary $600$-evaluation split (Section~\ref{sec:experiments}), it serves as a multi-baseline reference rather than an independent replication. On the shared 4K/8K prompts, all $16/16$ records with $N\le 2{,}048$ tokens match bit-for-bit to six decimals across both suites; for $N>2{,}048$, minor FlashAttention-2 split-KV \texttt{bf16} accumulation differences (paired with strict integer history-budget enforcement in the primary suite) shift discrete MCKP tie-breaks on a subset of heads while preserving every qualitative pattern (secondary pooled Online AOD $-9.59\%$, $180$-cl.\ CI $[-0.00892,+0.00007]$, \texttt{Llama} $-14.35\%$, cl.\ $p_W{=}5.92\times 10^{-8}$).

In Table~\ref{tab:secondary_baselines}, online AOD reduces pooled $\mathrm{KL}_{47}$ substantially below adapted KIVI-axis \texttt{Uniform K4V2}~\cite{kivi} ($-30.22\%$, $157/23$ clusters, $p_W{=}9.18\times 10^{-18}$) and our local matched-cache implementations \texttt{RateQuant-style}~\cite{ratequant} ($-56.51\%$, $172/8$) and \texttt{KVTuner-style}~\cite{kvtuner} ($-69.54\%$, $178/2$). Because local quantization baselines search unprotected precision pairs inside our shared cache rather than executing external codebases, these margins apply strictly to our local implementations (32K offline local baselines appear in Appendix Fig.~\ref{fig:app_baselines}(b)).

Component attribution at 4K (Appendix Fig.~\ref{fig:app_attr_proj}(a), $n{=}100$/model) shows that total quality gains are hierarchical: adding $+1\%$ sparse residual protection to 4-bit KV yields the largest structural reduction ($-38.7\%$ \texttt{Qwen} / $-57.0\%$ \texttt{Llama}), followed by empirical depth weights ($-9.7\%$/$-14.3\%$) and safe calibration ($-3.0\%$/$-0.2\%$), whereas swapping the protection scorer inside current-output allocation has negligible live effect ($+0.05\%$/$+0.15\%$). Replacing the allocation objective with AOD thus supplies an orthogonal, zero-extra-byte refinement once the architecture, protection budget, and depth weights are fixed.

\parhead{Diagnosis of Unfavorable Variants and 20\% Storage Floor.}
Two variants in Table~\ref{tab:secondary_baselines} degraded pooled $\mathrm{KL}_{47}$: omitting online residual protection (\texttt{Static Offline}, $+19.04\%$) and using Theorem~\ref{thm:cert_quant}(4)'s upper bound directly as a cross-head allocator risk (\texttt{Contrib.-Weighted}, $+14.92\%$). Because Theorem~\ref{thm:cert_quant}(4) bounds the \emph{dimensionless} Thompson log-ratio $\tau(S,\hat S)$---normalizing value error by $M_{\ell,h}$ while exponentiating key-score error inside $e^{\tilde t_j}-1$---head-dependent worst-case slack skews cross-head MCKP comparisons, reducing \texttt{4b+prot} head shares by $51.3\%$--$86.7\%$ relative to \texttt{Current-Output-Error} and concentrating budget in \texttt{K4V2+prot} (degrading \texttt{Qwen} 4K/8K by $+35.7\%$/$+15.9\%$ while improving \texttt{Llama} 32K by $-19.8\%$; Table~\ref{tab:app_full_runs}). Theorem~\ref{thm:cert_quant}(4) is therefore effective as an \emph{intra-head} residual-protection scorer (fixed $M_{\ell,h}$), whereas output-scale $d_H$ is needed for \emph{cross-head} allocation. Finally, on the secondary 4K $20\%$ target-cap stress test ($n{=}50$/model), reserving the 64-token tail ($1.56\%$) leaves $B_{\mathrm{available}}$ below the group-32 2-bit floor ($18.75\%$); Algorithm~\ref{alg:alloc} flags \texttt{feasible=False} and returns uniform 2-bit ($20.2\%$~B) strictly as a diagnostic assignment. (Secondary preview-capped \texttt{LongBench} diagnostics appear in Appendix Table~\ref{tab:app_task_level}, superseded by the verbatim official untruncated scores in Table~\ref{tab:factorial_2x2_600}.)

% =============================================================================
\section{Memory and Runtime Analysis}
\label{sec:systems}
% =============================================================================

\begin{figure*}[t]
\centering
\includegraphics[width=\textwidth]{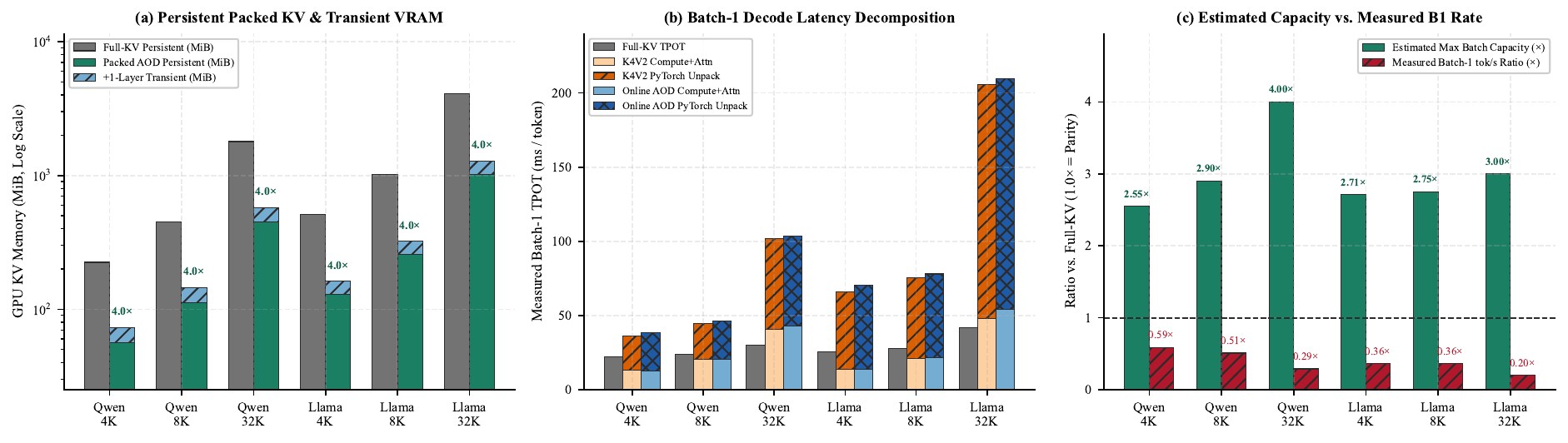}
\caption{\textbf{Physical Memory and Batch-One Runtime Accounting on RTX~3090 (24~GiB, \texttt{bfloat16}, 100\% \texttt{flash\_attention}).} Binary MiB/GiB; panels~(b)--(c) plot \texttt{Online AOD} (exact figures in Table~\ref{tab:systems_main}). \textbf{(a)}~Fourfold pre-decode persistent KV reduction ($3.98\times$--$4.00\times$) with bounded 1-layer transient buffers. \textbf{(b)}~Measured batch-one decode TPOT showing pure-PyTorch bit-unpacking dominating latency. \textbf{(c)}~Conservative concurrent estimated batch capacity contrasted with measured batch-one throughput ratio; linear aggregate projections appear in Appendix~\ref{app:full_tables}.}
\label{fig:memory_runtime}
\end{figure*}

\begin{table*}[t]
\centering
\scriptsize
\setlength{\tabcolsep}{2.6pt}
\caption{Measured GPU Memory, Overhead, Batch-One Runtime, and Estimated Batch Capacity on RTX~3090 ($23.55$~GiB usable, \texttt{bfloat16}, 100\% \texttt{flash\_attention}). All storage quantities use strict binary MiB ($2^{20}$~B) and GiB ($2^{30}$~B). Usable KV headroom equals $0.88\times 23.55\text{ GiB} - \text{weights} - 1.50\text{ GiB}$ activation reserve ($5.03$~GiB for \texttt{Qwen2.5-7B} at $14.19$~GiB weights; $4.26$~GiB for \texttt{Llama-3.1-8B} at $14.97$~GiB weights). \texttt{Est.\ Max Batch} reports the conservative concurrent batched-attention formula $\lfloor\mathrm{headroom}/(\mathrm{Post\text{-}512}+\mathrm{1\text{-}Layer\ Trans.})\rfloor$ (raw script logs used serialized single-buffer subtraction, yielding $3.00\times$--$5.00\times$). Policies are separated; \texttt{Offline-Guided} additionally requires one-time offline calibration ($2.90$--$29.45$~s). Linear projected aggregate throughput appears in Appendix Table~\ref{tab:app_proj_throughput}.}
\label{tab:systems_main}
\resizebox{\textwidth}{!}{%
\begin{tabular}{@{}llrrrrrrrrr@{}}
\toprule
Model & Policy & Pre-Dec & Post-512 & Peak Dec. & 1-Layer & Comp. & Meas.\ B1 TPOT & $G{=}512$ Wall & Meas.\ B1 & Est.\ Max \\
\& Len &  & Live KV & Pers.\ KV & VRAM & Trans. & Overhd. & (Dequant ms) & (vs.\ Full) & tok/s & Batch \\
\midrule
\texttt{Qwen7B} 4K & Full-KV & $224.3$~MiB & $252.1$~MiB & $14.44$~GiB & $0.0$~MiB & $0$~ms & $22.4\ (0.0)$~ms & $12.5$~s ($1.00\times$) & $44.6$ & $20$ ($1.00\times$) \\
 & Uniform K4V2 & $58.9$~MiB & $86.7$~MiB & $14.29$~GiB & $16.9$~MiB & $49$~ms & $36.1\ (23.0)$~ms & $19.6$~s ($0.64\times$) & $27.7$ & $49$ ($2.45\times$) \\
 & \textbf{Online AOD (Primary)} & $\mathbf{56.4}$~MiB & $\mathbf{84.0}$~MiB & $14.29$~GiB & $16.9$~MiB & $1{,}897$~ms & $38.3\ (25.5)$~ms & $22.6$~s ($0.55\times$) & $26.1$ & $51$ ($2.55\times$) \\
 & Offline-Guided (Sec.) & $56.4$~MiB & $84.0$~MiB & $14.29$~GiB & $16.9$~MiB & $212$~ms & $38.1\ (25.5)$~ms & $20.8$~s ($0.60\times$) & $26.2$ & $51$ ($2.55\times$) \\
\midrule
\texttt{Qwen7B} 8K & Full-KV & $448.3$~MiB & $476.1$~MiB & $14.67$~GiB & $0.0$~MiB & $0$~ms & $23.7\ (0.0)$~ms & $14.4$~s ($1.00\times$) & $42.2$ & $10$ ($1.00\times$) \\
 & \textbf{Online AOD (Primary)} & $\mathbf{112.3}$~MiB & $\mathbf{140.0}$~MiB & $14.36$~GiB & $32.9$~MiB & $2{,}714$~ms & $46.2\ (25.6)$~ms & $28.7$~s ($0.50\times$) & $21.6$ & $29$ ($2.90\times$) \\
 & Offline-Guided (Sec.) & $112.3$~MiB & $140.0$~MiB & $14.36$~GiB & $32.9$~MiB & $314$~ms & $46.0\ (25.8)$~ms & $26.2$~s ($0.55\times$) & $21.7$ & $29$ ($2.90\times$) \\
\midrule
\texttt{Qwen7B} 32K & Full-KV & $1{,}792.3$~MiB & $1{,}820.0$~MiB & $16.00$~GiB & $0.0$~MiB & $0$~ms & $30.0\ (0.0)$~ms & $29.4$~s ($1.00\times$) & $33.3$ & $2$ ($1.00\times$) \\
 & Uniform K4V2 & $450.9$~MiB & $478.7$~MiB & $14.79$~GiB & $128.9$~MiB & $168$~ms & $101.9\ (61.1)$~ms & $66.3$~s ($0.44\times$) & $9.8$ & $8$ ($4.00\times$) \\
 & \textbf{Online AOD (Primary)} & $\mathbf{448.2}$~MiB & $\mathbf{475.9}$~MiB & $14.78$~GiB & $128.9$~MiB & $8{,}024$~ms & $103.5\ (60.5)$~ms & $75.1$~s ($0.39\times$) & $9.7$ & $8$ ($4.00\times$) \\
 & Offline-Guided (Sec.) & $448.2$~MiB & $475.9$~MiB & $14.78$~GiB & $128.9$~MiB & $1{,}017$~ms & $104.0\ (60.5)$~ms & $68.3$~s ($0.43\times$) & $9.6$ & $8$ ($4.00\times$) \\
\midrule
\texttt{Llama8B} 4K & Full-KV & $512.2$~MiB & $576.1$~MiB & $15.54$~GiB & $0.0$~MiB & $0$~ms & $25.5\ (0.0)$~ms & $14.3$~s ($1.00\times$) & $39.2$ & $7$ ($1.00\times$) \\
 & \textbf{Online AOD (Primary)} & $\mathbf{128.4}$~MiB & $\mathbf{192.1}$~MiB & $15.19$~GiB & $33.8$~MiB & $3{,}955$~ms & $70.3\ (56.4)$~ms & $41.2$~s ($0.35\times$) & $14.2$ & $19$ ($2.71\times$) \\
 & Offline-Guided (Sec.) & $128.4$~MiB & $192.1$~MiB & $15.19$~GiB & $33.8$~MiB & $415$~ms & $71.0\ (57.1)$~ms & $38.0$~s ($0.38\times$) & $14.1$ & $19$ ($2.71\times$) \\
\midrule
\texttt{Llama8B} 8K & Full-KV & $1{,}024.2$~MiB & $1{,}088.1$~MiB & $16.04$~GiB & $0.0$~MiB & $0$~ms & $27.8\ (0.0)$~ms & $16.9$~s ($1.00\times$) & $35.9$ & $4$ ($1.00\times$) \\
 & \textbf{Online AOD (Primary)} & $\mathbf{256.3}$~MiB & $\mathbf{320.1}$~MiB & $15.34$~GiB & $65.8$~MiB & $5{,}082$~ms & $78.0\ (56.6)$~ms & $47.7$~s ($0.35\times$) & $12.8$ & $11$ ($2.75\times$) \\
 & Offline-Guided (Sec.) & $256.3$~MiB & $320.1$~MiB & $15.34$~GiB & $65.8$~MiB & $551$~ms & $78.2\ (56.7)$~ms & $43.2$~s ($0.39\times$) & $12.8$ & $11$ ($2.75\times$) \\
\midrule
\texttt{Llama8B} 32K & Full-KV & $4{,}096.2$~MiB & $4{,}160.1$~MiB & $19.09$~GiB & $0.0$~MiB & $0$~ms & $41.8\ (0.0)$~ms & $38.3$~s ($1.00\times$) & $23.9$ & $1$ ($1.00\times$) \\
 & Uniform K4V2 & $1{,}030.2$~MiB & $1{,}094.1$~MiB & $16.29$~GiB & $257.8$~MiB & $366$~ms & $205.4\ (157.7)$~ms & $122.5$~s ($0.31\times$) & $4.9$ & $3$ ($3.00\times$) \\
 & \textbf{Online AOD (Primary)} & $\mathbf{1{,}024.2}$~MiB & $\mathbf{1{,}088.0}$~MiB & $16.28$~GiB & $257.8$~MiB & $12{,}716$~ms & $209.5\ (155.3)$~ms & $137.0$~s ($0.28\times$) & $4.8$ & $3$ ($3.00\times$) \\
 & Offline-Guided (Sec.) & $1{,}024.2$~MiB & $1{,}088.0$~MiB & $16.28$~GiB & $257.8$~MiB & $1{,}732$~ms & $209.4\ (154.5)$~ms & $125.9$~s ($0.30\times$) & $4.8$ & $3$ ($3.00\times$) \\
\bottomrule
\end{tabular}}
\end{table*}

\begin{figure*}[t]
\centering
\includegraphics[width=\textwidth]{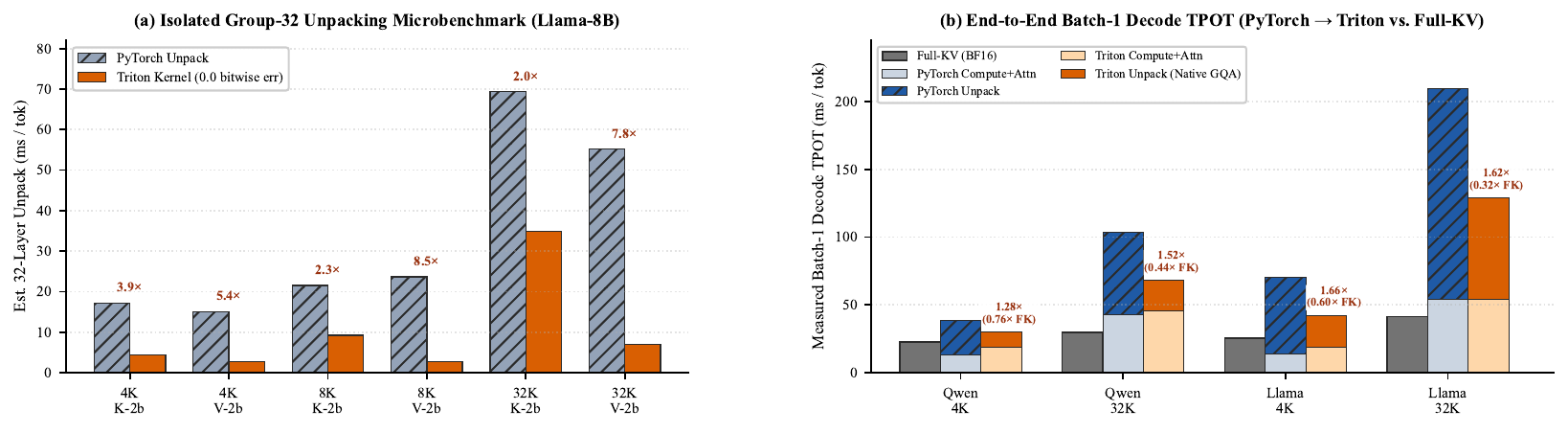}
\caption{\textbf{Standalone Triton Group-32 Unpacking Microbenchmark and End-to-End Batch-One Decode Latency (RTX~3090 CUDA, Native GQA, $100\%$ \texttt{flash\_attention}).} \textbf{(a)}~Isolated group-32 unpacking microbenchmark on \texttt{Llama-3.1-8B} geometry ($0.0$ bitwise parity vs.\ PyTorch): coalesced per-token values outpace transposed per-channel keys ($5.4\times$--$8.5\times$ vs.\ $2.0\times$--$3.9\times$). \textbf{(b)}~Clean end-to-end batch-one decode TPOT decomposition comparing \texttt{Full-KV}, pure-PyTorch unpacking, and standalone Triton unpacking (exact values in Appendix Table~\ref{tab:app_official_am}(B)).}
\label{fig:triton_dequant}
\end{figure*}

Having evaluated inference fidelity at a $25\%$ physical byte cap, we account for GPU memory, compression latency, and decoding overhead across eight distinct systems quantities on RTX~3090 (24~GiB), summarized in Table~\ref{tab:systems_main}, Fig.~\ref{fig:memory_runtime}, Fig.~\ref{fig:triton_dequant}, and Appendix Tables~\ref{tab:app_official_am}(B) and~\ref{tab:app_proj_throughput}.

\parhead{Persistent Packed vs.\ Transient Reconstructed Memory.}
Pre-decode persistent KV storage drops fourfold ($3.98\times$--$4.00\times$) identically for \texttt{Online AOD} and \texttt{Offline-Guided} ($1{,}792.3\to 448.2$~MiB on \texttt{Qwen} 32K; $4{,}096.2\to 1{,}024.2$~MiB on \texttt{Llama} 32K), remaining $3.00\times$--$3.82\times$ smaller after appending $G{=}512$ unsealed BF16 decode tokens ($84.0$--$1{,}088.0$~MiB). Single-layer transient dequantization buffers ($16.9$--$257.8$~MiB) are freed immediately per layer, lowering peak decode VRAM by $1.22$~GiB (\texttt{Qwen} 32K) and $2.81$~GiB (\texttt{Llama} 32K).

\parhead{Total Request Latency and Compression Overhead.}
Online profiling requires $1{,}897$--$12{,}716$~ms per request ($97\%$--$98\%$ candidate profiling), whereas \texttt{Offline-Guided} requires $212$--$1{,}732$~ms online after a separate one-time offline calibration ($2.90$--$29.45$~s). Combined with prefill and 512 pure-PyTorch decode steps, measured $G{=}512$ total wall-clock latency is $22.6$--$137.0$~s ($0.28\times$--$0.55\times$ of Full-KV) for \texttt{Online AOD} and $20.8$--$125.9$~s ($0.30\times$--$0.60\times$) for \texttt{Offline-Guided}.

\parhead{Unpacking Microbenchmark, Dequantization, and Batch-One Decode TPOT.}
In the pure-PyTorch prototype (Table~\ref{tab:systems_main}), bit-unpacking adds $25.5$--$155.3$~ms/tok, slowing measured batch-one decode TPOT to $38.3$--$209.5$~ms ($0.20\times$--$0.59\times$ of Full-KV throughput). Replacing PyTorch unpacking with our \emph{standalone Triton group-32 unpacking kernel} (not fused attention) achieves $0.0$ bitwise parity and $1.62\times$--$8.51\times$ speedup on isolated unpacking microbenchmarks (Fig.~\ref{fig:triton_dequant}(a): coalesced per-token values drop $55.2\to 7.1$~ms at 32K [$7.8\times$--$7.9\times$]; transposed per-channel keys drop $69.4\to 34.9$~ms [$1.9\times$--$2.0\times$]). In clean end-to-end $100\%$ \texttt{flash\_attention} decode runs with native GQA (Appendix Table~\ref{tab:app_official_am}(B)), standalone Triton unpacking cuts per-token dequantization time (\texttt{dequant\_ms/tok}) by $2.08\times$--$2.73\times$ and accelerates measured batch-one decode TPOT by $1.28\times$--$1.66\times$ relative to the PyTorch prototype, while remaining below Full-KV throughput at $0.32\times$--$0.76\times$ (Fig.~\ref{fig:triton_dequant}(b)). Integrated dequantization--attention kernels that avoid full transient layer materialization and non-coalesced key transposition are a promising direction for closing this remaining single-request throughput gap.

\parhead{Estimated Concurrency vs.\ Unmeasured Projected Aggregate Throughput.}
Using the conservative concurrent headroom formula defined in Table~\ref{tab:systems_main} yields an estimated maximum batch-capacity gain of $2.55\times$--$4.00\times$. Concurrent multi-batch serving throughput was \emph{not} measured; linear aggregate-throughput projections appear separately in Appendix Table~\ref{tab:app_proj_throughput} and Fig.~\ref{fig:app_attr_proj}(b).

% =============================================================================
\section{Related Work}
\label{sec:related}
% =============================================================================

\parhead{Linear Attention and Streaming Complexity.}
Performer~\cite{performer}, Scatterbrain~\cite{scatterbrain}, and PLASH~\cite{plash} approximate attention using global or hybrid low-rank feature maps. Classical approximate-rank and nonnegative-rank bounds~\cite{varah1975,cohenrothblum1993,alon2009,alon2013approxrank} analyze generic matrices, while streaming-attention analyses~\cite{tightstream,liberty,cohen} study coreset space complexity. Building on positive-cone attention geometry~\cite{cast1} and finite-horizon suffix observability~\cite{cast2}, Theorem~\ref{thm:selectivity} specializes approximate-rank obstructions to $R_\alpha(S,\Q)$ with explicit bounded-domain sharpness.

\parhead{Token Eviction, Weighted Coresets, and Mass Matching.}
StreamingLLM~\cite{streamingllm}, H2O~\cite{h2o}, SnapKV~\cite{snapkv}, and Quest~\cite{quest} drop tokens using recency or historical attention scores. Mass-aware coreset and compaction methods---Attention Matching~\cite{attentionmatching}, BalanceKV~\cite{balancekv}, Haverbeck et al.~\cite{haverbeck}, and ResKV~\cite{reskv}---preserve partition mass or reconstruct omitted contributions via regression, discrepancy sampling, or weighted real atoms. Theorem~\ref{thm:cert_quant}(2) and Proposition~\ref{prop:fixed_suffix} characterize when scalar mass restoration is provably monotone for worst-case continuation error and when unconditional calibration can harm realized suffixes.

\parhead{Mixed-Precision KV Quantization.}
KIVI~\cite{kivi} introduced tuning-free per-channel key / per-token value 2-bit quantization; KVQuant~\cite{kvquant} adds pre-RoPE non-uniform quantization and dense-and-sparse outliers; MiKV~\cite{mikv} mixes 2-bit and BF16 retention by importance; KVTuner~\cite{kvtuner} solves offline layer-wise KV precision allocation; RateQuant~\cite{ratequant} applies calibrated rate--distortion reverse waterfilling; AATC~\cite{aatc} combines attention-aware transform coding with bit allocation; and ReadKV~\cite{readkv} progressively fetches precision shards per query. Our contribution is complementary: formulating and isolating append-observational distortion as a continuation-aware allocation objective under matched physical budgets.

% =============================================================================
\section{Limitations and Conclusion}
\label{sec:conclusion}
% =============================================================================

\parhead{Limitations.}
Five boundaries qualify our findings:
\runitem{Workload asymmetry, clustering sensitivity, and task-metric resolution:} Gains remain model- and workload-dependent (\texttt{Qwen2.5-7B} 32K \texttt{RULER} regresses in mean KL even as \texttt{Qwen} 32K \texttt{LongBench} improves), the pooled offline simple contrast crosses zero under passage-level and equal-cluster weighting (Table~\ref{tab:factorial_2x2_600}), and downstream \texttt{LongBench}/\texttt{RULER} scores show no statistically detectable separation between allocation objectives at $25\%$~B.
\runitem{External baseline scope and query budgets:} Local quantization baselines run inside our shared group-32 cache, while live official external \texttt{Attention Matching}~\cite{attentionmatching} is evaluated under a restricted single-pass causal query budget where it is underdetermined (complemented by an overdetermined local trace comparison in Appendix Table~\ref{tab:app_compaction_frontier}).
\runitem{Streaming trade-offs:} Single-seal AOD lowers KL below matched-byte recompression on \texttt{Qwen} at lower maintenance cost, whereas on \texttt{Llama-3.1-8B} global recompression achieves lower realized KL and higher $8\times 4\text{K}$ EM at higher compute cost (Table~\ref{tab:streaming}).
\runitem{Physical storage floor:} Group-32 packing plus a 64-token unsealed tail creates a $\sim 20\%$ physical byte floor at 4K.
\runitem{Decoding overhead and unmeasured multi-batch serving:} Standalone Triton unpacking speeds up decoding relative to the PyTorch prototype yet remains below Full-KV throughput (Section~\ref{sec:systems}), and concurrent multi-batch serving remains unmeasured; integrated dequantization--attention kernels are a promising direction for closing this gap.

\parhead{Conclusion.}
Static fidelity does not imply continuation fidelity because normalized attention outputs conceal historical partition mass. Formulating KV-cache compression around append-observational distortion yields compositional fidelity certificates for shared-weight quantized states, non-accumulating block stability for single-seal streaming, exact discrete allocation over physical byte budgets, and a fourfold pre-decode KV storage reduction under a $25\%$ cap. Across controlled pretrained inference evaluations, replacing static output error with a continuation-sensitive distortion objective improves the allocation of a fixed physical memory budget in tested workloads---reducing pooled held-out KL across both online and lower-overhead offline-guided profiling modes while preserving observed downstream task scores---subject to the workload-dependent regressions, clustering sensitivities, and decoding-throughput limitations noted above. Although our empirical study targets frozen-weight inference, the same continuation geometry points to natural training-side extensions: bounding policy KL drift during memory-constrained long-horizon RL rollouts, substituting finite-horizon AOD for static output MSE in KV quantization-aware training or segment-recurrent memory, and using Theorem~\ref{thm:selectivity}'s selective-addressability rank bound to size trainable linear-attention models. Full artifact release and verification details appear in Appendix~\ref{app:repro}.

% =============================================================================
\appendices
% =============================================================================

\section{Proofs of Selective Addressability Bounds}
\label{app:thm1}

\begin{lemma}[Submatrix Reduction and Diagonal Preservation]
\label{lem:submatrix}
Let $m=R_\alpha(S,\Q)\ge 1$ and write $J_\alpha(S,\Q)=\{j_1,\dots,j_m\}$. Under~\eqref{eq:rel_kernel} with arbitrary positive weights $a_j>0$ and real-valued $\hat K$, for any $\eta\in(0,\alpha)$ there exist witness queries $q_1,\dots,q_m\in\Q$ such that the $m\times m$ real matrix $B_{ia}:=a_{j_a}\hat K(q_i,k_{j_a})/\sum_{\ell=1}^L a_\ell\hat K(q_i,k_\ell)$ satisfies: (i)~$\rank(B)\le m_{\mathrm{feat}}$; (ii)~$B_{ia}>0$ and $\sum_{a=1}^m B_{ia}\le 1$; and (iii)~$B_{ii}\ge\beta(\alpha-\eta,\gamma)$ for all $i\in[m]$.
\end{lemma}

\begin{proof}
By definition of supremum, each $j_i\in J_\alpha$ admits $q_i\in\Q$ with $p_{j_i}(q_i)\ge\alpha-\eta>0$ (requiring no compactness, proving Proposition~\ref{prop:attainment}). Setting $F_{it}=f_t(q_i)\in\C$, $G_{at}=a_{j_a}g_t(k_{j_a})\in\C$, and $\hat D_i=\sum_{\ell=1}^L a_\ell\hat K(q_i,k_\ell)>0$ (since $\hat K$ is real-valued and $\hat K\ge(1-\gamma)K>0$), we have $B=\diag(\hat D_1^{-1},\dots,\hat D_m^{-1})FG^\top$, hence $\rank(B)\le m_{\mathrm{feat}}$ over $\C$ (and thus over $\R$, as $B$ is real). Positivity gives $B_{ia}>0$ and $\sum_{a=1}^m B_{ia}\le 1$. Writing $u_i=a_{j_i}K(q_i,k_{j_i})>0$ and $w_i=\sum_{\ell\ne j_i}a_\ell K(q_i,k_\ell)\ge 0$, we have $w_i/u_i\le(1-\alpha+\eta)/(\alpha-\eta)$, so
\begin{align*}
  B_{ii} &\ge \frac{(1-\gamma)u_i}{(1-\gamma)u_i+(1+\gamma)w_i} \\
         &\ge \frac{(1-\gamma)(\alpha-\eta)}{(1-\gamma)(\alpha-\eta)+(1+\gamma)(1-\alpha+\eta)}
          = \beta(\alpha-\eta,\gamma). \qedhere
\end{align*}
\end{proof}

\begin{proof}[Proof of Theorem~\ref{thm:selectivity}]
\emph{Part~(1):} Renormalize rows via $\tilde B_{ia}:=B_{ia}/\sum_{c=1}^m B_{ic}$. Then $\rank(\tilde B)=\rank(B)\le m_{\mathrm{feat}}$, $\tilde B_{ia}>0$, $\sum_a\tilde B_{ia}=1$, and $\tilde B_{ii}\ge B_{ii}\ge\beta(\alpha-\eta,\gamma)$. By Sylvester's identity, $\tilde B$ has at most $k\le m_{\mathrm{feat}}$ nonzero complex eigenvalues $\lambda_1,\dots,\lambda_k$ with $\tr(\tilde B)=\sum_{t=1}^k\lambda_t$. Since $\norm{\tilde B}_{\infty\to\infty}=1$, $|\lambda_t|\le 1$, so
\[
  m\,\beta(\alpha-\eta,\gamma) \le \tr(\tilde B) = \left|\sum_{t=1}^k \lambda_t\right| \le \sum_{t=1}^k |\lambda_t| \le k \le m_{\mathrm{feat}}.
\]
Letting $\eta\downarrow 0$ and taking the ceiling proves~\eqref{eq:linear_beta}. For nonnegative factorizations $\tilde B=UV^\top$ ($U,V\ge 0$ scaled to $\sum_a V_{at}=1$, $\sum_t U_{it}=1$), $\tilde B_{ii}=\sum_t U_{it}V_{it}\le\sum_t V_{it}$ directly yields $\tr(\tilde B)\le m_{\mathrm{feat}}$.

\emph{Part~(2):} If $\alpha>(1+\gamma)/2$, then $\beta(\alpha,\gamma)>1/2$; pick $\eta>0$ with $\beta(\alpha-\eta,\gamma)>1/2$. Then $B_{ii}>1/2\ge\sum_{a\ne i}B_{ia}$ for all $i$, so $B$ is strictly row diagonally dominant, nonsingular by Levy--Desplanques~\cite{varah1975}, and $m_{\mathrm{feat}}\ge\rank(B)=m=R_\alpha$.

\emph{Part~(3):} Restrict $\hat P$ to $\hat B_{ia}=\hat P_{i,j_a}$. Then $\rank(\hat B)\le m_{\mathrm{feat}}$, $\hat B_{ii}\ge\alpha-\eta-\varepsilon$, and $\norm{\hat B}_{\infty\to\infty}\le 1+\varepsilon$, giving $|\lambda_t|\le 1+\varepsilon$ and $m_{\mathrm{feat}}\ge m(\alpha-\eta-\varepsilon)/(1+\varepsilon)$; let $\eta\downarrow 0$.

\emph{Part~(4):} At $\alpha=(1+\gamma)/2$ on $\Q=\{\pm e_1\}$ with $k_{1,2}=\pm\theta e_1$, $\theta=\frac{1}{2}\ln\frac{1+\gamma}{1-\gamma}$, $p_1(+e_1)=p_2(-e_1)=\frac{1+\gamma}{2}$ and $\hat K\equiv\sqrt{1-\gamma^2}$ satisfies~\eqref{eq:rel_kernel} with $m_{\mathrm{feat}}=1<2=R_{(1+\gamma)/2}$. For $r\ge 2$ orthogonal blocks of $k\ge 2$ identical unit keys $e_1,\dots,e_r$ on $\Q=B_2(0,\rho)$, strict positivity keeps $p_j(q)<1/k$ for all $q\in B_2(0,\rho)$. Choosing $\rho=\ln\frac{k(r-1)\alpha}{1-k\alpha}>0$ for $\alpha\in(\frac{r-1}{rk},\frac{1}{k})$, $q_b^*=\rho e_b\in B_2(0,\rho)$ yields $p_j(q_b^*)=\frac{e^\rho}{k e^\rho + k(r-1)}=\alpha$ for every key $j$ in block $b$. Thus $\sup_{q\in B_2(0,\rho)}p_j(q)\ge\alpha$ for all $j\in[rk]$ (while remaining $<1/k$), proving $R_\alpha(S,B_2(0,\rho))=rk$. Since there are only $r$ distinct keys, the exact kernel matrix has signed and nonnegative rank $r=\lceil R_\alpha\alpha\rceil$.
\end{proof}

% =============================================================================
\section{Proofs of Quantization, Calibration, Streaming, and Propagation Results}
\label{app:thm2}

\begin{proof}[Proof of Theorem~\ref{thm:cert_quant}]
\emph{Part~(1) (Common lift scaling and composition):} For any $M_b$-admissible block $S_b$ and any common $M\ge\max_b M_b$, linearity gives
\begin{align*}
  P_{S_b}^{(M)}(q,u)
  &= D_{S_b}(q) + \frac{\ip{u}{N_{S_b}(q)}}{2M} \\
  &= D_{S_b}(q) + \frac{\ip{(M_b/M)u}{N_{S_b}(q)}}{2M_b} \\
  &= P_{S_b}^{(M_b)}\!\left(q,\tfrac{M_b}{M}u\right).
\end{align*}
Since $0<M_b/M\le 1$, $u\in B_2(0,1)\implies\tilde u:=(M_b/M)u\in B_2(0,1)$, so taking suprema over $B_2(0,1)$ yields
\begin{align*}
  \tau^{(M)}(S_b,\hat S_b)
  &= \sup_{q\in\Q,\,\norm{u}_2\le 1}
     \left|\log\frac{P_{S_b}^{(M_b)}(q,\tfrac{M_b}{M}u)}{P_{\hat S_b}^{(M_b)}(q,\tfrac{M_b}{M}u)}\right| \\
  &\le \tau^{(M_b)}(S_b,\hat S_b) \le \tau_b.
\end{align*}
At common $M$, $P_S^{(M)}=\sum_b P_{S_b}^{(M)}$ and $e^{-\tau_b}P_{\hat S_b}^{(M)}\le P_{S_b}^{(M)}\le e^{\tau_b}P_{\hat S_b}^{(M)}$; summing and dividing by $\sum_a P_{\hat S_a}^{(M)}>0$ yields $\sum_b\hat\pi_b e^{-\tau_b}\le P_S^{(M)}/P_{\hat S}^{(M)}\le\sum_b\hat\pi_b e^{\tau_b}$. Weighted Cauchy--Schwarz on $\{\hat\pi_b\}$ gives $P_{\hat S}^{(M)}/P_S^{(M)}\le\sum_b\hat\pi_b e^{\tau_b}$; taking $\log$ and using $\hat\pi_b\le 3\hat w_b$ proves~\eqref{eq:cw_merge}. When $M\ge M_{\mathrm{suffix}}$, $P_X^{(M)}(q,u)\in[\frac{1}{2}D_X(q),\frac{3}{2}D_X(q)]$, preserving both ratio bounds upon adding $X$ and yielding the continuation bound $4M\tanh(\tau^{(M)}/2)$. In finite-precision decoding under IEEE-754 normal range ($d_v u_{\mathrm{fp32}}<1/2$, $\gamma_{d_v}<1$), applying~\eqref{eq:m_eff} with $M_b^{\mathrm{eff}}=(1+u_{\mathrm{prec}})\rho_{\mathrm{proj}}(d_v)M_b$ (or the joint upward-rounded envelope $\tilde M_b$ bounding both original and reconstructed values) guarantees admissibility of both original and reconstructed values at $M_b^{\mathrm{eff}}$.

\emph{Part~(2):} Fix $q\in\Q$. Writing $P_S/P_{\hat S}=(D_S/D_{\hat S})\cdot\frac{1+\ip{u}{a}}{1+\ip{u}{b}}$ ($\norm{a}_2,\norm{b}_2\le 1/2$), $\frac{1+\ip{u}{a}}{1+\ip{u}{b}}\le\lambda$ for all $\norm{u}_2\le 1$ iff $\norm{a-\lambda b}_2\le\lambda-1$ ($\lambda\ge 1$), squaring to $(1-\norm{b}_2^2)\lambda^2-2(1-\ip{a}{b})\lambda+(1-\norm{a}_2^2)\ge 0$ with larger root $r_{\max}(a,b)$ and symmetric minimum $(r_{\max}(b,a))^{-1}$, yielding $\log c_\tau^*$ (finite because $-\infty<h_{\inf}\le h_{\sup}<+\infty$ and $r_{\max}\in[1,3]$).

For finite-horizon calibration, when $s{=}0$, $a_{q,0}=b_{q,0}(c)=1$ so $\phi_{q,0}(c)=e(q)$ is constant in $c$ ($H{=}0$ gives sublevel set $\R$ if $t\ge\sup_\Q e$ and $\emptyset$ otherwise). For $s>0$, let $a=a_{q,s}\in(0,1)$ and $\psi_{q,s}(b):=\norm{a F_S - b F_{\hat S}}_2 + M|a-b|$ on $[0,1]$. Writing $aF_S-(a\pm\delta)F_{\hat S}=a\Delta_F\mp\delta F_{\hat S}$ ($\Delta_F=F_S-F_{\hat S}$, $e=\norm{\Delta_F}_2$) with $\norm{F_{\hat S}}_2\le M$, reverse triangle inequality gives
\begin{align*}
  \psi_{q,s}(a\pm\delta) &\ge a e - \delta\norm{F_{\hat S}}_2 + M\delta \\
  &= \psi_{q,s}(a) + (M-\norm{F_{\hat S}}_2)\delta \ge a e,
\end{align*}
so $\psi_{q,s}$ attains its global minimum at $b=a$; since $\psi_{q,s}$ is convex in $b$ (a sum of a convex norm and $M|a-b|$), it is nonincreasing on $[0,a]$ and nondecreasing on $[a,1]$ (strictly if $\norm{F_{\hat S}}_2<M$). Since $\log c \mapsto b_{q,s}(e^{\log c})$ increases strictly from $\R$ onto $(0,1)$ with $b_{q,s}(e^{h(q)})=a_{q,s}$, every sublevel set $\{\log c:\phi_{q,s}(e^{\log c})\le t\}$ is an interval, so their intersection is an interval (quasiconvexity). Because $\phi_{q,s}(e^{\log c})$ decreases on $(-\infty, h_{\inf}]$ and increases on $[h_{\sup}, +\infty)$ uniformly across $(q,s)$, the infimum over $\R$ equals the infimum over $[h_{\inf}, h_{\sup}]$; lower semicontinuity guarantees attainment at some $\log c_H^*\in[h_{\inf},h_{\sup}]$ (possibly on a flat interval).

To compute exact sublevel endpoints for $s>0$ and threshold $t$: if $t < a e$, the sublevel set is empty. If $t\ge a e$, $\psi_{q,s}(a\pm\delta)\le t \iff \norm{a\Delta_F\mp\delta F_{\hat S}}_2 \le t - M\delta$. Enforcing the \emph{nonnegativity sign constraint} $t - M\delta \ge 0$ ($\delta\in[0,t/M]$) \emph{before squaring} yields the equivalent inequality $Q_\pm(\delta):=A\delta^2 - 2B_\pm\delta + C \ge 0$ on $[0,t/M]$, where $A=M^2-\norm{F_{\hat S}}_2^2\ge 0$, $B_\pm=Mt\mp a\ip{\Delta_F}{F_{\hat S}}\ge M(t-ae)+ae(M-\norm{F_{\hat S}}_2)\ge 0$, $C=t^2-a^2e^2\ge 0$, and $Q_\pm(t/M)=-\norm{a\Delta_F\mp(t/M)F_{\hat S}}_2^2\le 0$. We handle all degeneracies in four strictly mutually exclusive cases, checking the zero-threshold singleton before applying the quadratic formula:
(i)~$t{=}0$ (forcing $e{=}0$, $B_\pm{=}C{=}0$, with either $A>0$ or $A{=}0$): the sign constraint $\delta\in[0,t/M]=\{0\}$ immediately forces $\delta_\pm{=}0$, yielding the singleton sublevel set $\log c = h(q)$ (note this covers zero value vectors $F_S=F_{\hat S}=0$ where $A=M^2>0$);
(ii)~$t>0$, $C{=}0$, and $B_\pm>0$: $\delta_\pm=0$;
(iii)~$t>0$, $C>0$, and $B_\pm>0$ (both $A>0$ and linear $A{=}0$): the Citardauq root $\delta_\pm = C/(B_\pm + \sqrt{\max(0,B_\pm^2-AC)})\in[0,t/M]$ is exact and avoids $0/0$ when $A=0$;
(iv)~$t>0$ and $B_\pm{=}0$ (forcing $t=ae>0$, $C{=}0$, $\norm{F_{\hat S}}_2=M$, hence $A{=}0$ and $Q_\pm(\delta)\equiv 0$ on $[0,t/M]$): flat plateau with exact endpoint $\delta_\pm = t/M$ clipped to $[0,1-a]$ (for $+$) or $[0,a]$ (for $-$).
Inverting $b\in(0,1)$ via $\log c = \log(s/D_{\hat S})+\log(b/(1-b))$ (with $b\le 0\mapsto -\infty$, $b\ge 1\mapsto +\infty$) and intersecting over $(q,s)$ in the specified domain yields the exact sublevel interval; epigraph bisection certifies the optimal objective to tolerance $\varepsilon$ in $\lceil\log_2(2M/\varepsilon)\rceil$ feasibility queries. Safe monotonicity~\eqref{eq:safe_cal} follows directly from monotonicity of $\psi_{q,s}$ on $[0,a_{q,s}]$ when $h_{\inf}>0$ and on $[a_{q,s},1]$ when $h_{\sup}<0$.

\emph{Part~(3):} Setting $\alpha_j(u)=1+\ip{u}{v_j}/(2M)\in[1/2,3/2]$ and $\hat\alpha_j(u)=1+\ip{u}{\hat v_j}/(2M)\in[1/2,3/2]$, $|\alpha_j(u)-\hat\alpha_j(u)|\le\nu/(2M)$ yields $\alpha_j/\hat\alpha_j,\hat\alpha_j/\alpha_j\le 1+\nu/M$. Because $S$ and $\hat S$ share the same positive historical weights $a_j=\hat a_j>0$, the weight ratio $a_j/\hat a_j=1$ cancels in $P_j(q,u)/\hat P_j(q,u)$; multiplying by $e^{\pm\delta_K}$ and summing proves~\eqref{eq:thm_d1}, with equality at $L{=}1$, $k_1{=}\hat k_1{=}0$, $\hat v_1{=}-Me_1$, $v_1{=}(-M+\nu)e_1$, $u{=}e_1$. (If distinct positive weights $\hat a_j>0$ are used, $P_j/\hat P_j$ acquires the factor $a_j/\hat a_j\in[e^{-|\log(a_j/\hat a_j)|}, e^{|\log(a_j/\hat a_j)|}]$, adding $\max_j|\log(a_j/\hat a_j)|$ to~\eqref{eq:thm_d1} and $|\log(a_j/\hat a_j)|$ to $t_j(q)$ below.)

\emph{Part~(4):} Applying Part~(3) atomwise under shared weights $a_j=\hat a_j>0$ (or with $t_j(q)+|\log(a_j/\hat a_j)|$ when $\hat a_j\ne a_j$) gives $e^{-t_j}\hat P_j\le P_j\le e^{t_j}\hat P_j$, hence $\sum_j\hat\pi_j e^{-t_j}\le P_S/P_{\hat S}\le\sum_j\hat\pi_j e^{t_j}$. Weighted Cauchy--Schwarz on $\{\hat\pi_j\}$ gives $P_{\hat S}/P_S\le\sum_j\hat\pi_j e^{t_j}$, proving $|\log(P_S/P_{\hat S})|\le\log\sum_j\hat\pi_j e^{t_j}$. Swapping $S\leftrightarrow\hat S$ gives the exact-weight bound; taking pointwise minimum then $\sup_{q,u}$ proves~\eqref{eq:pmin_cert}. Since $\pi_j,\hat\pi_j\le\max\{\pi_j,\hat\pi_j\}$,~\eqref{eq:pmin_cert} is never weaker than max-weight, and is strictly tighter whenever $\pi_j\ne\hat\pi_j$ on an atom with $t_j>0$. On $L{=}2$, $q{=}1$, $v{=}\hat v{=}0$, $k{=}(+t/2,-t/2)$, $\hat k{=}(-t/2,+t/2)$ with $t{=}0.5$, both exact- and decoded-weight bounds equal $0.5000$ while max-weight yields $0.5920>0.5000$. Conversely, on $\Q=\{q_1,q_2\}$ with $L{=}2$, $v{=}\hat v{=}0$, exact logits $(1,1)$ on $q_1$ and $(0.1,-0.1)$ on $q_2$, and quantized logits $(0,0)$ on both, pointwise-min is strictly tighter at $q_2$ ($0.1000<0.1047$) while both suprema are attained at $q_1$ and equal $1.0000$.

\emph{Dual-Sphere Extremum, Sandwich, and Minimax Separation:}
For fixed $q$, $\sum_j\pi_j(q,u)(e^{t_j}-1)=(\mu+\ip{u}{g}/(2M))/(1+\ip{u}{F_S}/(2M))$ with $\mu=\sum_j p_j(e^{t_j}-1)$ and $g=\sum_j p_j(e^{t_j}-1)v_j$. Bounding this ratio by $\lambda\ge\mu$ over $\norm{u}_2\le 1$ is equivalent to $\frac{1}{2M}\norm{g-\lambda F_S}_2\le\lambda-\mu$, solved in $O(d_v)$ by $\lambda^*(q)=(B+\sqrt{B^2-AC})/A$ with $A=1-\norm{F_S}_2^2/(4M^2)\ge 3/4$, $B=\mu-\ip{g}{F_S}/(4M^2)$, $C=\mu^2-\norm{g}_2^2/(4M^2)$. Under decoded weights, restoring $U$ bounds $\hat P^{(U)}/\hat P^{(0)}\in[1-\Delta_U^-,1+\Delta_U^+]$ ($\Delta_U^+=\sum_{i\in U}\hat\pi_i^{(0)}(e^{t_i}-1)$, $\Delta_U^-=\sum_{i\in U}\hat\pi_i^{(0)}(1-e^{-t_i})$), giving $E_{\mathrm{frozen}}/(1+\Delta_U^+)\le E_{\mathrm{true}}\le E_{\mathrm{frozen}}/(1-\Delta_U^-)$; under exact weights $\pi_j$, drift is identically zero. On 2 queries and 3 atoms with excesses $c_{q_1}=(0.45,0.80,0.00)$ and $c_{q_2}=(0.45,0.00,0.10)$ at $|U|{=}1$, mean sorting picks Atom~1 ($\max_q=0.80$) while minimax picks Atom~2 ($\max_q=0.55$).
\end{proof}

\begin{proof}[Proof of Theorem~\ref{thm:single_seal} and Propositions~\ref{prop:fixed_suffix}--\ref{prop:multilayer}]
Theorem~\ref{thm:single_seal} follows from Theorem~\ref{thm:cert_quant}(1) via~\eqref{eq:common_lift} at common $M\ge\max\{\max_b M_b^{\mathrm{eff}}, M_{\mathrm{tail}}\}$ with $\tau_{\mathrm{tail}}{=}0$. Propositions~\ref{prop:fixed_suffix} and~\ref{prop:mckp} follow by direct substitution.

For Proposition~\ref{prop:multilayer}(1), telescope $\Phi(E)-\Phi(0)$ across intermediate hybrid states $H^{(m)}=(E_0,\dots,E_{m-1},0,\dots,0)$ ($H^{(0)}=0$, $H^{(L_{\mathrm{lay}})}=E$):
\begin{align*}
  \norm{\Phi(E)-\Phi(0)}_\infty
  &\le \sum_{\ell=0}^{L_{\mathrm{lay}}-1}\norm{\Phi(H^{(\ell+1)})-\Phi(H^{(\ell)})}_\infty \\
  &\le \sum_{\ell=0}^{L_{\mathrm{lay}}-1} L_\ell^{\mathrm{down}}\norm{E_\ell}_F,
\end{align*}
requiring uniform $L_\ell^{\mathrm{down}}$ along $H^{(\ell)}\to H^{(\ell+1)}$ (axis-only slopes at $0$ do not suffice: for $\Phi(e_0,e_1)=e_0+e_1+10e_0e_1$, both axis slopes at $0$ equal $1$, yet $|\Phi(1,1)-\Phi(0,0)|=12>2$). For part~(2), under $C^1$ regularity with $K$-Lipschitz Jacobian on a convex neighborhood of $\{tE:t\in[0,1]\}$,
\begin{align*}
  \norm{\Phi(E)-\Phi(0)-J(0)E}_\infty
  &= \norm{\int_0^1 \bigl(J(tE)-J(0)\bigr)E\,dt}_\infty \\
  &\le \frac{K}{2}\sum_{\ell=0}^{L_{\mathrm{lay}}-1}\norm{E_\ell}_F^2.
\end{align*}
Part~(3) holds because $|\hat z_{t,y}-z_{t,y}|<\frac{1}{2}\mathrm{margin}(z_t)$ for all $y$ reduces every logit gap $z_{t,y_t^*}-z_{t,y}$ by strictly less than $\mathrm{margin}(z_t)$, preserving the strict maximum $y_t^*$.
\end{proof}

% =============================================================================
\section{Precision-Isolated Layer Sensitivity Verification}
\label{app:sensitivity}

\begin{figure}[htbp]
\centering
\includegraphics[width=\columnwidth]{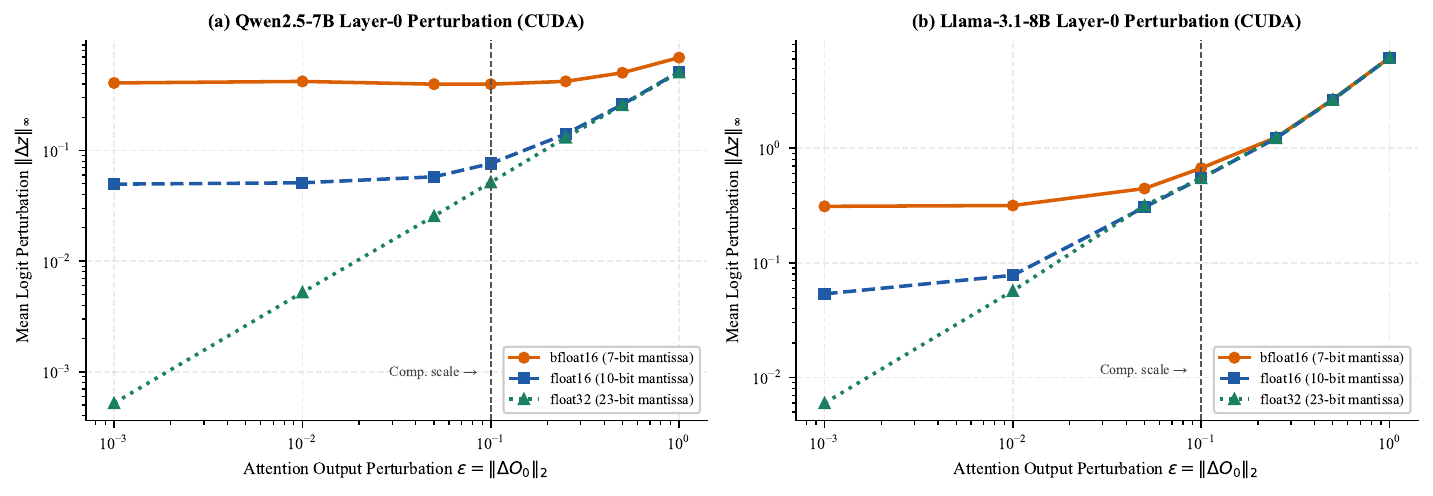}
\caption{\textbf{Precision-Isolated Layer Sensitivity Sweep on CUDA.} Sub-ULP \texttt{bf16} rounding ($\epsilon{=}10^{-3}$) drops at compression scale ($\epsilon\in[0.1,1.0]$), where \texttt{bf16}, \texttt{fp16}, and \texttt{fp32} exhibit consistent Layer-0 vs.\ final-layer ordering.}
\label{fig:app_sensitivity}
\end{figure}

Table~\ref{tab:prec_audit} and Fig.~\ref{fig:app_sensitivity} document the CUDA precision-isolation diagnostic supporting Proposition~\ref{prop:multilayer}. Sub-ULP perturbations ($\epsilon{=}10^{-3}$) expose an $8.22\times$ \texttt{bf16}/\texttt{fp16} mantissa rounding artifact, whereas compression-scale perturbations ($\epsilon\in[0.1,1.0]$) yield consistent $9.7\times$--$32.3\times$ Layer-0 to final-layer slopes across \texttt{bf16}, \texttt{fp16}, and \texttt{fp32} (with residual \texttt{bf16} attenuation on \texttt{Qwen2.5-7B}, $0.336$ vs.\ $0.506$ in \texttt{fp32}). Table~\ref{tab:prec_audit} perturbs pre-$W_O$ activations and measures $\ell_\infty$ logit changes for precision isolation, whereas live allocation weights $\{\hat w_\ell\}$ perturb attention-module outputs at $\epsilon{=}0.5$ across six strided layers on a disjoint calibration prompt using square-root-damped mean-normalized $\ell_2$ logit responses; neither supplies certified uniform Lipschitz constants.

\begin{table}[htbp]
\centering
\scriptsize
\setlength{\tabcolsep}{3.0pt}
\caption{Precision-Isolated Layer-0 Sensitivity Audit on CUDA (8 Perturbation Directions).}
\label{tab:prec_audit}
\begin{tabular}{@{}lrrrrrc@{}}
\toprule
Model / Prec. & Clean & $\epsilon{=}0$ & $\epsilon{=}10^{-3}$ & L0 Slope & Last Slope & L0/Last \\
\midrule
\texttt{Qwen7B bf16} & $0.00$ & $0.00$ & $0.40825$ & $0.336$ & $0.020$ & $17.0\times$ \\
\texttt{Qwen7B fp16} & $0.00$ & $0.00$ & $0.04966$ & $0.492$ & $0.044$ & $11.1\times$ \\
\texttt{Qwen7B fp32} & $0.00$ & $0.00$ & $0.00052$ & $0.506$ & $0.052$ & $9.7\times$ \\
\midrule
\texttt{Llama8B bf16} & $0.00$ & $0.00$ & $0.31122$ & $6.238$ & $0.193$ & $32.3\times$ \\
\texttt{Llama8B fp16} & $0.00$ & $0.00$ & $0.05360$ & $6.332$ & $0.251$ & $25.2\times$ \\
\texttt{Llama8B fp32} & $0.00$ & $0.00$ & $0.00598$ & $6.334$ & $0.252$ & $25.1\times$ \\
\bottomrule
\end{tabular}
\end{table}

% =============================================================================
\section{Alternative Representations and Negative Results}
\label{app:neg_results}

We evaluated five alternative compression mechanisms on 7B--8B 4K--32K traces and excluded them from our final design based on observed empirical errors (these tests reflect our specific implementations rather than general impossibility results for the broader families):
\runitem{(1) Centered polynomial sketches and FAVOR+~\cite{performer}:} On outlier-free 32K \texttt{Llama-3.1-8B} ($99\%$ score SVD energy in $16.5$ dims), rank-32 key PCA incurred $14.98\times$ relative exponential-kernel error, degree-1 centered polynomials produced negative entries on $30.0\%$ of pairs, and 16-cluster residual score radii $\rho_{\mathrm{emp},p90}\in[10.3,26.9]$ required Taylor degree $p\ge 29$--$31$ to certify $\gamma\le 0.2$ (FAVOR+ suffix errors $1.15$--$3.18$).
\runitem{(2) Global ellipsoidal admission:} A delayed needle with $6.15\times 10^{-9}$ historical weight reached $0.994$ future weight and $1.988$ eviction error.
\runitem{(3) Centroid averaging:} Mean-key centroids distorted partition denominators on sharp heads compared with weighted real atoms~\cite{haverbeck}.
\runitem{(4) Unconditional all-head calibration:} Inflated mean SnapKV suffix error across all six 7B/8B 4K--32K runs (\texttt{Llama} 32K: $0.078\to 0.117$; \texttt{Qwen} 32K: $0.505\to 0.740$), illustrating Proposition~\ref{prop:fixed_suffix}; safe calibration (Theorem~\ref{thm:cert_quant}(2)) removed this regression.
\runitem{(5) Block-shared key-residual shift $c_B$:} Quantization residuals were near-isotropic ($\mathrm{SVD}_{90}=86.3$--$92.3/128$; block-64 energy $1.03\times$--$1.38\times$ null); mean $c_B$ shifted 4-bit suffix error by $+0.4\%$ to $-3.9\%$ vs.\ $-52\%$ to $-90\%$ for matched-byte sparse BF16 protection.

% =============================================================================
\section{Complete Per-Configuration Tables, Statistical Audit, and Projections}
\label{app:full_tables}

\begin{figure*}[t]
\centering
\includegraphics[width=\textwidth]{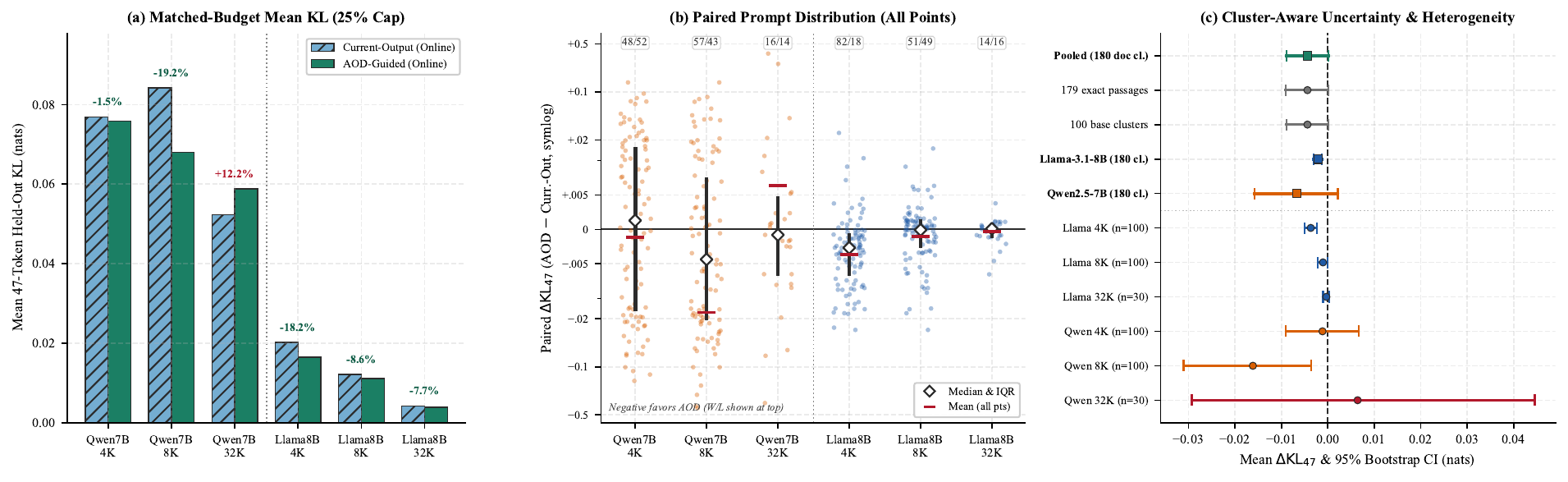}
\caption{\textbf{Secondary 460-Evaluation Multi-Baseline Suite: Online AOD vs.\ Current-Output-Error Allocation (47-Token Post-Compression KL, $25\%$ Cap).} \textbf{(a)}~Matched-budget mean $\mathrm{KL}_{47}$ across all six \texttt{(model, context)} cells with exact relative reductions (overlapping $460/460$ triples with Table~\ref{tab:factorial_2x2_600}). \textbf{(b)}~Full per-prompt paired difference distribution $\Delta\mathrm{KL}_{47}=\mathrm{KL}_{\mathrm{AOD}}-\mathrm{KL}_{\mathrm{OutErr}}$ on a symmetric log scale plotting every individual prompt without outlier suppression, alongside medians/IQRs (diamonds/bars), all-point means (red ticks), and win/loss counts. \textbf{(c)}~Cluster-aware ($180$/$179$/$100$ clusters) and per-cell 95\% bootstrap CIs in nats.}
\label{fig:aod_efficacy}
\end{figure*}

\begin{figure*}[p]
\centering
\includegraphics[width=0.86\textwidth]{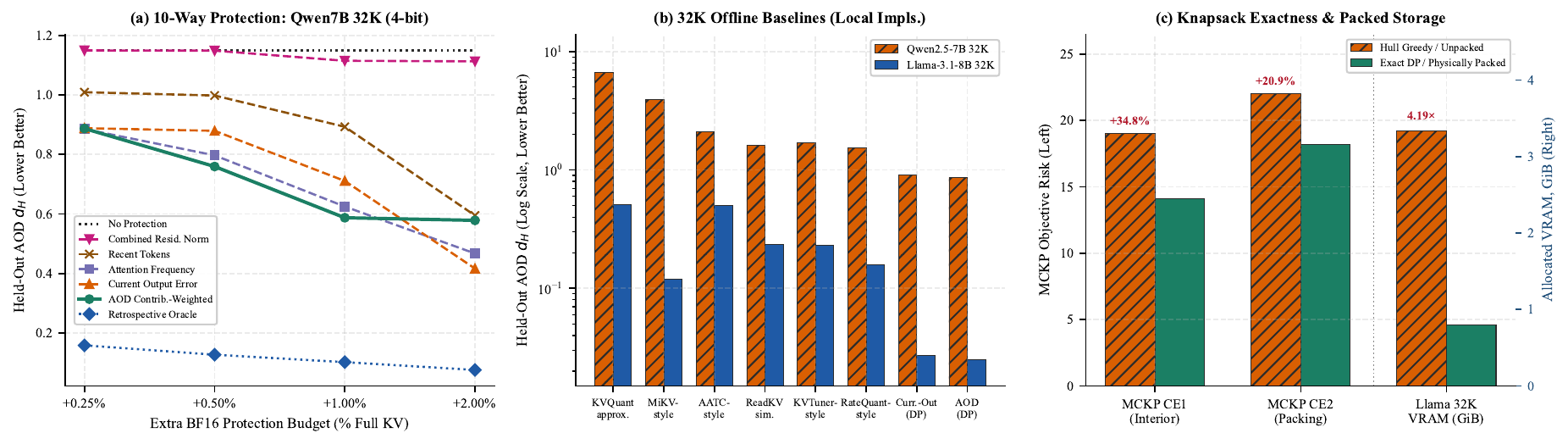}
\caption{\textbf{32K Secondary Evaluations and Allocation Exactness.} \textbf{(a)}~10-way matched-byte residual protection on \texttt{Qwen2.5-7B} 32K (4-bit base): query-agnostic norms yield $\le 3.3\%$ reduction while AOD contribution-weighted protection leads causal scorers at $+0.5\%$--$+1\%$~B ($-49\%$ vs.\ no protection, $-17.4\%$ vs.\ current output error at $+1\%$~B; \texttt{Current Output Error} and \texttt{Attention Frequency} overtake at $+2\%$~B). \textbf{(b)}~32K offline baselines (local implementations with realized byte ratios: \texttt{KVQuant approx.}\ $22.0\%$~B, \texttt{MiKV-style} $25.0\%$~B, \texttt{AATC-style} $26.2\%$--$26.5\%$~B, \texttt{KVTuner-style} $24.0\%$~B, \texttt{RateQuant-style} $25.0\%$~B; progressive-fetch \texttt{ReadKV sim.}\ $31.25\%$ stored / $21.9\%$ fetched vs.\ $25.0\%$~B DP). \textbf{(c)}~Discrete MCKP convex-hull suboptimality ($+34.8\%$, $+20.9\%$; left axis) and unpacked vs.\ physically packed 32K VRAM ($3.33$ vs.\ $0.80$~GiB, $4.19\times$; right axis).}
\label{fig:app_baselines}
\end{figure*}

\begin{figure*}[p]
\centering
\includegraphics[width=0.84\textwidth]{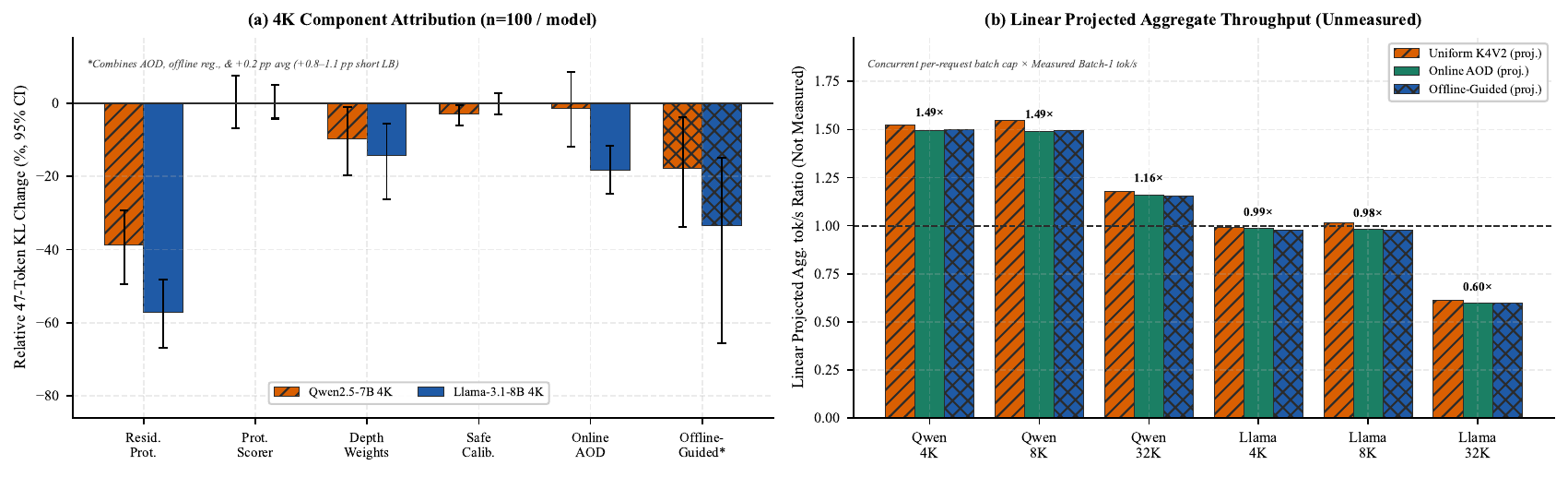}
\caption{\textbf{4K Component Attribution and Linear Projected Aggregate Throughput.} \textbf{(a)}~4K component attribution ($n{=}100$/model, 95\% paired bootstrap CIs on relative 47-token KL change) separating residual protection, protection scorer choice, empirical depth weights, safe calibration, online AOD, and secondary combined offline-guided allocation. \textbf{(b)}~Linear projected aggregate throughput ratios ($\mathrm{Est.\ MaxBatch}\times\mathrm{Measured\ B1\ tok/s}$, not measured concurrent multi-batch serving; cf.\ Table~\ref{tab:app_proj_throughput}).}
\label{fig:app_attr_proj}
\end{figure*}

Tables~\ref{tab:app_multiplicity}--\ref{tab:app_official_am} and Figs.~\ref{fig:aod_efficacy}, \ref{fig:app_baselines}, and~\ref{fig:app_attr_proj} report the explicit Holm--Bonferroni multiplicity families for the primary $600$-evaluation factorial (Table~\ref{tab:app_multiplicity}), unmeasured linear projected aggregate throughput (Table~\ref{tab:app_proj_throughput}), complete per-configuration results for the overlapping secondary $460$-evaluation multi-baseline suite (Tables~\ref{tab:app_full_runs}--\ref{tab:app_task_level}), matched-byte overdetermined local trace comparisons against mass-preserving compaction/coresets (Table~\ref{tab:app_compaction_frontier}), the live official external \texttt{Attention Matching} and end-to-end standalone Triton runtime tables (Table~\ref{tab:app_official_am}), 10-way residual protection, 32K offline local baselines, and 4K component attribution.

\begin{table*}[t]
\centering
\scriptsize
\setlength{\tabcolsep}{3.5pt}
\caption{Explicit Holm--Bonferroni Multiplicity Families for the Primary Strict-Cap $600$-Evaluation ($220$-Prompt-ID) $2\times 2$ Factorial. Families~A--C use 220-ID cluster-level paired Wilcoxon ($p_W$) and paired-$t$ ($p_t$) tests; Family~D evaluates $n{=}100$ mutually distinct prompts per cell under both per-mode ($m{=}6$) and joint ($m{=}12$) families.}
\label{tab:app_multiplicity}
\resizebox{\textwidth}{!}{%
\begin{tabular}{@{}llrrrrrr@{}}
\toprule
Multiplicity Family ($m$) & Contrast & Abs.\ $\Delta\mathrm{KL}_{47}$ & Rel.\ $\Delta$ & Raw $p_W$ & Holm $p_W$ & Raw $p_t$ & Holm $p_t$ \\
\midrule
\textbf{Family A: Main Effects ($m{=}2$, 220 cl.)} & Objective Main Effect & $-.005181$ & $-11.40\%$ & $2.84{\times}10^{-2}$ & $0.0567$ & $1.07{\times}10^{-1}$ & $0.2145$ \\
 & Profiling Main Effect & $+.001080$ & $+2.55\%$ & $2.88{\times}10^{-2}$ & $0.0567$ & $4.84{\times}10^{-1}$ & $0.4839$ \\
\quad \emph{(Interaction $I$, omnibus $m{=}3$)} & Interaction $I$ (Off $-$ On) & $-.001015$ & $-2.23\%$ & $7.78{\times}10^{-1}$ & $0.7776$ & $9.05{\times}10^{-1}$ & $0.9679$ \\
\midrule
\textbf{Family B: Simple Objective ($m{=}2$, 220 cl.)} & Online AOD vs.\ OutErr & $-.004673$ & $-10.47\%$ & $9.48{\times}10^{-2}$ & $0.1276$ & $9.12{\times}10^{-2}$ & $0.1823$ \\
 & Offline AOD vs.\ OutErr & $-.005688$ & $-12.30\%$ & $6.38{\times}10^{-2}$ & $0.1276$ & $2.35{\times}10^{-1}$ & $0.2349$ \\
\midrule
\textbf{Family C: Model Subgroups ($m{=}4$, 220 cl.)} & \texttt{Llama-3.1-8B} Online ($300$) & $-.001859$ & $-13.81\%$ & $1.34{\times}10^{-4}$ & $\mathbf{4.03{\times}10^{-4}}$ & $1.78{\times}10^{-5}$ & $\mathbf{5.33{\times}10^{-5}}$ \\
 & \texttt{Llama-3.1-8B} Offline ($300$) & $-.002623$ & $-20.95\%$ & $6.25{\times}10^{-14}$ & $\mathbf{2.50{\times}10^{-13}}$ & $3.45{\times}10^{-11}$ & $\mathbf{1.38{\times}10^{-10}}$ \\
 & \texttt{Qwen2.5-7B} Online ($300$) & $-.007488$ & $-9.87\%$ & $5.15{\times}10^{-1}$ & $0.9089$ & $1.67{\times}10^{-1}$ & $0.3345$ \\
 & \texttt{Qwen2.5-7B} Offline ($300$) & $-.008753$ & $-10.95\%$ & $4.54{\times}10^{-1}$ & $0.9089$ & $3.62{\times}10^{-1}$ & $0.3622$ \\
\midrule
\textbf{Family D: Joint Cells ($m{=}12$, $n{=}100$/cell)} & \multicolumn{7}{l}{Per-mode Holm-6 survivors ($p_W<0.05$): Online $2/6$ (\texttt{Llama} 4K, \texttt{Qwen} 8K); Offline $4/6$ (\texttt{Llama} 4K/8K/32K, \texttt{Qwen} 8K; Table~\ref{tab:factorial_2x2_600}).} \\
 & \multicolumn{7}{l}{Joint Holm-12 survivors: $4/12$ Wilcoxon (\texttt{Llama} 4K On/Off, \texttt{Llama} 32K Off, \texttt{Qwen} 8K On); $6/12$ paired-$t$ (adding \texttt{Llama} 8K Off, \texttt{Qwen} 8K Off).} \\
\bottomrule
\end{tabular}}
\end{table*}

\begin{table*}[t]
\centering
\footnotesize
\setlength{\tabcolsep}{8.0pt}
\caption{Linear Projected Aggregate Throughput (Not Measured Multi-Batch GPU Serving). Computed as conservative concurrent $\mathrm{Est.\ MaxBatch}\times\mathrm{Measured\ B1\ tok/s}$ from Table~\ref{tab:systems_main}.}
\label{tab:app_proj_throughput}
\begin{tabular}{@{}lrrrr@{}}
\toprule
Config & Full-KV & K4V2 & Online AOD & Offline-Guided \\
\midrule
\texttt{Qwen7B} 4K & $891$ & $1{,}357$ ($+52\%$) & $1{,}330$ ($+49\%$) & $1{,}337$ ($+50\%$) \\
\texttt{Qwen7B} 8K & $422$ & $652$ ($+55\%$) & $628$ ($+49\%$) & $630$ ($+49\%$) \\
\texttt{Qwen7B} 32K & $67$ & $79$ ($+18\%$) & $77$ ($+16\%$) & $77$ ($+16\%$) \\
\texttt{Llama8B} 4K & $274$ & $272$ ($-1\%$) & $270$ ($-1\%$) & $267$ ($-2\%$) \\
\texttt{Llama8B} 8K & $144$ & $146$ ($+2\%$) & $141$ ($-2\%$) & $141$ ($-2\%$) \\
\texttt{Llama8B} 32K & $24$ & $15$ ($-39\%$) & $14$ ($-40\%$) & $14$ ($-40\%$) \\
\bottomrule
\end{tabular}
\end{table*}

\begin{table*}[t]
\centering
\scriptsize
\setlength{\tabcolsep}{2.7pt}
\caption{Complete Per-Configuration Live Inference Results Across All Six Active $25\%$~B Runs (47-Token Held-Out KL, RTX~3090 CUDA, \texttt{flash\_attention}). Local baselines are labeled \texttt{KVTuner-style} and \texttt{RateQuant-style}; unfavorable variants are flagged ($\dagger$).}
\label{tab:app_full_runs}
\resizebox{\textwidth}{!}{%
\begin{tabular}{@{}llrrrrrrrrr@{}}
\toprule
Run ($n$) & Policy & Phys.\ B & Mean $\mathrm{KL}_{47}$ & Med.\ $\mathrm{KL}_{47}$ & PPL & TF Agr. & EM & Pres. & $\Delta\mathrm{KL}$ vs.\ OE & Comp (ms) \\
\midrule
\texttt{Qwen7B 4K} & Full-KV & $1.000$ & $0.00000$ & $0.00000$ & $26.22$ & $1.000$ & $.580$ & $1.000$ & --- & $0$ \\
($n{=}100$) & KVTuner-style / RateQuant-style / K4V2 & $.249/.250/.264$ & $.1837/.1302/.0852$ & $.151/.104/.070$ & $24.1/28.1/24.0$ & $.891/.911/.921$ & $.59/.59/.59$ & $.983/.983/.983$ & --- & $1794/1798/53$ \\
 & Current-Output (Online) & $.2500$ & $.07695$ & $.05106$ & $24.34$ & $.930$ & $.580$ & $1.000$ & $0.00\%$ & $1{,}934$ \\
 & AOD-Guided (Online) & $.2500$ & $.07580$ & $.05347$ & $23.33$ & $.928$ & $.580$ & $.983$ & $-1.50\%$ & $1{,}918$ \\
 & Offline-Guided (Secondary, Combined) & $.2519$ & $.06315$ & $.04548$ & $23.83$ & $.937$ & $.590$ & $1.000$ & $-17.94\%$ & $217$ \\
 & Contrib.-Weighted (Online)$^\dagger$ & $.2500$ & $.10439$ & $.07954$ & $24.08$ & $.918$ & $.580$ & $.983$ & $+35.66\%$ & $1{,}944$ \\
\midrule
\texttt{Qwen7B 8K} & Full-KV & $1.000$ & $0.00000$ & $0.00000$ & $23.73$ & $1.000$ & $.580$ & $1.000$ & --- & $0$ \\
($n{=}100$) & KVTuner-style / RateQuant-style / K4V2 & $.249/.250/.259$ & $.2031/.1596/.0994$ & $.161/.118/.075$ & $24.1/23.7/21.2$ & $.892/.915/.923$ & $.56/.57/.57$ & $.948/.966/.966$ & --- & $2405/2410/60$ \\
 & Current-Output (Online) & $.2500$ & $.08421$ & $.05700$ & $22.97$ & $.928$ & $.580$ & $.983$ & $0.00\%$ & $2{,}536$ \\
 & AOD-Guided (Online) & $.2500$ & $.06807$ & $.04374$ & $21.51$ & $.933$ & $.570$ & $.966$ & $-19.16\%$ & $2{,}527$ \\
 & Offline-Guided (Secondary, Combined) & $.2532$ & $.05828$ & $.03834$ & $21.50$ & $.939$ & $.570$ & $.983$ & $-30.79\%$ & $284$ \\
 & Contrib.-Weighted (Online)$^\dagger$ & $.2500$ & $.09762$ & $.06306$ & $21.42$ & $.926$ & $.560$ & $.948$ & $+15.93\%$ & $2{,}557$ \\
\midrule
\texttt{Qwen7B 32K} & Full-KV & $1.000$ & $0.00000$ & $0.00000$ & $33.76$ & $1.000$ & $1.000$ & $1.000$ & --- & $0$ \\
($n{=}30$) & KVTuner-style / RateQuant-style / K4V2 & $.249/.250/.252$ & $.2412/.1719/.0646$ & $.176/.100/.038$ & $39.9/33.7/31.0$ & $.915/.941/.946$ & $.93/.97/.97$ & $.933/.967/.967$ & --- & $7902/7911/173$ \\
 & Current-Output (Online) & $.2498$ & $.05240$ & $.01439$ & $33.38$ & $.963$ & $1.000$ & $1.000$ & $0.00\%$ & $8{,}028$ \\
 & AOD-Guided (Online)$^\dagger$ & $.2498$ & $.05881$ & $.01406$ & $32.78$ & $.967$ & $.967$ & $.967$ & $+12.23\%$ & $8{,}047$ \\
 & Offline-Guided (Secondary, Combined)$^\dagger$ & $.2498$ & $.06827$ & $.01537$ & $32.25$ & $.965$ & $.967$ & $.967$ & $+30.29\%$ & $1{,}049$ \\
 & Contrib.-Weighted (Online) & $.2498$ & $.03074$ & $.01710$ & $30.66$ & $.960$ & $.967$ & $.967$ & $-41.34\%$ & $8{,}054$ \\
\midrule
\texttt{Llama8B 4K} & Full-KV & $1.000$ & $0.00000$ & $0.00000$ & $11.39$ & $1.000$ & $.670$ & $1.000$ & --- & $0$ \\
($n{=}100$) & KVTuner-style / RateQuant-style / K4V2 & $.249/.250/.264$ & $.0868/.0499/.0319$ & $.068/.044/.025$ & $11.8/11.6/11.5$ & $.924/.942/.950$ & $.66/.65/.64$ & $.985/.970/.955$ & --- & $3479/3478/112$ \\
 & Current-Output (Online) & $.2500$ & $.02019$ & $.01476$ & $11.50$ & $.966$ & $.660$ & $.985$ & $0.00\%$ & $4{,}300$ \\
 & AOD-Guided (Online) & $.2500$ & $.01651$ & $.01124$ & $11.38$ & $.971$ & $.670$ & $1.000$ & $-18.23\%$ & $4{,}229$ \\
 & Offline-Guided (Secondary, Combined) & $.2521$ & $.01342$ & $.01122$ & $11.48$ & $.969$ & $.680$ & $1.000$ & $-33.50\%$ & $441$ \\
 & Contrib.-Weighted (Online) & $.2500$ & $.01757$ & $.01374$ & $11.47$ & $.963$ & $.650$ & $.970$ & $-12.96\%$ & $4{,}473$ \\
\midrule
\texttt{Llama8B 8K} & Full-KV & $1.000$ & $0.00000$ & $0.00000$ & $12.13$ & $1.000$ & $.640$ & $1.000$ & --- & $0$ \\
($n{=}100$) & KVTuner-style / RateQuant-style / K4V2 & $.249/.250/.259$ & $.0618/.0396/.0308$ & $.050/.035/.023$ & $12.9/12.3/12.0$ & $.926/.941/.947$ & $.62/.63/.62$ & $.953/.969/.969$ & --- & $4321/4331/124$ \\
 & Current-Output (Online) & $.2500$ & $.01216$ & $.00952$ & $12.27$ & $.970$ & $.630$ & $.984$ & $0.00\%$ & $5{,}154$ \\
 & AOD-Guided (Online) & $.2500$ & $.01111$ & $.00856$ & $12.10$ & $.968$ & $.640$ & $1.000$ & $-8.60\%$ & $5{,}085$ \\
 & Offline-Guided (Secondary, Combined) & $.2532$ & $.00944$ & $.00784$ & $12.29$ & $.971$ & $.640$ & $1.000$ & $-22.35\%$ & $531$ \\
 & Contrib.-Weighted (Online) & $.2500$ & $.01208$ & $.00919$ & $12.28$ & $.968$ & $.630$ & $.984$ & $-0.63\%$ & $5{,}328$ \\
\midrule
\texttt{Llama8B 32K} & Full-KV & $1.000$ & $0.00000$ & $0.00000$ & $14.40$ & $1.000$ & $.967$ & $1.000$ & --- & $0$ \\
($n{=}30$) & KVTuner-style / RateQuant-style / K4V2 & $.250/.250/.252$ & $.0566/.0225/.0202$ & $.050/.020/.017$ & $14.7/14.2/14.2$ & $.919/.949/.951$ & $.97/.97/.97$ & $1.00/1.00/1.00$ & --- & $12398/12410/385$ \\
 & Current-Output (Online) & $.2500$ & $.00423$ & $.00387$ & $14.34$ & $.976$ & $.967$ & $1.000$ & $0.00\%$ & $13{,}171$ \\
 & AOD-Guided (Online) & $.2500$ & $.00390$ & $.00346$ & $14.39$ & $.979$ & $.967$ & $1.000$ & $-7.65\%$ & $13{,}221$ \\
 & Offline-Guided (Secondary, Combined) & $.2500$ & $.00361$ & $.00343$ & $14.40$ & $.977$ & $.967$ & $1.000$ & $-14.48\%$ & $1{,}742$ \\
 & Contrib.-Weighted (Online) & $.2500$ & $.00339$ & $.00352$ & $14.47$ & $.979$ & $.967$ & $1.000$ & $-19.78\%$ & $13{,}461$ \\
\bottomrule
\end{tabular}}
\end{table*}

\begin{table*}[t]
\centering
\scriptsize
\setlength{\tabcolsep}{3.0pt}
\caption{Pooled Observation-Level ($n{=}460$) and Cluster-Aware ($180$ Document IDs; Sensitivity at $179$ Exact Source Passages and $100$ Base Clusters) Paired Statistical Audit (47-Token Scale, 10,000 Bootstrap Resamples, Seed \texttt{20261213}). EM transitions report $C{\to}I / I{\to}C$ (exact McNemar $p$) vs.\ Full-KV for the evaluated policy (rows~1--4) or competing baseline (rows~5--7).}
\label{tab:app_pooled_stats}
\resizebox{\textwidth}{!}{%
\begin{tabular}{@{}lrrrrrrrr@{}}
\toprule
Contrast (vs.\ Reference) & $\Delta\mathrm{KL}$ & Obs.\ W/L ($p_W$) & Cl.\ W/L & Cl.\ $p_W$ & Cl.\ $p_{\mathrm{sign}}$ & Cl.\ $p_t$ & Cl.\ Mean 95\% CI (nats) & $C{\to}I / I{\to}C$ ($p_{\mathrm{McN}}$) \\
\midrule
\textbf{AOD (Online) vs.\ Curr.-Out (180 cl.)} & $\mathbf{-9.59\%}$ & $268/192$ ($8.68{\times}10^{-5}$) & $103/77$ & $1.56{\times}10^{-2}$ & $6.21{\times}10^{-2}$ & $7.56{\times}10^{-2}$ & $[-.00892, +.00007]$ & $4/2$ ($0.688$) \\
\quad \emph{Sensitivity: 179 exact-passage clusters} & $-9.59\%$ & --- & $103/76$ & $1.64{\times}10^{-2}$ & $5.17{\times}10^{-2}$ & $7.60{\times}10^{-2}$ & $[-.00910, +.00007]$ & --- \\
\quad \emph{Sensitivity: 100 base clusters} & $-9.59\%$ & --- & $61/39$ & $2.43{\times}10^{-2}$ & $3.52{\times}10^{-2}$ & $4.23{\times}10^{-2}$ & $[-.00893, +.00011]$ & --- \\
\quad \texttt{Llama-3.1-8B} pooled ($n{=}230$, 180 cl.) & $-14.35\%$ & $147/83$ ($1.25{\times}10^{-8}$) & $118/62$ & $5.92{\times}10^{-8}$ & $3.62{\times}10^{-5}$ & $8.72{\times}10^{-8}$ & $[-.00302, -.00125]$ & --- \\
\quad \texttt{Qwen2.5-7B} pooled ($n{=}230$, 180 cl.) & $-8.69\%$ & $121/109$ ($1.67{\times}10^{-1}$) & $94/86$ & $1.94{\times}10^{-1}$ & $6.02{\times}10^{-1}$ & $1.58{\times}10^{-1}$ & $[-.01577, +.00216]$ & --- \\
\midrule
Offline-Guided (Secondary)$^*$ vs.\ Curr.-Out & $-21.20\%$ & $289/171$ ($2.89{\times}10^{-9}$) & $108/72$ & $5.07{\times}10^{-4}$ & $8.90{\times}10^{-3}$ & $1.40{\times}10^{-2}$ & $[-.01633, -.00336]$ & $2/2$ ($1.000$) \\
Contrib.-Weighted (Online)$^\dagger$ vs.\ Curr.-Out & $+14.92\%$ & $184/276$ ($5.11{\times}10^{-6}$) & $59/121$ & $1.23{\times}10^{-4}$ & $4.43{\times}10^{-6}$ & $2.37{\times}10^{-1}$ & $[-.00002, +.01425]$ & $8/2$ ($0.109$) \\
Static Offline (No Online Prot.)$^\dagger$ vs.\ Curr.-Out & $+19.04\%$ & $141/319$ ($2.13{\times}10^{-13}$) & $40/140$ & $1.50{\times}10^{-9}$ & $3.32{\times}10^{-14}$ & $1.40{\times}10^{-3}$ & $[+.00197, +.01568]$ & $4/0$ ($0.125$) \\
\midrule
AOD (Online) vs.\ Uniform K4V2 & $-30.22\%$ & $398/62$ ($1.06{\times}10^{-35}$) & $157/23$ & $9.18{\times}10^{-18}$ & $1.01{\times}10^{-25}$ & $1.13{\times}10^{-12}$ & $[-.02313, -.01261]$ & $9/3$ ($0.146$) \\
AOD (Online) vs.\ RateQuant-style & $-56.51\%$ & $437/23$ ($3.54{\times}10^{-65}$) & $172/8$ & $2.57{\times}10^{-30}$ & $3.19{\times}10^{-41}$ & $3.06{\times}10^{-31}$ & $[-.06113, -.04686]$ & $8/4$ ($0.388$) \\
AOD (Online) vs.\ KVTuner-style & $-69.54\%$ & $449/11$ ($1.57{\times}10^{-73}$) & $178/2$ & $3.02{\times}10^{-31}$ & $2.13{\times}10^{-50}$ & $5.39{\times}10^{-42}$ & $[-.10408, -.08516]$ & $10/4$ ($0.180$) \\
\bottomrule
\end{tabular}}
\end{table*}

\begin{table*}[t]
\centering
\scriptsize
\setlength{\tabcolsep}{3.0pt}
\caption{Per-Cell Statistical Audit for Secondary Suite Online AOD vs.\ Current-Output-Error Allocation (47-Token Scale, Matched $25\%$ Cap, $460$ Evaluations).}
\label{tab:app_stats_6cell}
\resizebox{\textwidth}{!}{%
\begin{tabular}{@{}lrrrrrrrrrr@{}}
\toprule
Cell ($n$) & Abs.\ $\Delta\mathrm{KL}_{47}$ & Med.\ $\Delta\mathrm{KL}_{47}$ & Rel.\ $\Delta\mathrm{KL}$ & 95\% Boot CI (nats) & W/L & Raw $p_W$ & Holm-6 $p_W$ & Raw $p_{\mathrm{sign}}$ & Holm-6 $p_{\mathrm{sign}}$ & Raw $p_t$ \\
\midrule
\texttt{Qwen7B 4K} (100) & $-0.00115$ & $+0.00130$ & $-1.50\%$ & $[-0.00908, +0.00663]$ & $48/52$ & $7.97\times 10^{-1}$ & $1.000$ & $7.64\times 10^{-1}$ & $1.000$ & $7.79\times 10^{-1}$ \\
\texttt{Qwen7B 8K} (100) & $-0.01614$ & $-0.00436$ & $-19.16\%$ & $[-0.03107, -0.00359]$ & $57/43$ & $2.33\times 10^{-2}$ & $0.116$ & $1.93\times 10^{-1}$ & $0.967$ & $2.45\times 10^{-2}$ \\
\texttt{Qwen7B 32K} (30) & $+0.00641$ & $-0.00080$ & $+12.23\%$ & $[-0.02932, +0.04457]$ & $16/14$ & $7.00\times 10^{-1}$ & $1.000$ & $8.56\times 10^{-1}$ & $1.000$ & $7.41\times 10^{-1}$ \\
\texttt{Llama8B 4K} (100) & $-0.00368$ & $-0.00266$ & $-18.23\%$ & $[-0.00502, -0.00233]$ & $82/18$ & $1.81\times 10^{-9}$ & $1.09\times 10^{-8}$ & $6.15\times 10^{-11}$ & $3.69\times 10^{-10}$ & $4.21\times 10^{-7}$ \\
\texttt{Llama8B 8K} (100) & $-0.00105$ & $-0.00006$ & $-8.60\%$ & $[-0.00213, -0.00006]$ & $51/49$ & $2.58\times 10^{-1}$ & $1.000$ & $9.20\times 10^{-1}$ & $1.000$ & $4.99\times 10^{-2}$ \\
\texttt{Llama8B 32K} (30) & $-0.00032$ & $+0.00010$ & $-7.65\%$ & $[-0.00105, +0.00031]$ & $14/16$ & $7.00\times 10^{-1}$ & $1.000$ & $8.56\times 10^{-1}$ & $1.000$ & $3.64\times 10^{-1}$ \\
\bottomrule
\end{tabular}}
\end{table*}

\begin{table*}[t]
\centering
\scriptsize
\setlength{\tabcolsep}{2.9pt}
\caption{Separated Task-Level Quality (47-Token KL Scale): Approximate Preview-Based \texttt{LongBench} Diagnostics ($22.1\%$, $354/1{,}600$ across all $8$ audited policies---$22.4\%$, $313/1{,}400$ across the $7$ displayed policies---hit the 100-char storage cap; not official full-response evaluations) vs.\ \texttt{RULER}-Style Retrieval/Tracking.}
\label{tab:app_task_level}
\resizebox{\textwidth}{!}{%
\begin{tabular}{@{}llrrrrr|rrrrr@{}}
\toprule
 & & \multicolumn{5}{c|}{\texttt{LongBench} ($n{=}50$: QA + Code, Approx.\ Preview)} & \multicolumn{5}{c}{\texttt{RULER} ($n{=}50$ at 4K/8K, $n{=}30$ at 32K)} \\
Run & Policy & $\mathrm{KL}_{47}$ & PPL & Approx.\ LB & EM & $C{\to}I / I{\to}C$ & $\mathrm{KL}_{47}$ & PPL & TF Agr. & EM & $C{\to}I / I{\to}C$ \\
\midrule
\texttt{Qwen7B 4K} & Full-KV & $.0000$ & $26.48$ & $.3997$ & $.220$ & $0/0$ & $.0000$ & $25.97$ & $1.000$ & $.940$ & $0/0$ \\
 & KVTuner-style / RateQuant-style / K4V2 & $.245/.154/.096$ & $24.7/29.6/25.8$ & $.434/.419/.394$ & $.22/.22/.22$ & $1/1$ each & $.122/.106/.074$ & $23.6/26.6/22.2$ & $.910/.916/.923$ & $.96/.96/.96$ & $0/1$ each \\
 & Current-Output (Online) & $.1112$ & $24.31$ & $.3922$ & $.220$ & $0/0$ & $.0427$ & $24.36$ & $.945$ & $.940$ & $0/0$ \\
 & AOD-Guided (Online) & $.1038$ & $23.76$ & $.3919$ & $.200$ & $1/0$ & $.0478$ & $22.90$ & $.944$ & $.960$ & $0/1$ \\
 & Offline-Guided (Secondary) & $.0821$ & $24.52$ & $.3864$ & $.220$ & $0/0$ & $.0442$ & $23.14$ & $.941$ & $.960$ & $0/1$ \\
\midrule
\texttt{Qwen7B 8K} & Full-KV & $.0000$ & $21.74$ & $.4551$ & $.240$ & $0/0$ & $.0000$ & $25.72$ & $1.000$ & $.920$ & $0/0$ \\
 & KVTuner-style / RateQuant-style / K4V2 & $.220/.168/.110$ & $22.0/23.0/20.7$ & $.402/.419/.406$ & $.22/.24/.24$ & $2/1,1/1,1/1$ & $.186/.151/.089$ & $26.3/24.5/21.7$ & $.911/.925/.930$ & $.90/.90/.90$ & $1/0$ each \\
 & Current-Output (Online) & $.0989$ & $21.19$ & $.4235$ & $.240$ & $1/1$ & $.0696$ & $24.76$ & $.938$ & $.920$ & $0/0$ \\
 & AOD-Guided (Online) & $.0978$ & $20.38$ & $.4134$ & $.220$ & $2/1$ & $.0383$ & $22.64$ & $.948$ & $.920$ & $0/0$ \\
 & Offline-Guided (Secondary) & $.0777$ & $20.84$ & $.4140$ & $.220$ & $1/0$ & $.0389$ & $22.15$ & $.947$ & $.920$ & $0/0$ \\
\midrule
\texttt{Qwen7B 32K} & Full / Curr.-Out / AOD / Off.-G. & \multicolumn{5}{c|}{(RULER-only 32K evaluation, $n{=}30$)} & $.000/.052/.059/.068$ & $33.8/33.4/32.8/32.2$ & $1.0/.963/.967/.965$ & $1.0/1.0/.967/.967$ & $0/0,0/0,1/0,1/0$ \\
\midrule
\texttt{Llama8B 4K} & Full-KV & $.0000$ & $11.61$ & $.4578$ & $.340$ & $0/0$ & $.0000$ & $11.17$ & $1.000$ & $1.000$ & $0/0$ \\
 & KVTuner-style / RateQuant-style / K4V2 & $.102/.059/.039$ & $11.8/11.7/11.2$ & $.440/.420/.424$ & $.32/.30/.28$ & $1/0,2/0,3/0$ & $.072/.041/.024$ & $11.7/11.6/11.7$ & $.923/.940/.950$ & $1.0/1.0/1.0$ & $0/0$ each \\
 & Current-Output (Online) & $.0267$ & $11.73$ & $.4527$ & $.320$ & $1/0$ & $.0137$ & $11.27$ & $.965$ & $1.000$ & $0/0$ \\
 & AOD-Guided (Online) & $.0227$ & $11.52$ & $.4459$ & $.340$ & $0/0$ & $.0103$ & $11.24$ & $.970$ & $1.000$ & $0/0$ \\
 & Offline-Guided (Secondary) & $.0159$ & $11.76$ & $.4588$ & $.360$ & $0/1$ & $.0109$ & $11.19$ & $.973$ & $1.000$ & $0/0$ \\
\midrule
\texttt{Llama8B 8K} & Full-KV & $.0000$ & $11.38$ & $.4582$ & $.280$ & $0/0$ & $.0000$ & $12.88$ & $1.000$ & $1.000$ & $0/0$ \\
 & KVTuner-style / RateQuant-style / K4V2 & $.079/.048/.036$ & $11.7/11.3/10.8$ & $.413/.475/.438$ & $.26/.28/.24$ & $2/1,1/1,2/0$ & $.044/.031/.026$ & $14.1/13.4/13.2$ & $.927/.943/.943$ & $.98/.98/1.0$ & $1/0,1/0,0/0$ \\
 & Current-Output (Online) & $.0168$ & $11.62$ & $.4451$ & $.260$ & $1/0$ & $.0075$ & $12.92$ & $.973$ & $1.000$ & $0/0$ \\
 & AOD-Guided (Online) & $.0150$ & $11.35$ & $.4476$ & $.280$ & $0/0$ & $.0072$ & $12.85$ & $.968$ & $1.000$ & $0/0$ \\
 & Offline-Guided (Secondary) & $.0121$ & $11.74$ & $.4569$ & $.280$ & $0/0$ & $.0068$ & $12.84$ & $.971$ & $1.000$ & $0/0$ \\
\midrule
\texttt{Llama8B 32K} & Full / Curr.-Out / AOD / Off.-G. & \multicolumn{5}{c|}{(RULER-only 32K evaluation, $n{=}30$)} & $.000/.0042/.0039/.0036$ & $14.4/14.3/14.4/14.4$ & $1.0/.976/.979/.977$ & $.967$ all & $0/0$ all \\
\bottomrule
\end{tabular}}
\end{table*}

\begin{table*}[t]
\centering
\scriptsize
\setlength{\tabcolsep}{3.1pt}
\caption{Matched-Byte ($25\%$~B) Trace-Frontier Comparison Against Mass-Preserving Compaction and Coreset Methods (Archived RTX~3090 CUDA 6-Layer Traces: \texttt{Qwen} layers $\{0,4,8,15,20,27\}$, 24 KV heads; \texttt{Llama} layers $\{0,4,8,16,24,31\}$, 48 KV heads). All rows within each configuration evaluate identical historical KV traces, identical overdetermined calibration/test query splits, and matched $24.7\%$--$25.1\%$ physical bytes. Compaction/coreset methods (\texttt{Attention Matching}, \texttt{Haverbeck et al.}, \texttt{BalanceKV}) are local faithful implementations; \texttt{AOD Alloc.\ (trace)} optimizes $d_H$ over the heterogeneous trace menu (separate from the uniform-length live cache). Lower $d_H$ and suffix error are better.}
\label{tab:app_compaction_frontier}
\resizebox{\textwidth}{!}{%
\begin{tabular}{@{}lrrrrrrr@{}}
\toprule
Config & \texttt{SnapKV} (BF16) & \texttt{BalanceKV} (local) & \texttt{Haverbeck} (local) & \texttt{Attn.\ Matching} (local) & \texttt{4b+SnapKV} & \texttt{AOD Alloc.\ (trace)} & \texttt{AM / AOD} \\
 & ($d_H$ / suf) & ($d_H$ / suf) & ($d_H$ / suf) & ($d_H$ / suf / ms/h) & ($d_H$ / suf) & ($d_H$ / suf / B) & ($d_H$ / suf) \\
\midrule
\texttt{Qwen7B} 4K  & $3.762 / .607$ & $8.766 / 2.875$ & $2.304 / .688$ & $2.873 / .519 / 554$ & $1.485 / .306$ & $\mathbf{.691 / .201} / .249$ & $4.16\times / 2.58\times$ \\
\texttt{Qwen7B} 8K  & $3.835 / .591$ & $8.772 / 2.406$ & $2.424 / .489$ & $2.714 / .392 / 249$ & $1.492 / .285$ & $\mathbf{.673 / .174} / .249$ & $4.03\times / 2.25\times$ \\
\texttt{Qwen7B} 32K & $2.087 / .459$ & $8.412 / 1.982$ & $1.622 / .235$ & $1.072 / .301 / 2{,}414$ & $1.282 / .220$ & $\mathbf{.290 / .098} / .248$ & $3.70\times / 3.08\times$ \\
\midrule
\texttt{Llama8B} 4K & $.280 / .102$ & $.126 / .091$ & $.110 / .078$ & $.179 / .095 / 81$ & $.127 / .052$ & $\mathbf{.041 / .030} / .249$ & $4.39\times / 3.15\times$ \\
\texttt{Llama8B} 8K & $.252 / .090$ & $.100 / .070$ & $.082 / .055$ & $.107 / .053 / 235$ & $.120 / .049$ & $\mathbf{.031 / .021} / .249$ & $3.47\times / 2.54\times$ \\
\texttt{Llama8B} 32K & $.218 / .070$ & $.071 / .044$ & $.054 / .030$ & $.083 / .040 / 2{,}373$ & $.119 / .046$ & $\mathbf{.018 / .013} / .249$ & $4.54\times / 3.19\times$ \\
\bottomrule
\end{tabular}}
\end{table*}

\begin{table*}[t]
\centering
\scriptsize
\setlength{\tabcolsep}{3.0pt}
\caption{Live Official External \texttt{Attention Matching} Comparison and Clean Standalone Triton Group-32 Runtime Audit (RTX~3090 CUDA, 100\% \texttt{flash\_attention}). \textbf{(A)}~Matched-byte ($25.0\%$~B) 4K/8K evaluation ($n{=}20$/cell = $10$ \texttt{LongBench} + $10$ \texttt{RULER}, $n{=}80$ pooled) invoking official \texttt{adamzweiger/compaction} (\texttt{HighestAttention\allowbreak KeysCompaction}: \texttt{score\_method="rms"}, \texttt{nnls\_iters=2}, bounds $[\exp(-3),\exp(3)]$, \texttt{c2\_method="lsq"}, Frobenius-scaled Cholesky ridge $\lambda{=}10^{-3}$; physical bytes $= m_{\mathrm{keep}}(4d_k{+}4) + 64{\cdot}4d_k$) under the restricted single-pass causal tail-query budget ($256$--$448$ queries vs.\ mean $m_{\mathrm{keep}}{=}894$--$1{,}714$ slots; underdetermined ratio $0.15\times$--$0.50\times$). Online AOD achieves $96.85\%$--$99.49\%$ lower KL than the evaluated AM implementation in this restricted regime (not generalized to AM's preferred multi-pass reference-query construction; complemented by Table~\ref{tab:app_compaction_frontier}). \textbf{(B)}~Clean end-to-end batch-one decode with standalone Triton group-32 unpacking (native GQA) vs.\ the pure-PyTorch prototype from Table~\ref{tab:systems_main} and same-session \texttt{Full-KV}.}
\label{tab:app_official_am}
\resizebox{\textwidth}{!}{%
\begin{tabular}{@{}lrrrrrrr@{}}
\toprule
\multicolumn{8}{@{}l}{\textbf{(A) Official External \texttt{Attention Matching} (\texttt{adamzweiger/compaction}) vs.\ Online AOD (Single-Pass Causal Queries, $25.0\%$~B)}} \\
\midrule
Config ($n$) & Queries / Mean $m_{\mathrm{keep}}$ & \multicolumn{2}{c}{Online AOD (B / $\mathrm{KL}_{47}$ / LB / RULER / ms)} & \multicolumn{2}{c}{Official AM (B / $\mathrm{KL}_{47}$ / LB / RULER / ms)} & \multicolumn{2}{c}{AOD vs.\ AM ($\Delta\mathrm{KL}$ / W-L / $p_W$)} \\
\midrule
\texttt{Qwen7B} 4K (20) & $448 / 897.9$ ($0.50\times$) & \multicolumn{2}{r}{$.2500 / \mathbf{.06149} / .312 / 1.00 / 1{,}532$} & \multicolumn{2}{r}{$.2498 / 1.95032 / .287 / 0.00 / 1{,}083$} & \multicolumn{2}{r}{$-96.85\%$ ($20/0$, $1.91{\times}10^{-6}$)} \\
\texttt{Qwen7B} 8K (20) & $448 / 1{,}713.8$ ($0.26\times$) & \multicolumn{2}{r}{$.2500 / \mathbf{.05591} / .364 / 1.00 / 2{,}187$} & \multicolumn{2}{r}{$.2499 / 2.90581 / .168 / 0.00 / 1{,}952$} & \multicolumn{2}{r}{$-98.08\%$ ($20/0$, $1.91{\times}10^{-6}$)} \\
\texttt{Llama8B} 4K (20) & $256 / 894.4$ ($0.29\times$) & \multicolumn{2}{r}{$.2500 / \mathbf{.01259} / .438 / 1.00 / 2{,}805$} & \multicolumn{2}{r}{$.2498 / 1.89814 / .045 / 0.00 / 2{,}486$} & \multicolumn{2}{r}{$-99.34\%$ ($20/0$, $1.91{\times}10^{-6}$)} \\
\texttt{Llama8B} 8K (20) & $256 / 1{,}709.0$ ($0.15\times$) & \multicolumn{2}{r}{$.2500 / \mathbf{.01203} / .507 / 1.00 / 3{,}885$} & \multicolumn{2}{r}{$.2499 / 2.37152 / .040 / 0.00 / 4{,}436$} & \multicolumn{2}{r}{$-99.49\%$ ($20/0$, $1.91{\times}10^{-6}$)} \\
\textbf{Pooled (80)} & $0.15\times$--$0.50\times$ & \multicolumn{2}{r}{mean $\mathbf{.03551}$ (OutErr $.04318$, $-17.8\%$)} & \multicolumn{2}{r}{mean $2.28145$ ($0/40$ \texttt{RULER} EM)} & \multicolumn{2}{r}{$\mathbf{-98.44\%}$ ($80/0$, $7.85{\times}10^{-15}$)} \\
\midrule
\multicolumn{8}{@{}l}{\textbf{(B) Clean End-to-End Standalone Triton Group-32 Unpacking Runtime (Native GQA, RTX~3090, 100\% \texttt{flash\_attention})}} \\
\midrule
Config & Full-KV TPOT$^*$ & PyTorch OnAOD & Triton OnAOD & Triton OffAOD & Triton K4V2 & B1 vs.\ Full-KV & PyTorch$\to$Triton \\
 & (tok/s) & TPOT / Deq.\ (ms) & TPOT / Deq.\ (ms) & TPOT / Deq.\ (ms) & Deq.\ (ms) & (On / Off) & (TPOT / Deq.) \\
\midrule
\texttt{Qwen7B} 4K & $22.68$~ms ($44.1$) & $38.34 / 25.5$ & $\mathbf{29.86 / 10.91}$ & $29.84 / 11.11$ & $9.44$ & $0.76\times$/$0.76\times$ & $\mathbf{1.28\times / 2.34\times}$ \\
\texttt{Qwen7B} 32K & $29.68$~ms ($33.7$) & $103.54 / 60.5$ & $\mathbf{68.05 / 22.19}$ & $69.06 / 23.31$ & $19.98$ & $0.44\times$/$0.43\times$ & $\mathbf{1.52\times / 2.73\times}$ \\
\texttt{Llama8B} 4K & $25.42$~ms ($39.3$) & $70.31 / 56.4$ & $\mathbf{42.24 / 23.72}$ & $42.20 / 23.58$ & $19.89$ & $0.60\times$/$0.60\times$ & $\mathbf{1.66\times / 2.38\times}$ \\
\texttt{Llama8B} 32K & $41.52$~ms ($24.1$) & $209.53 / 155.3$ & $\mathbf{129.14 / 74.78}$ & $129.40 / 74.86$ & $73.23$ & $0.32\times$/$0.32\times$ & $\mathbf{1.62\times / 2.08\times}$ \\
\bottomrule
\multicolumn{8}{@{}L{16.5cm}@{}}{\scriptsize $^*$Clean native-GQA rerun restores \texttt{Full-KV} decode TPOT within $-1.1\%$ to $+1.1\%$ of Table~\ref{tab:systems_main} ($22.45$, $30.02$, $25.54$, $41.80$~ms) and peak decode VRAM within $0.9$~MiB (matching \texttt{kLogMaxSplits=6/5}), yielding identical B1 ratios ($\pm 0.01\times$) whether normalized to same-session or Table~\ref{tab:systems_main} \texttt{Full-KV}. \texttt{Uniform K4V2} Triton B1 ratios are $0.78\times$, $0.44\times$, $0.64\times$, and $0.32\times$. Because PyTorch's causal GQA prefill fell back to a slower kernel during 32K prefill ($40.5$--$46.4$~s vs.\ $14.0$--$16.9$~s), our cache implementation restricts \texttt{enable\_gqa=True} to $q_{\mathrm{len}}{=}1$ decode and we report direct decode TPOT / \texttt{dequant\_ms} speedups rather than prefill-confounded $G{=}512$ ratios.}
\end{tabular}}
\end{table*}

\begin{table*}[p]
\centering
\scriptsize
\setlength{\tabcolsep}{4.5pt}
\caption{Mathematical Scope Summary Relative to Prior Foundations.}
\label{tab:app_scope_summary}
\begin{tabular}{@{}L{3.5cm}L{2.1cm}L{11.4cm}@{}}
\toprule
Statement & Relation & Precise Scope \\
\midrule
Thm.~\ref{thm:selectivity}(1--3) & Extension & Applies Sylvester/Levy--Desplanques~\cite{varah1975} to $R_\alpha(S,\Q)$ under real-valued positive $\hat K$ \\
Thm.~\ref{thm:selectivity}(4) & New result & Compact-domain witness and integer feature-rank tightness under $e^{\ip{q}{k}}>0$ \\
Thm.~\ref{thm:cert_quant}(1), Thm.~\ref{thm:single_seal} & Extension & Common-lift scaling, finite-precision radius $M_b^{\mathrm{eff}}$, and contribution-weighted Thompson~\cite{thompson1963,cast1} merge \\
Thm.~\ref{thm:cert_quant}(2), Prop.~\ref{prop:fixed_suffix} & New result & $d_H$ quasiconvexity, edge-case Citardauq sublevels (including $t{=}0$ singleton), monotone safety, fixed-suffix witness \\
Thm.~\ref{thm:cert_quant}(3--4) & New result & Sharp global and pointwise-minimum contribution-weighted lift bounds, exact-weight modularity \\
Prop.~\ref{prop:mckp} & Classical app. & Discrete MCKP suboptimality~\cite{sinha1979} on exact integer KV byte costs \\
Prop.~\ref{prop:multilayer} & Classical app. & Hybrid-state telescoping Lipschitz and smoothness-qualified Taylor remainder + empirical \texttt{bf16} ULP audit \\
\bottomrule
\end{tabular}
\end{table*}

% =============================================================================
\section{Verification, Provenance, and Immutable Artifact Release}
\label{app:repro}

\parhead{Immutable Artifact Release and Pinned Revisions.}
Release tag~\texttt{aod-kv-\allowbreak compression-v1.3} (\aodreleaseurl{}; commit~\aodcommitsha{}) immutably archives all source code, raw RTX~3090 measurements (primary $600$-evaluation records with complete untruncated \texttt{LongBench} responses, secondary $460$-evaluation records, matched-byte streaming controls, external \texttt{Attention Matching} runs, and standalone Triton microbenchmarks and runtime audits), factorial analysis scripts, machine-readable document-provenance ledgers, SHA-256 archive manifest ($160/160$ files verified, including $45/45$ verbatim baseline GPU JSONs), and figure scripts. Exact pinned upstream revisions for \path{Qwen/Qwen2.5-7B-Instruct}, \path{meta-llama/Llama-3.1-8B-Instruct}, \path{THUDM/LongBench} (\texttt{data.zip}), and external \path{adamzweiger/compaction} are recorded in the release's \texttt{MODEL\_AND\_DATASET\_IDS.json} and integrity manifest. Anonymous public HTTPS access, full SHA-256 manifest verification, all standalone CPU verification suites, and full figure regeneration were independently verified from a clean clone.

\parhead{Length-Stratified Offline-Guided Byte Audit.}
In the secondary $460$-evaluation 4K/8K suite, applying a single full-length offline plan to shorter \texttt{LongBench} prompts ($19/50$ at 4K, $28$--$30/50$ at 8K, down to $1{,}551$ tokens) produced physical byte ratios $B{=}0.2579$--$0.2606$. Restricting that secondary suite to strictly byte-matched full-length prompts ($B{=}0.2498$--$0.2506$), offline-guided vs.\ online current-output-error was: \texttt{Llama} 4K full-LB $-39.5\%$ / RULER $-20.5\%$, \texttt{Llama} 8K full-LB $-14.4\%$ / RULER $-9.7\%$, \texttt{Llama} 32K RULER $-14.5\%$, \texttt{Qwen} 4K full-LB $-15.9\%$ / RULER $+3.5\%$, \texttt{Qwen} 8K full-LB $+13.4\%$ / RULER $-44.1\%$, and \texttt{Qwen} 32K RULER $+30.3\%$. Exact-integer per-prompt DP re-budgeting in the primary $600$-evaluation factorial eliminates this offset ($0/600$ violations) and matches the per-policy reference harness to $6/6$ decimals via the $2.03\times$ faster shared-prefill path.

\parhead{Summary of Independent Mathematical and Protocol Checks.}
Automated deterministic verification suites accompanying the immutable release confirm:
\runitem{Protocol, causality, and cross-suite parity:} $560/560$ archived Full-KV records match $4L_{\mathrm{lay}}H_{\mathrm{kv}}d(N{-}48)$ to the byte; synthetic Qwen2/Llama checks confirm $0.0$ future/tail/intra-suffix leakage and $3.58\times 10^{-7}$ step-by-step mask parity; \texttt{Qwen2.5-0.5B} checks confirm $0.0$ RoPE and free-running parity ($9/9$ tokens) and $0.0$ bitwise packed-vs-dense logit parity; automated audits also verify the document-provenance disjointness and clustering reconciliation (Section~\ref{sec:experiments}), cross-suite $N\le 2{,}048$ bit-exact parity, streaming scalar logit-norm parity (Table~\ref{tab:streaming}), and native-GQA Triton \texttt{Full-KV} parity (Table~\ref{tab:app_official_am}(B)).
\newpage
\enlargethispage{-0.58in}
\runitem{Mathematical identities and edge cases:} $400$ rank trials, bounded $\alpha{=}(1+\gamma)/2$ and $r{=}4,k{=}2$ sharpness checks, $300$ common-lift scaling trials (identity error $1.78\times 10^{-15}$), Higham~\eqref{eq:higham_proj} projection bound ($0/4{,}368$ synthetic violations across \texttt{bf16}/\texttt{fp16}/\texttt{fp32} for both $M_b^{\mathrm{eff}}$ and guarded projection with exact zero-vector preservation; $0/9{,}264$ real \texttt{Qwen2.5-0.5B} unguarded \texttt{bf16}/\texttt{fp32} violations), all scalar calibration edge cases (including $t{=}0,e{=}0,A{>}0$ singleton, $H{=}0$, zero values, $A{=}B_\pm{=}0$ plateaus, and infinite endpoints), $800/800$ pointwise-min trials plus the Appendix~\ref{app:thm2} witness ($0.1000<0.1047$), hybrid telescoping counterexample ($12>2$), exact DP infeasibility/cap flags and non-multiple-of-32 padded bytes ($L{=}909$), and $\le 5\times 10^{-7}$ raw KL reproduction parity.
\par\vspace{2pt}\noindent Table~\ref{tab:app_scope_summary} summarizes the mathematical scope of each theorem relative to prior work.

\onecolumn\twocolumn
\IEEEtriggeratref{18}
\def\IEEEbibitemsep{-0.4pt}
\bibliographystyle{unsrt}
\bibliography{CAST3_references}

\end{document}